\documentclass{article}

\usepackage{microtype}
\usepackage{graphicx}
\usepackage{subcaption}
\usepackage{booktabs}
\usepackage{multirow}
\usepackage[colorlinks=true,linkcolor=blue!60!black,citecolor=blue!60!black,urlcolor=blue!60!black]{hyperref}
\usepackage{xcolor}
\usepackage{arxiv}
\usepackage[T1]{fontenc}
\usepackage{tikz}
\usepackage{natbib}
\usepackage{url}

\usepackage{amsmath}
\usepackage{amssymb}
\usepackage{mathtools}
\usepackage{amsthm}
\usepackage{enumitem}
\usepackage{algorithm}
\usepackage{algorithmic}
\usepackage[capitalize,noabbrev]{cleveref}

\theoremstyle{plain}
\newtheorem{theorem}{Theorem}
\newtheorem{lemma}{Lemma}
\newtheorem{proposition}{Proposition}

\theoremstyle{definition}
\newtheorem{definition}{Definition}
\newtheorem{example}{Example}
\theoremstyle{remark}

\crefname{algorithm}{Algorithm}{Algorithms}

\newcommand{\LER}{\mathrm{LER}}
\newcommand{\deff}{d_{\mathrm{eff}}}
\newcommand{\Fw}{F}
\newcommand{\takeaway}[1]{\par\smallskip\noindent\textbf{Takeaway.} #1\par}

\graphicspath{{figures/}}
\hypersetup{pdftitle={Certified Training Removes Low-Weight Failures of Neural Quantum Error Correction Decoders},
  pdfauthor={Kazi Mahathir Rahman, Kazi Yeasir Arafat},
  pdfkeywords={quantum error correction, neural decoders, robustness, verification}}

\title{Certified Training Removes Low-Weight Failures of\\ Neural Quantum Error Correction Decoders}

\author{Kazi Mahathir Rahman \\
  ZynoTech Intelligence \\
  \texttt{mahathir@zynotech.io} \\
  \And
  Kazi Yeasir Arafat \\
  ZynoTech Intelligence \\
  \texttt{yeasir@zynotech.io}}

\renewcommand{\shorttitle}{Certified Training Removes Low-Weight Failures of Neural QEC Decoders}

\definecolor{zteal}{HTML}{4AC3D4}\definecolor{zblue}{HTML}{4A6FB5}\definecolor{zpurp}{HTML}{7B5EA7}
\definecolor{zink}{HTML}{1F2430}\definecolor{zmut}{HTML}{6B7280}
\newcommand{\zicon}[1]{\includegraphics[height=#1]{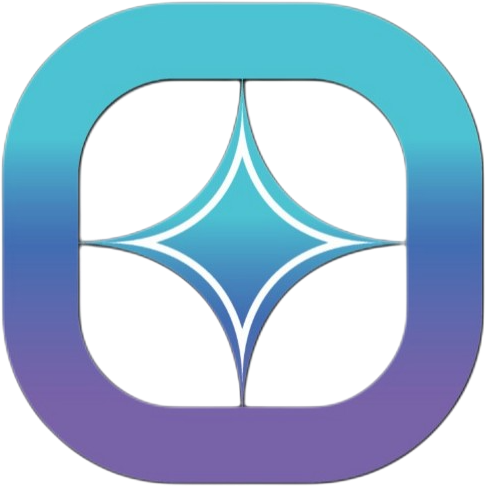}}
\newcommand{\zbrand}{\raisebox{-0.3em}{\zicon{1.5em}}\enspace{\sffamily\bfseries\color{zink}ZYNOTECH}\,{\sffamily\color{zmut}INTELLIGENCE}}
\newcommand{\zgradrule}{\tikz\shade[left color=zteal,right color=zpurp] (0,0) rectangle (4.5em,2.2pt);}
\usetikzlibrary{fadings}
\begin{tikzfadingfrompicture}[name=zyfade]
\node[inner sep=0pt,text=transparent!0,font=\sffamily\bfseries]{ZynoTech Intelligence};
\end{tikzfadingfrompicture}

\newcommand{\zfront}{\thispagestyle{empty}
\noindent\zbrand\hfill{\sffamily\footnotesize\color{zmut}PREPRINT\enspace/\enspace DECEMBER 2026}\par\vspace{2.2em}
\noindent{\fontsize{22}{27}\selectfont\color{zink}Certified Training Removes Low-Weight Failures of Neural Quantum Error Correction Decoders\par}\vspace{1.2em}
\noindent\zgradrule\par\vspace{1em}
\noindent\begin{tabular}{@{}l@{\hspace{3em}}l@{}}
{\large Kazi Mahathir Rahman} & {\large Kazi Yeasir Arafat}\\[1pt]
{\small\ttfamily\href{mailto:mahathir@zynotech.io}{\color{zmut}mahathir@zynotech.io}} & {\small\ttfamily\href{mailto:yeasir@zynotech.io}{\color{zmut}yeasir@zynotech.io}}
\end{tabular}\par\medskip
\noindent{\sffamily\bfseries\color{zink}ZynoTech Intelligence}\par\vspace{1.2em}
\noindent{\color{zmut!40}\rule{\textwidth}{0.4pt}}\par\vspace{2pt}
\noindent{\sffamily\scriptsize\color{zmut}\begin{tabular*}{\textwidth}{@{}l@{\extracolsep{\fill}}r@{}}
DATE\enspace{\color{zink}December 2026} & CODE\enspace{\color{zink}\href{https://github.com/ZynoTech-Intelligence/certified-qec-decoders}{github.com/ZynoTech-Intelligence/certified-qec-decoders}}\end{tabular*}}\par
\noindent{\color{zmut!40}\rule{\textwidth}{0.4pt}}\par\vspace{1.4em}}
\renewenvironment{abstract}{\begin{center}\begin{minipage}{0.86\textwidth}{\sffamily\scriptsize\bfseries\color{zpurp}ABSTRACT}\par\smallskip\small}{\par\end{minipage}\end{center}\vspace{0.6em}}
\begin{document}
\zfront

\begin{abstract}
A surface code of distance $d$ promises to correct every set of up to $t=\lfloor (d-1)/2\rfloor$ faults, which is why its logical error rate falls like $p^{t+1}$. Neural decoders are judged by average error rates, which cannot show whether they keep this promise. We check it exactly: counting a fault as one mechanism of the circuit's detector error model, we enumerate every set of one and two faults. Under circuit-level noise, the graph neural network (GNN) decoders of Lange et al.\ fail on 27 of 1.4 million fault pairs at $d=5$ and on 8 of 18.1 million at $d=7$, and NVIDIA's pre-decoders fail on hundreds of pairs at $d=5$. In direct stratified simulation, this makes the $d=7$ GNN worse than matching below $p\approx2.4\times10^{-4}$, about four times below the noise of today's hardware, so the requirement is forward-looking. Attacks miss such failures: on the $d=5$ GNN, the best of seven searches finds 81\% of the failing pairs. Certified training is adversarial training whose inner maximisation is exact enumeration and whose stopping rule is the certificate. It removed every pair failure of the GNN in 5 of 5 seeds at $d=5$ (the full guarantee) and 3 of 3 at $d=7$ (pairs only; triples are not certified), and of NVIDIA's pre-decoders in 3 of 4 runs (at up to 5.5\% more held-out failures). Plain fine-tuning left 30 or more failing pairs in every completed seed. At $d=7$ the deployable fix is a lookup guard that provably handles every set of up to three faults: with it, the released GNN has 0.50 times matching's logical error rate at $p=2\times10^{-4}$ (95\% interval 0.45 to 0.55), and pair-certified training lowers this slightly (0.46 to 0.47), significantly for some seeds only. Certified training is the fix when the network must stand alone.
\end{abstract}

\section{Introduction}
\label{sec:intro}

Quantum hardware is noisy. Quantum error correction (QEC) protects information by spreading one logical qubit over many physical qubits and measuring checks on them in every round. The pattern of failed checks is the \emph{syndrome}. A classical program, the \emph{decoder}, reads the syndrome and decides whether the logical qubit was flipped. The surface code is the leading choice \citep{dennis2002topological,fowler2012surface}, and recent experiments run it below threshold on real hardware \citep{google2025below}.

A surface code of distance $d$ makes one clear promise: any set of $t=\lfloor (d-1)/2\rfloor$ or fewer faults can be corrected. Minimum-weight perfect matching (MWPM) \citep{higgott2022pymatching,higgott2023sparse} keeps this promise when every fault flips at most two detectors and all faults carry equal weight (every fault flips at most two checks), because it then picks a smallest set of faults that explains the syndrome \citep{dennis2002topological,edmonds1965paths}. On Stim's decomposed models (\cref{sec:prelim}), where one fault can become two matching edges, the promise is not guaranteed, and we verify it by enumeration. With the unequal weights used in practice the promise can break even for matching: on NVIDIA's noise model, PyMatching, the standard MWPM implementation, fails on 588 fault pairs at $d=5$, and the edge weights are the cause (\cref{sec:res-nvidia}). The promise is what makes the logical error rate fall like $p^{t+1}$ as the physical error rate $p$ falls \citep{fowler2012surface}, and this fast fall is the reason to build larger codes at all.

Neural decoders are now more accurate than MWPM on average \citep{bausch2024alphaqubit,lange2025gnn,chamberland2026predecoder}. But a neural network is a learned function, and nothing forces it to keep the code's promise. As \citet{gu2026scalable} put it, ``neural decoders offer no such guarantee''. Average accuracy is measured on random samples drawn at a training-like noise level. A failure on one particular pair of faults almost never appears in such samples. Yet such failures decide how fast the error rate falls as hardware improves: if a decoder fails on some set of $k$ faults, its logical error rate can fall no faster than $p^{k}$.

\paragraph{The gap.} Today, a new neural decoder is judged by its logical error rate at a few values of $p$, compared with MWPM. The concern is known: \citet{lange2025gnn} note, for their code-capacity runs (noise on data qubits only, with perfect measurements) at very low error rates and $d>7$, that ``the networks still fail for some low weight errors that should be correctable, making the asymptotic behavior worse than MWPM'', and \citet{chamberland2023techniques} caution that local neural pre-decoders can reduce the effective code distance and estimate it from fitted error-rate curves. But to our knowledge no one has checked exactly whether released decoders keep the promise under circuit-level noise, and there is no standard tool to do so. Attacks on QEC decoders exist \citep{lenssen2025fooling,ikeda2025probing}, but they report failures found, not failures missed, so they cannot show that a decoder is safe; adversarial training on failures found by an attack \citep{madry2018towards} inherits the same blindness, because it stops when the attack stops finding failures. Network verification tools \citep{katz2017reluplex,wang2021beta} are built for continuous inputs and norm balls, not for discrete fault sets.

\paragraph{Our answer: certify, then train against the certificate.} We first check the promise exactly, by enumerating every set of one and two faults, and find that released decoders break it (\cref{sec:res-cert}). We then show that attacks recover only part of the failure list, even with seven different searches (\cref{sec:res-attack}). Since the certificate gives the \emph{complete} list, we use it as the training signal: \textbf{certified training} fine-tunes the network on every failing set together with fresh samples from the original noise model (replay), re-runs the certificate, and repeats until it passes, so any network it returns is certified by construction (\cref{sec:method-certtrain,sec:res-certtrain}). For decoders that cannot be retrained, a lookup \textbf{guard} with a proof restores the promise at deployment (\cref{sec:method-guard,sec:res-guard}).

\paragraph{Why this matters for machine learning.} A decoder is a learned function on a combinatorial input space, and the code's promise is a worst-case property over a small, structured part of that space. In fault space, the inputs we must get right are the syndromes of all fault sets with at most $t$ faults (binary fault vectors with at most $t$ ones): a structured $L_0$ ball, the discrete analogue of the sparse (few-pixel) perturbation sets studied for image classifiers \citep{croce2019sparse,levine2020robustness} and of the discrete substitution sets of certified NLP models \citep{jia2019certified}. Certified-robust training minimises a bound on the worst-case loss over the threat ball \citep{wong2018provable}; adversarial training approximates the worst case with an attack \citep{madry2018towards}. Here the ball is small enough at low weight to be enumerated, so the worst case is exact: certified training is adversarial training with the inner maximisation solved exactly over the whole ball, and with a proof, not an attack, as the stopping rule. It is not a new bound-propagation method of the kind used to certify image models. Once the ball can be enumerated, it is the natural algorithm; our contribution is to show that it works, to compare it with its controls and to measure its cost. The setting has three further features that are rare in the robustness literature: attacks can be scored by recall against the complete list of failures; the failures are invisible to i.i.d.\ evaluation (inputs of probability of order $10^{-7}$ per shot) yet set the error rate at low noise; and the effect of training on the worst case can be measured exactly, round by round. At larger weight, where enumeration is out of reach, the same $L_0$ ball is the natural target for complete verifiers based on branch-and-bound \citep{bunel2018unified,wang2021beta}; we leave that to future work. We did not run such a verifier as a baseline: off-the-shelf tools expect a fixed-size continuous input box, while the GNN's input is a graph whose nodes and $k$-nearest-neighbour edges are built from the syndrome itself.

\begin{figure}[t]
  \centering
  \includegraphics[width=0.55\textwidth]{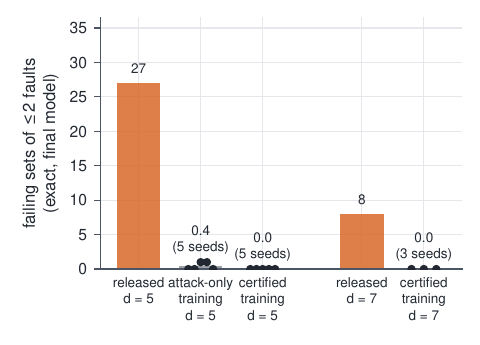}
  \caption{Exact number of failing sets of at most two faults of Lange et al.'s GNN (the code requires 0). Released networks fail at $d=5$ and $d=7$. Short fine-tuning runs on failures found by an attack stop with a failing network in 2 of 5 seeds; certified training reaches 0 in every seed. Dots: individual seeds.}
  \label{fig:teaser}
\end{figure}

\paragraph{Lessons for robustness in ML.} (i) Where the threat model can be enumerated, score attacks by recall against the exact failure list, not by the number of failures found. (ii) Stop adversarial training on a certificate, not on an attack: with the same recipe and budget, short attack-only runs returned a network that still failed on a pair in 2 of 5 seeds, with no sign from the attack, certified training in none (\cref{fig:teaser}), and plain fine-tuning on the same data never removed the failures. (iii) Small discrete threat models with exact answers are useful benchmarks for attacks, verifiers and robust training, because ground truth is available: here attack recall (81\% for the best of seven searches, at most 14\% for our reimplementations of published-style ones) and certificate-stopped against attack-stopped training (5 of 5 against 3 of 5 seeds clean; Fisher's exact test $p=0.44$ with 5 seeds) are measured against the complete failure list, not estimated.

\paragraph{Research questions.} Each is measured on published decoders with their released weights.
\begin{enumerate}[label=\textbf{RQ\arabic*},leftmargin=*,itemsep=2pt,topsep=3pt]
  \item \textbf{(Certify)} Does a published neural decoder correct every set of up to $t$ faults under circuit-level noise? If not, what do the failures look like, and do they matter for the logical error rate?
  \item \textbf{(Attack)} When trying every fault set is too costly, how much of the true list of failures can a search recover for a given number of decoder calls?
  \item \textbf{(Train)} Can training against the exact certificate restore the code's distance, at what cost in accuracy and time, and does it beat training on attack finds?
  \item \textbf{(Guard)} Can we restore the promise at deployment for \emph{any} decoder with a proof, and at what cost in average accuracy, memory and time?
\end{enumerate}

\paragraph{Contributions.} To our knowledge, the first, third and fourth items below are new.
\begin{itemize}[leftmargin=*,itemsep=2pt,topsep=3pt]
  \item \textbf{Exact certificates show the loss.} The first exact, exhaustive pair certificate of the \emph{effective distance} $\deff$ (the size of the smallest fault set a decoder gets wrong) of released neural decoders under circuit-level noise (earlier neural-decoder work estimates it from fitted error-rate curves \citep{baireuther2019neural,chamberland2023techniques}); earlier exact work on effective distance and failure spectra concerns classical decoders \citep{hernando2026correlated,beverland2025failfast,molavi2026analyzing}. Lange et al.'s GNN decoders \citep{lange2025gnn} have effective distance 2 at both $d=5$ and $d=7$, where the code allows 3 and 4. On NVIDIA's noise model, weighted PyMatching itself fails on 588 pairs at $d=5$ (because of its edge weights); NVIDIA's pre-decoders \citep{chamberland2026predecoder} fix most of these but add hundreds of new failing pairs, which remain when the matching weights are taken from $p=10^{-3}$; at $d=7$ the Fast model still fails on one pair (\cref{sec:res-cert,sec:res-nvidia}). An exact search confirms that every circuit we use has the circuit distance our guarantees assume.
  \item \textbf{The loss matters at low noise.} A breakdown of all 35 failing pairs, and a direct stratified simulation at $d=7$: the GNN is 1.25 times worse than MWPM at $p=2\times10^{-4}$ (95\% interval 1.10 to 1.40), with the crossover at $2.44\times10^{-4}$ (95\% interval 2.21 to $2.68\times10^{-4}$, from a bootstrap that respects the samples shared across $p$). Carried to lower $p$ with the same measured failure rates, a computed model predicts a ratio of about 290 at $p=10^{-5}$ (\cref{sec:res-ler,sec:res-direct}); this value is a model prediction, not a measurement.
  \item \textbf{Attacks cannot certify.} The first measurement of how much of the true failure list an attack on a QEC decoder recovers, on three complete lists with 10 seeds and seven searches: annealing on the output margin finds 81\% of the GNN's failing pairs at $d=5$ with 400{,}000 calls, random search 20\%, and our reimplementations of relaxation, policy-gradient and cross-entropy searches at most 14\% (\cref{sec:res-attack}).
  \item \textbf{Certified training removes the pair failures.} The first certified training of QEC decoders by exact enumeration. It certified the $d=5$ GNN in 5 of 5 seeds within 2 to 4 rounds and the $d=7$ GNN in 3 of 3 seeds within 1 to 3 rounds, enumerating all 18.1 million pairs each round (this certifies $\deff\ge3$; triples are out of reach, so at $d=7$ ``low-weight'' means pairs), and NVIDIA's pre-decoders in 3 of 4 runs, at a cost of 2.0 to 5.5\% more held-out failures for NVIDIA's certified runs. Plain fine-tuning on the same data never removed the pair failures (0 of 4 seeds; Fisher $p=0.008$ against certified training), and short attack-stopped runs shipped a still-failing network in 2 of 5 seeds (not significant: Fisher $p=0.44$; \cref{sec:res-certtrain}). In direct simulation the pair-certified $d=7$ networks beat matching at $p=2$ and $3\times10^{-4}$ in all 3 seeds.
  \item \textbf{A guard for deployment, with a proof.} A lookup guard restores correction of up to $t$ faults for \emph{any} decoder without retraining (\cref{thm:guard}), and a meet-in-the-middle construction fits it in memory at $d=7$ (14.65 million entries). Its measured cost is within sampling error; its table depends only on which fault mechanisms exist, not on their rates, and under unmodelled crosstalk it loses its guarantee but not measurable accuracy (\cref{sec:res-guard}). At $d=7$ it is the deployable result: the released GNN plus the guard is 0.48 to 0.51 times matching at $p=1.5$ to $3\times10^{-4}$; pair-certified training lowers this by 0.02 to 0.04, significant at every $p$ for seed 1 and at $1.5\times10^{-4}$ for seed 2 only.
\end{itemize}

\begin{figure}[t]
  \centering
  \includegraphics[width=\textwidth]{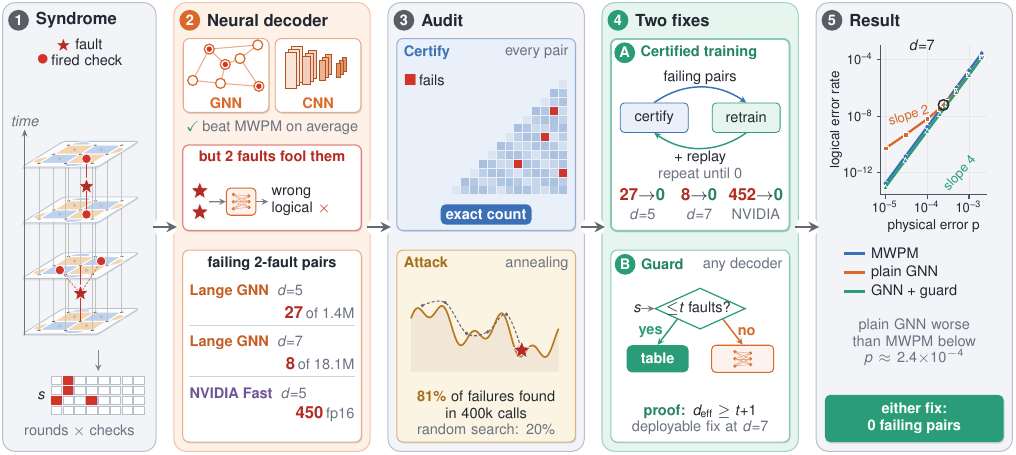}
  \caption{Overview. Left: an exact check of every fault pair finds the pairs that fool a neural decoder, and an annealing search recovers most of them at lower cost. Middle: two fixes. Certified training retrains on the failing pairs and re-certifies until none remain (27 to 0 at $d=5$, 8 to 0 at $d=7$, 452 to 0 for NVIDIA's decoder in fp32 with matching weights from $p=10^{-3}$; the 450 in panel 2 is the released fp16 model with weights from $p=3\times10^{-3}$). Alternatively, the guard answers from a table of every syndrome made by at most $t$ faults and calls the network otherwise, which gives $\deff\ge t+1$ for any decoder. Right: either fix leaves 0 failing pairs; the guard changes accuracy only within sampling error; the inset shows computed error rates at $d=7$ and labels only the leading slopes (the plain GNN also has a sampled triple term, which falls like $p^3$).}
  \label{fig:overview}
\end{figure}

\paragraph{Organisation.} \Cref{fig:overview} shows how the parts fit together. \Cref{sec:related} reviews related work. \Cref{sec:prelim} introduces the surface code, circuit-level noise, detector error models, the decoders we study and the effective distance. \Cref{sec:problem} states the problem and the test model. \Cref{sec:method} gives the certifier, the attacks, certified training, the guard and the low-noise error rate computation. \Cref{sec:setup} describes the experimental setup. \Cref{sec:results} answers the four questions in order. \Cref{sec:discussion} discusses what the results mean for decoder design and deployment, \cref{sec:limitations} lists the limitations, and \cref{sec:conclusion} concludes. The appendices hold full proofs, extended related work, circuit details, decoder wrappers, the full list of failing pairs, full tables, attack details and a reproducibility map.

\section{Related Work}
\label{sec:related}

\paragraph{Quantum error correction.} The surface code stores a logical qubit in a grid of physical qubits and corrects local errors \citep{kitaev2003fault,bravyi1998quantum,dennis2002topological,fowler2012surface}. A code of distance $d$ can correct any set of up to $t=\lfloor (d-1)/2 \rfloor$ faults, if the decoder is good enough \citep{gottesman1997stabilizer}. Google showed that logical errors drop as the code grows \citep{google2023scaling} and later ran a surface code below threshold \citep{google2025below}, the regime promised by the threshold theorem \citep{aharonov1997fault,knill1998resilient,aliferis2006quantum}. Most studies use circuit-level noise, where faults can occur at any gate or measurement, and simulate it with Stim \citep{gidney2021stim}. Rare failures are hard to see by sampling, which motivates targeted search \citep{beverland2025failfast}. We use the same noise models but ask a worst-case question: which small fault sets does a decoder fail on?

\paragraph{Classical decoders and their guarantees.} Minimum-weight perfect matching (MWPM) is the standard surface code decoder, based on Edmonds' blossom algorithm \citep{edmonds1965paths}, with fast tools such as PyMatching and sparse blossom \citep{higgott2022pymatching,higgott2023sparse}. Union-find is faster and still corrects up to $t$ faults \citep{delfosse2021almost}. BP-OSD handles general LDPC codes \citep{panteleev2021degenerate,roffe2020decoding}. Correlated matching uses links between X and Z errors \citep{fowler2013correlated}, but it can lose effective distance below threshold \citep{hernando2026correlated}. Optimal decoding is hard in general \citep{iyer2015hardness}, so practical decoders trade accuracy for speed, and systems may switch between decoders \citep{toshio2025switching}. Matching has a distance guarantee by design on graphlike models with equal weights (\cref{prop:upper}). Neural decoders have none, and we measure whether they keep the distance.

\paragraph{Neural decoders.} Neural networks have decoded surface codes since \citet{torlai2017neural}, followed by early work from \citet{krastanov2017deep}, \citet{varsamopoulos2018decoding}, \citet{baireuther2018machine}, and \citet{chamberland2018deep}. \citet{lange2025gnn} use graph neural networks and beat MWPM under circuit-level noise. AlphaQubit beats strong classical decoders on Google hardware data \citep{bausch2024alphaqubit}, and a later version runs in real time \citep{senior2025scalable}. NVIDIA's pre-decoders remove local errors before matching \citep{chamberland2026predecoder}. Local and convolutional decoders scale to large codes \citep{meinerz2022scalable,gicev2023scalable}, and recurrent decoders target near-term experiments \citep{varbanov2025neural}. \citet{gu2026scalable} scale neural decoders to larger codes, and \citet{yan2026rethink} question what neural decoders add over classical ones. All of these report average logical error rates. We instead certify every fault set up to weight two.

\paragraph{Closest work, and what is new here.} \citet{hernando2026correlated} show that correlated matching, through its reweighting rule, can fail on fault sets of size $(d-1)/2$ under circuit-level noise, which reduces error suppression deep below threshold, and they restore the distance by regularising the reweighting rule. Their work repairs a hand-written rule of one classical decoder, while we certify learned decoders, which have no rule to repair, and restore the distance by training against an exact certificate (or, at deployment, with a black-box guard). \citet{beverland2025failfast} propose a low-parameter ansatz for the failure spectrum, count minimum-weight failing configurations of syndrome circuits exactly, and generalise the splitting method to reach rare events, for bivariate bicycle codes with classical decoders. By contrast, they model and sample the spectrum of classical decoders to predict error rates, while we enumerate its low-weight end exactly for neural decoders and use the resulting failure list as a training signal until the certificate passes. For neural decoders, the effective distance has so far been estimated from fitted error-rate curves: \citet{baireuther2019neural} fit $p^{(d+1)/2}$ to check that a colour-code decoder keeps its distance, \citet{chamberland2023techniques} warn that local neural pre-decoders can lower the effective distance and find $\deff\approx d-2$ for theirs, and \citet{lange2025gnn} report low-weight failures in code-capacity runs. We instead certify released weights exactly, by exhaustive enumeration under circuit-level noise. \citet{maan2023testing} test MWPM and belief-propagation decoders against exhaustive lookup tables for surface codes up to $d=7$ and classify which errors each corrects. By contrast, they test classical decoders against a reference table, while we certify learned decoders on undecomposed circuit-level detector error models, measure attack recall against the exact list, and train against it. \citet{molavi2026analyzing} give Stim circuits a formal semantics and estimate the logical error rate, and its robustness to changed fault probabilities, by systematic enumeration of the error space, for PyMatching, BP-OSD and Relay-BP. We ask a worst-case question (is any small fault set decoded wrong?) about neural networks, measure how much of the answer a black-box attack recovers, and give a fix with a proof.

\paragraph{Adversarial attacks.} Small input changes can flip the output of a neural network \citep{szegedy2014intriguing,goodfellow2015explaining}, and strong attacks are needed to judge a defence \citep{carlini2017towards,madry2018towards}. For QEC, \citet{lenssen2025fooling} attack a decoder with chosen errors, \citet{ikeda2025probing} use reinforcement learning to find faults that break GNN decoders, and \citet{molavi2026analyzing} analyse decoders with formal tools. Attacks give only an upper bound on the effective distance: they cannot show that no failure remains. We pair a black-box attack with exhaustive search, which gives the exact answer at low weight.

\paragraph{Verification and safe fallback.} Neural network verifiers bound outputs over a set of inputs \citep{katz2017reluplex,wong2018provable,wang2021beta}, and randomized smoothing gives probabilistic certificates \citep{cohen2019certified}. These target continuous input balls, while decoder inputs are discrete fault sets. Runtime safety designs pair an unverified controller with a simple trusted one, as in the simplex architecture \citep{sha2001simplicity} and shields for learning agents \citep{alshiekh2018shielding}. Confidence scores can also flag risky inputs \citep{hendrycks2017baseline}. Our guard follows the simplex idea, but its trigger is exact: a lookup on low-weight syndromes, with a proof that distance $t+1$ is restored for any decoder.

\paragraph{Network repair and verifier-in-the-loop training.} Provable repair edits a trained network so that it meets a specification on a finite set of inputs or on polytopes, with minimal or local changes \citep{goldberger2020minimal,sotoudeh2021provable,fu2022sound}. Logic-constrained and counterexample-guided training put constraints or a verifier into the training loop \citep{fischer2019dl2}, and robust training trades average accuracy for worst-case accuracy \citep{tsipras2019robustness,zhang2019theoretically}. Certified training is closest to verifier-in-the-loop training, with three differences. Its stopping rule is a certificate over the whole ball, not a fixed list of counterexamples: a repair of the 27 known failing pairs would say nothing about the new failing pairs that fine-tuning creates, which appeared in every $d=5$ seed. It protects average accuracy by replaying the authors' training stream, not by a minimal weight change. And the certificate needs only black-box queries, while provable repair needs the weights and a piecewise-linear structure, which the GNN's syndrome-dependent graph does not have. We did not run a repair baseline.

\section{Preliminaries}
\label{sec:prelim}

This section defines the objects we use. \Cref{tab:notation} collects the notation.

\begin{table}[t]
  \centering
  \caption{Notation.}
  \label{tab:notation}
  \small
  \begin{tabular}{ll}
    \toprule
    Symbol & Meaning \\
    \midrule
    $d$, $t$ & code distance; $t=\lfloor(d-1)/2\rfloor$ \\
    $p$ & physical error rate (one parameter of the noise model) \\
    $N$, $m$ & number of fault mechanisms; number of detectors \\
    $H\in\{0,1\}^{m\times N}$ & detector matrix: $H_{ij}=1$ if fault $j$ flips detector $i$ \\
    $L\in\{0,1\}^{1\times N}$ & logical matrix: $L_j=1$ if fault $j$ flips the logical observable \\
    $h_j$, $\ell_j$ & column $j$ of $H$ (syndrome of fault $j$ alone) and entry $L_j$ \\
    $p_j$ & probability of fault $j$ \\
    $e\in\{0,1\}^N$, $|e|$ & fault set and its size (number of faults) \\
    $s=He$, $y=Le$ & syndrome and true logical flip (mod 2) \\
    $f:\{0,1\}^m\to\{0,1\}$ & decoder: predicted logical flip \\
    $z(s)\in\mathbb{R}$ & network logit; $f(s)=\mathbf{1}[z(s)>0]$ \\
    $\Fw(w)$ & number of size-$w$ fault sets the decoder gets wrong \\
    $\phi_w$ & conditional failure rate: probability of failure given exactly $w$ faults \\
    $W$, $\Lambda$ & number of faults in a shot; $\Lambda=\sum_jp_j/p$ \\
    $q_j$ & normalised fault weight $p_j/\sum_kp_k$ \\
    $\deff(f)$ & effective distance of decoder $f$ (\cref{def:deff}) \\
    $\mathcal{T}$, $\mathcal{T}_2$ & guard table (syndrome $\mapsto$ logical flip); table of all sets of at most 2 faults \\
    $A(D)$ & faults that flip detector $D$ \\
    $\mu$, $C$, $Q$, $K$, $\theta$ & annealing margin, chains, call budget, steps, temperature \\
    \bottomrule
  \end{tabular}
\end{table}

\subsection{Stabilizer codes and the rotated surface code}
\label{sec:prelim-code}

A stabilizer code \citep{gottesman1997stabilizer} stores $k$ logical qubits in $n$ physical qubits. It is defined by a set of commuting Pauli operators, the \emph{stabilizers}, whose joint $+1$ eigenspace holds the logical information. Measuring a stabilizer does not disturb the stored state, but a Pauli error that anticommutes with it flips the measured value. A \emph{logical operator} commutes with all stabilizers but is not itself a stabilizer; it changes the stored information without being seen. The code distance $d$ is the smallest weight of a logical operator.

The surface code \citep{kitaev2003fault,bravyi1998quantum,dennis2002topological,fowler2012surface} in its rotated form \citep{bombin2007optimal,horsman2012surface,tomita2014low} places $d^2$ data qubits on a $d\times d$ grid. Each face of the grid carries an X-type or Z-type stabilizer on its two or four corner qubits, measured with one ancilla qubit and four (or two) CNOT gates. It stores $k=1$ logical qubit. A logical $X$ operator runs along a row of $d$ qubits and a logical $Z$ along a column, so the distance is $d$. Each stabilizer touches at most four qubits, so the code needs only local gates on a square grid. This locality, together with a high threshold, makes it the main candidate for early fault-tolerant hardware \citep{fowler2012surface,google2025below}.

\subsection{Circuit-level noise and memory experiments}
\label{sec:prelim-noise}

Real devices make errors in every operation, including the gates and measurements used to read the stabilizers. A \emph{circuit-level} noise model puts a random fault after every operation \citep{fowler2012surface,gidney2021stim}. We use two such models (details in \cref{sec:setup} and \cref{app:circuits}). In the first, the standard uniform depolarizing model generated by Stim \citep{gidney2021stim}, every two-qubit gate is followed by a random two-qubit Pauli error with probability $p$, every single-qubit Clifford gate by a random single-qubit Pauli error with probability $p$, every reset and measurement is flipped with probability $p$, and every data qubit suffers a random single-qubit Pauli error with probability $p$ before each round. The second is NVIDIA's model, with 25 parameters for different Pauli channels, all set from a single $p$ \citep{chamberland2026predecoder}. A \emph{space-time fault} is one that flips two detectors that differ both in position and in round; \cref{sec:res-anatomy} defines all fault types.

We study the \emph{memory experiment}: prepare the logical qubit in a $Z$ eigenstate, measure all stabilizers for $r=d$ rounds, then measure all data qubits. The task is to decide whether the final logical $Z$ value was flipped. A decoder fails on a shot if its answer differs from the true flip. The logical error rate $\LER(p)$ is the probability of failure per shot.

\subsection{\texorpdfstring{Detectors, detector error models and the matrices $H$ and $L$}{Detectors, detector error models and the matrices H and L}}
\label{sec:prelim-dem}

A \emph{detector} is a parity of measurement outcomes that is deterministic in the absence of noise, for example the difference between two consecutive measurements of the same stabilizer \citep{gidney2021stim}. A detector \emph{fires} if its value differs from the noiseless value. The vector of all detector values in one shot is the syndrome $s\in\{0,1\}^m$. Detectors carry coordinates: two spatial coordinates for the stabilizer and one time coordinate for the round.

Stim \citep{gidney2021stim} turns a noisy circuit into a \emph{detector error model} (DEM): a list of $N$ independent fault mechanisms. Mechanism $j$ happens with probability $p_j$. When it happens, it flips a fixed set of detectors and may flip the logical observable. We store these effects as two binary matrices: $H\in\{0,1\}^{m\times N}$ with $H_{ij}=1$ if fault $j$ flips detector $i$, and $L\in\{0,1\}^{1\times N}$ with $L_j=1$ if fault $j$ flips the logical observable. A fault set $e\in\{0,1\}^N$ then gives
\begin{equation}
  s = He \pmod 2, \qquad y = Le \pmod 2 .
  \label{eq:syndrome}
\end{equation}
The size of a fault set is $|e|=\sum_j e_j$. We keep every DEM mechanism as one fault, even when it flips more than two detectors (a \emph{hyperedge}); we do not split mechanisms into graph edges. This keeps the count of faults faithful to the circuit: one mechanism is one fault, and throughout the paper a \emph{fault} means one mechanism, not one physical gate error. (Stim merges physical Pauli terms with identical effects into one mechanism, so one mechanism can stand for several physical events; since we do not decompose the model, every physical Pauli term maps to exactly one mechanism.) No failing pair we report is a single physical event: by Stim's error explanation, the two mechanisms of each of the 35 failing GNN pairs never come from the same noise channel (\texttt{62\_pair\_physical\_sources.py}), so each needs two separate physical errors and the pair probability $\propto p^2$ is correct. \emph{Sensitivity to the counting convention.} Counting physical faults instead of mechanisms gives the same effective distances: two physical faults map to at most two mechanisms (zero or one if they merge), so a mechanism certificate also certifies physical pairs, and each failing pair is realised by two physical faults from different channels. In a decomposed DEM a hyperedge fault is split into graphlike parts, so one physical fault can count as two; counts in that convention would differ, and we did not compute them.

\begin{example}[A three-qubit repetition code]
\label{ex:rep}
Take three data qubits, two checks $Z_1Z_2$ and $Z_2Z_3$, one round, and only bit-flip faults $X_1,X_2,X_3$. The two checks are the detectors, so $m=2$, $N=3$ and
\[
H=\begin{pmatrix}1&1&0\\0&1&1\end{pmatrix},\qquad L=\begin{pmatrix}1&0&0\end{pmatrix},
\]
where the logical observable is the value of qubit 1. Fault $X_1$ fires detector 1 and flips the logical. The fault set $e=(0,1,1)$ ($X_2$ and $X_3$) gives $s=(1,1)\oplus(0,1)=(1,0)$ and $y=0$. The single fault $X_1$ gives the same syndrome $s=(1,0)$ but $y=1$. No decoder can answer both correctly, so some fault set of size at most 2 is always decoded wrong. This code has $d=3$ and $t=1$, and the example is the smallest case of the bound $\deff\le t+1$ of \cref{prop:upper}.
\end{example}

At the sizes we study, the uniform model gives $N=219$, $1{,}677$ and $6{,}023$ faults and $m=24$, $120$ and $336$ detectors for $d=3,5,7$ (\cref{tab:sizes}).

\subsection{Decoders}
\label{sec:prelim-decoders}

A decoder is a function $f:\{0,1\}^m\to\{0,1\}$ that predicts the logical flip from the syndrome. It fails on a fault set $e$ if $f(He)\neq Le$.

\paragraph{Minimum-weight perfect matching.} If every fault flips at most two detectors, the DEM is a graph: detectors are nodes and faults are edges, with weight $\log((1-p_j)/p_j)$. MWPM finds the lightest set of edges whose endpoints are exactly the fired detectors, and predicts the logical flip of that set \citep{dennis2002topological}; the matching is found with Edmonds' blossom algorithm \citep{edmonds1965paths}. Faults that flip more than two detectors are split into graph edges first. We write MWPM for the algorithm and PyMatching for its implementation; ``matching'' means MWPM. PyMatching with sparse blossom does this in near-linear time \citep{higgott2022pymatching,higgott2023sparse}. When the DEM is a graph and all faults have equal weight, the lightest explanation is also the one with fewest faults, which gives the distance guarantee of \cref{prop:upper}. Our DEMs contain hyperedges, which Stim's decomposition (required by PyMatching) splits into graph edges, and their probabilities $p_j$ differ by a factor of up to about 87 in the uniform model (the matching weights by a factor of up to 1.9; \texttt{36\_trace\_numbers.py}); for PyMatching on these models the distance is therefore established by our certificate, not by \cref{prop:upper}.

\paragraph{Neural decoders.} A neural decoder is a network trained on sampled pairs $(s,y)$ to predict $y$ from $s$. It outputs a logit $z(s)$ and predicts $f(s)=\mathbf{1}[z(s)>0]$. \citet{lange2025gnn} turn each fired detector into a graph node with its type (X or Z) and its space-time coordinates, connect each node to its 10 nearest neighbours, and run seven graph convolution layers (GraphConv, \citealp{morris2019weisfeiler}) followed by mean pooling and a small multilayer perceptron. Their models were trained on uniform circuit-level noise at $p$ between $10^{-3}$ and $5\times10^{-3}$.

\paragraph{Pre-decoders.} A pre-decoder is a network that removes some errors before a classical decoder runs. NVIDIA's Ising pre-decoders \citep{chamberland2026predecoder} are 3D convolutional networks with a receptive field of 9 (Fast) or 13 (Accurate). The network predicts local corrections; these are applied to the syndrome, and PyMatching decodes what remains. The final answer is the network's logical flip XOR PyMatching's answer on the residual syndrome. The pre-decoder is a neural decoder in our sense: the whole pipeline maps a syndrome to a logical flip and has no built-in guarantee.

\subsection{Effective distance and the failure spectrum}
\label{sec:prelim-deff}

\begin{definition}[Effective distance and failure counts]
\label{def:deff}
For a decoder $f$ on a fault model $(H,L)$, the failure count at size $w$ is
\[
\Fw(w)=\bigl|\{e:\ |e|=w,\ f(He)\neq Le\}\bigr| .
\]
The effective distance is $\deff(f)=\min\{w:\Fw(w)>0\}$, the size of the smallest fault set that $f$ decodes wrong. The list $\Fw(1),\Fw(2),\dots$ is the failure spectrum of $f$.
\end{definition}

The effective distance of a specific decoder has been studied before, for example for correlated matching \citep{hernando2026correlated}, and \citet{beverland2025failfast} define the failure spectrum (the fraction of fault sets of each size that fail) and fit it with an ansatz. We use their term; what is ours is the exact computation of its low-weight entries for black-box neural decoders.

The effective distance is a worst-case property: one failing fault set of size $w$ is enough to make $\deff\le w$. The next lemma is simple, but every guarantee in this paper rests on it. It is the circuit-level form of the standard fact that a code of distance $d$ corrects $t$ errors \citep{gottesman1997stabilizer}. We say the fault model has \emph{circuit distance at least} $d$ if every fault set $e$ with $He=0$ and $Le=1$ has $|e|\ge d$, and circuit distance \emph{exactly} $d$ if, in addition, such a set with $|e|=d$ exists. We prove the lower bound for every circuit we use by an exact search (\cref{sec:setup-codes,app:circuits}).

\begin{lemma}[Unique answer for small fault sets]
\label{lem:unique}
If the fault model has circuit distance at least $d$, and fault sets $e,e'$ each have at most $t$ faults and the same syndrome, then $Le=Le'$.
\end{lemma}
\begin{proof}
The set $e\oplus e'$ has at most $2t<d$ faults and syndrome $He\oplus He'=0$. If $L(e\oplus e')=1$, it would be an undetectable logical error with fewer than $d$ faults, which the circuit distance rules out. So $Le\oplus Le'=0$.
\end{proof}

\begin{proposition}[The best possible effective distance]
\label{prop:upper}
Let $d$ be odd, $d=2t+1$, as for all codes in this paper. Under circuit distance exactly $d$, every decoder has $\deff\le t+1$. If the DEM is graphlike (every fault flips at most two detectors) and all faults have equal weight, MWPM reaches $\deff=t+1$.
\end{proposition}
The proof is in \cref{app:proofs}. Our DEMs are neither graphlike nor equally weighted, so the second part does not apply to them directly; our certificate shows that PyMatching still corrects every set of up to $t$ faults on the uniform model at $d=3$, $d=5$ and $d=7$ (\cref{sec:setup-validation}; at $d=7$ with the matching graph rebuilt at each $p$, \cref{sec:res-direct}), while on NVIDIA's model it does not (\cref{sec:res-nvidia}). We call a decoder \emph{distance-preserving} if $\deff=t+1$.

\paragraph{How the error rate depends on the spectrum.} Let $W=|e|$ be the random number of faults in a shot. Faults are independent, so $W$ follows a Poisson-binomial law with parameters $p_1,\dots,p_N$ \citep{le1960approximation}. Let $\phi_w=\Pr[f(He)\neq Le\mid W=w]$. Then, by the law of total probability,
\begin{equation}
  \LER(p)=\sum_{w\ge1} P(W=w;\,p)\, \phi_w .
  \label{eq:spectrum}
\end{equation}
Given $W=w$, the fault set $e$ has probability proportional to $\prod_{j\in e}p_j/(1-p_j)$. At low $p$ this is proportional to $\prod_{j\in e}q_j$ with $q_j=p_j/\sum_k p_k$, which does not depend on $p$ in the uniform model because every $p_j$ is a fixed multiple of $p$ to first order (\cref{app:circuits}). NVIDIA's model also sets all 25 parameters from one $p$, but we report its results only at fixed values of $p$ and do not use \cref{eq:spectrum} for it. So $\phi_w$ is (to first order) a property of the decoder alone, and $\phi_w=0$ exactly when $\Fw(w)=0$. With $\Lambda=\sum_j p_j/p$ the expected number of faults per unit $p$, the Poisson approximation \citep{le1960approximation} gives
\begin{equation}
  P(W=w;\,p)\approx \frac{(\Lambda p)^w}{w!}\,e^{-\Lambda p} .
  \label{eq:poisson}
\end{equation}
We use this approximation only for exposition and for the rough thresholds of \cref{app:whyd7}; every error rate we report uses the exact Poisson-binomial law. In the uniform model, $\Lambda\approx 860$ at $d=5$ and $\Lambda\approx 2{,}430$ at $d=7$. At low $p$ the first nonzero term of \cref{eq:spectrum} dominates, so $\LER(p)\propto p^{\deff}$, which generalises the usual $p^{t+1}$ scaling of matching \citep{fowler2012surface}. A distance-preserving decoder at $d=7$ has $\LER\propto p^4$; one with $\deff=2$ has a term $\propto p^2$ that eventually wins, however small $\phi_2$ is.

\section{Problem Formulation}
\label{sec:problem}

\paragraph{Worst-case reliability.} The usual benchmark reports $\LER(p)$ at a few training-like values of $p$. We instead ask for the failure spectrum at small sizes:
\begin{equation}
  \text{find } \Fw(w)\ \text{and the list }\{e:|e|=w,\ f(He)\neq Le\}\ \text{for } w=1,\dots,t .
  \label{eq:goal}
\end{equation}
A decoder is distance-preserving if this list is empty for all $w\le t$. Because the list is a property of the decoder and the fault model, not of $p$, one answer covers every noise level at which the fault model's structure ($H$ and $L$) stays the same, for the decoder as built. (PyMatching, and the NVIDIA pipelines that contain it, take their edge weights from the DEM at one $p$: $10^{-3}$ for the uniform model and $3\times10^{-3}$ for NVIDIA's.)

\paragraph{Test model.} We treat the decoder as a black box that we can query on any syndrome. For the certifier and random search we need only the predicted flip $f(s)$. For the annealing attack we also read the network's logit $z(s)$, but never its weights or gradients. Queries are made only on syndromes that come from real fault sets $e$, so every reported failure is physically possible and has a known true answer $Le$. We do not consider syndromes that no fault set can produce. This model matches how a hardware team would test a supplied decoder before deploying it.

\paragraph{What ``certify'' means.} A certificate for size $w$ is the exact value of $\Fw(w)$, obtained by evaluating the decoder on every fault set of that size. If $\Fw(1)=\dots=\Fw(w)=0$, this is a proof, for this fault model and this trained network, that $\deff>w$. If some $\Fw(w)>0$, the certificate gives $\deff$ exactly together with the full list of smallest failing sets. A certificate is not a statistical estimate and has no error bar. It is exact only up to two assumptions: that the decoder is deterministic, and that the fault model is the one the decoder will meet. For the GNN we re-evaluated all 35 failing pairs on CPU and GPU with batch sizes 1, 7 and 1{,}024: the logits differed by at most $7.7\times10^{-5}$ and no prediction changed (\texttt{27\_determinism.py}). For NVIDIA's pipelines we re-evaluated all 731 failing pairs at $d=5$, the failing pair at $d=7$ and 20{,}000 random pairs per model and distance, in half precision (fp16) on the GPU with batch sizes 1, 7 and 1{,}024 and in fp32 on GPU and CPU (\texttt{37\_nvidia\_determinism.py}). The batch size changed no prediction. Switching from the released fp16 to fp32 changed at most one prediction per model: one certified failing pair of Fast and one of Accurate at $d=5$ decode correctly in fp32 on the GPU. The $d=7$ Fast pair fails in every setting. Our NVIDIA counts are for the released fp16 setting. A certificate on one noise model says nothing about faults that this model does not contain, for example leakage.

\paragraph{The guard problem.} Given any decoder $f$, build a decoder $g$ such that (i) $\deff(g)\ge t+1$ for every $f$, and (ii) $g(s)=f(s)$ on as many syndromes as possible, so that the network's average accuracy is kept. \Cref{sec:method-guard} gives a $g$ that overrides $f$ only on syndromes that some set of at most $t$ faults can produce.

\section{Method}
\label{sec:method}

\subsection{Exact certification by enumeration}
\label{sec:method-cert}

The certifier (\cref{alg:cert}) lists every fault set of size $w$, computes its syndrome and true flip with \cref{eq:syndrome}, runs the decoder, and counts failures. It works on batches: for each batch of $B$ fault sets it builds the $B\times m$ syndrome matrix by XOR of rows of $H^\top$, calls the decoder once on the whole batch, and compares with the true flips. \Cref{alg:cert} returns the failing sets; our implementation stores up to 10 examples per size, and the full lists come from a second enumeration that keeps every failing set (\cref{app:repro}).

\begin{algorithm}[t]
  \caption{Exact certificate of the failure spectrum up to size $w_{\max}$}
  \label{alg:cert}
  \begin{algorithmic}[1]
    \REQUIRE fault model $(H,L)$ with $N$ faults; decoder $f$; maximum size $w_{\max}$; batch size $B$
    \ENSURE failure counts $\Fw(1..w_{\max})$ and failing lists $\mathcal{E}_w$
    \FOR{$w=1$ \textbf{to} $w_{\max}$}
      \STATE $\Fw(w)\gets0$; $\mathcal{E}_w\gets\emptyset$
      \FOR{each batch $\mathcal{B}$ of $B$ index sets $\{j_1<\dots<j_w\}\subseteq[N]$ in lexicographic order}
        \STATE $S\gets$ rows $h_{j_1}\oplus\dots\oplus h_{j_w}$ for all sets in $\mathcal{B}$ \hfill ($B\times m$ syndromes)
        \STATE $Y\gets$ entries $\ell_{j_1}\oplus\dots\oplus\ell_{j_w}$ for all sets in $\mathcal{B}$ \hfill (true flips)
        \STATE $\hat Y\gets f(S)$ \hfill (one batched decoder call)
        \STATE $\mathcal{E}_w\gets\mathcal{E}_w\cup\{\text{sets in }\mathcal{B}\text{ with }\hat Y\neq Y\}$; $\Fw(w)\gets|\mathcal{E}_w|$
      \ENDFOR
    \ENDFOR
    \STATE $\deff\gets\min\{w:\Fw(w)>0\}$, or ``$>w_{\max}$'' if all counts are zero
    \STATE \textbf{return} $\Fw$, $\{\mathcal{E}_w\}$, $\deff$
  \end{algorithmic}
\end{algorithm}

\paragraph{Correctness.} \Cref{alg:cert} evaluates $f$ on every set of each size exactly once, so the counts are exact by construction. The only source of error would be a wrong fault model or a wrong decoder wrapper; \cref{sec:setup-validation} checks both.

\paragraph{Cost.} The cost is $\binom{N}{w}$ decoder calls for size $w$. For pairs this is $1.4\times10^6$ calls at $d=5$ and $1.81\times10^7$ at $d=7$; for triples at $d=7$ it would be $3.6\times10^{10}$ (\cref{tab:sizes}). Building syndromes costs $O(\binom{N}{w}\,w\,m)$ bit operations and is negligible next to the network. On our laptop the full pair check took 198 seconds at $d=5$ and 2{,}709 seconds (45 minutes) at $d=7$ for Lange's GNN, and 53 seconds (Fast) and 83 seconds (Accurate) at $d=5$ for NVIDIA's pre-decoders. The cost does not depend on $p$: one certificate covers all noise levels for the decoder as built.

\paragraph{Batching.} We use $B=50{,}000$ sets per batch for the GNN and $20{,}000$ for the NVIDIA pipeline, limited by the 4\,GB of GPU memory, and $200{,}000$ for PyMatching alone. Empty syndromes are mapped to ``no flip'' without calling the network, as in both original code bases. The NVIDIA $d=7$ run writes a checkpoint after every block of rows, so that it can resume after a crash; the final count does not depend on the checkpoints.

\subsection{Searching for failures}
\label{sec:method-attack}

Above $w=2$ at $d=7$, enumeration is too costly, so we search. Both searches work on physical fault sets of a fixed size $w$, never on raw syndrome bits.

\paragraph{Random search.} Draw $w$ distinct faults uniformly at random, in batches of 4{,}096 sets, and record every set the decoder gets wrong. This is the baseline: it is what sampling-based testing does, without the bias toward likely faults.

\paragraph{Simulated annealing on the logit margin.} We use simulated annealing \citep{kirkpatrick1983optimization}. For a fault set $e$ with true flip $y=Le$, define the margin
\begin{equation}
  \mu(e)=\begin{cases} z(He) & \text{if } y=1,\\ -z(He) & \text{if } y=0.\end{cases}
  \label{eq:margin}
\end{equation}
The margin is positive when the decoder is right and negative exactly when it fails. Annealing (\cref{alg:anneal}) treats $\mu$ as an energy and runs $C=512$ chains in parallel. A move replaces one randomly chosen fault of the set by a uniformly random other fault; moves that create a repeated fault are rejected. A move is accepted if it lowers the margin, and otherwise with probability $\exp(-\Delta\mu/\theta)$. The temperature $\theta$ falls linearly from about $\theta_0=2$ to about $10^{-3}$ over the run. Every chain state with $\mu<0$ is recorded. The search uses only logits; it needs no gradients and no access to the network's structure.

\begin{algorithm}[t]
  \caption{Parallel simulated annealing for failing fault sets of size $w$}
  \label{alg:anneal}
  \begin{algorithmic}[1]
    \REQUIRE fault model $(H,L)$; logit function $z$; size $w$; budget $Q$ calls; chains $C$; start temperature $\theta_0$
    \ENSURE set $\mathcal{F}$ of failing fault sets found
    \STATE draw $C$ random sets $e^{(1)},\dots,e^{(C)}$ of $w$ distinct faults; compute $\mu^{(c)}\gets\mu(e^{(c)})$ by \cref{eq:margin}
    \STATE $K\gets\lfloor Q/C\rfloor-1$; $\mathcal{F}\gets\emptyset$
    \FOR{$k=0$ \textbf{to} $K-1$}
      \STATE $\theta\gets \theta_0(1-k/K)+10^{-3}$
      \FOR{each chain $c$ in parallel}
        \STATE $e'\gets e^{(c)}$ with one random position replaced by a random fault in $[N]$
        \STATE \textbf{if} $e'$ has a repeated fault \textbf{then} $e'\gets e^{(c)}$
        \STATE $\mu'\gets\mu(e')$ \hfill (one batched call for all chains)
        \STATE \textbf{if} $\mu'<\mu^{(c)}$ or $u<\exp(-(\mu'-\mu^{(c)})/\theta)$ with $u\sim U[0,1]$ \textbf{then} $e^{(c)},\mu^{(c)}\gets e',\mu'$
        \STATE \textbf{if} $\mu^{(c)}<0$ \textbf{then} $\mathcal{F}\gets\mathcal{F}\cup\{e^{(c)}\}$
      \ENDFOR
    \ENDFOR
    \STATE \textbf{return} $\mathcal{F}$
  \end{algorithmic}
\end{algorithm}

\paragraph{Why the margin helps.} A random pair of faults is almost always far from the decision boundary. The margin gives a graded signal: sets on which the network is less sure are closer to a failure, and the chain can move toward them one fault at a time. Faults that take part in one failing set often take part in others (\cref{sec:res-anatomy}), which a local search can exploit.

\paragraph{Measuring recall.} At $d=5$ we know all 27 failing pairs from the certificate. This lets us measure the \emph{recall} of a search: the fraction of the true failure list it recovers for a given budget of decoder calls. \Cref{app:attack} gives every setting.

\subsection{Certified training}
\label{sec:method-certtrain}

The certificate returns the complete list of failing sets, so it can serve as a training signal (\cref{alg:certtrain}). Starting from the released weights, each round fine-tunes the network with its authors' recipe (binary cross-entropy, Adam \citep{kingma2015adam} at learning rate $10^{-5}$, fresh Stim samples at $p=1$ to $5\times10^{-3}$, empty syndromes skipped); this stream of normal data is the replay that protects average accuracy. The \emph{hard set} $\mathcal{H}$ holds every failing set found so far, starting with the certificate's list. Each step adds 100 sets drawn uniformly from $\mathcal{H}$ to the 1{,}000 normal samples, and their mean loss is added with weight 1. After $S=2{,}000$ steps we re-run the exact certificate over all singles and pairs, add every failing set to $\mathcal{H}$, and stop when none fails. Any network the loop returns is certified by construction: at $d=5$ this is the full guarantee $\deff=t+1=3$; at $d=7$ it certifies $\deff\ge3$, since triples ($3.6\times10^{10}$) are out of reach. In the language of robust training, \cref{alg:certtrain} is adversarial training whose inner maximisation over the $L_0$ ball is solved exactly by enumeration, and whose stopping rule is a proof rather than an attack. As a control, \emph{attack-only training} uses the same loop, but builds $\mathcal{H}$ from failures found by annealing ($4\times10^5$ calls per round) and stops when the attack finds nothing, as an attack-based pipeline would; we still certify it after every round, for evaluation only.

\begin{algorithm}[t]
  \caption{Certified training (exact certificate as the training signal)}
  \label{alg:certtrain}
  \begin{algorithmic}[1]
    \STATE {\bfseries Input:} network $f_\theta$ (released weights), fault model $(H,L)$, radius $w\le t$, steps per round $S$
    \STATE $\mathcal{F}\gets\{e:|e|\le w,\ f_\theta(He)\neq Le\}$ \hfill (exhaustive certificate)
    \STATE $\mathcal{H}\gets\mathcal{F}$
    \WHILE{$\mathcal{F}\neq\emptyset$}
      \FOR{$S$ steps}
        \STATE batch $\gets$ fresh i.i.d.\ circuit samples (replay of normal data) $\cup$ uniform draws from $\mathcal{H}$
        \STATE gradient step on the binary cross-entropy of the batch
      \ENDFOR
      \STATE $\mathcal{F}\gets\{e:|e|\le w,\ f_\theta(He)\neq Le\}$; \ $\mathcal{H}\gets\mathcal{H}\cup\mathcal{F}$
    \ENDWHILE
    \STATE {\bfseries return} $f_\theta$ \hfill (certified: no failing set of at most $w$ faults)
  \end{algorithmic}
\end{algorithm}

\subsection{The guard}
\label{sec:method-guard}

By \cref{lem:unique}, every syndrome that some set of at most $t$ faults can produce has exactly one right answer. So we can store that answer. This is bounded-distance decoding in the language of classical coding theory, and lookup-table decoders that store the correction of every low-weight syndrome are standard for small codes \citep{tomita2014low}; switching between a fast and a slower decoder has also been proposed for speed and accuracy \citep{toshio2025switching}. \Cref{thm:guard} is therefore a simple observation. We state it because of what it gives: an exact fallback in front of an \emph{arbitrary} decoder, with no retraining and no access to the network's internals.

\begin{theorem}[The guard restores distance $t+1$]
\label{thm:guard}
Let the fault model have circuit distance at least $d$. Let $\mathcal{T}$ map each syndrome $He$ with $|e|\le t$ to $Le$. For any decoder $f$, define the guarded decoder
\[
g(s)=\begin{cases}\mathcal{T}[s] & \text{if } s\in \mathcal{T},\\ f(s) & \text{otherwise.}\end{cases}
\]
Then $\deff(g)\ge t+1$. If the circuit distance is exactly $d$ and $d$ is odd, $\deff(g)=t+1$.
\end{theorem}
\begin{proof}[Proof sketch]
$\mathcal{T}$ is well defined by \cref{lem:unique}: two sets of at most $t$ faults with the same syndrome have the same logical flip. If $|e|\le t$, then $s=He$ is a key of $\mathcal{T}$ and $g(s)=\mathcal{T}[s]=Le$, so $g$ is right on every set of at most $t$ faults. The upper bound is \cref{prop:upper}. The full proof is in \cref{app:proofs}.
\end{proof}

\Cref{alg:guard} gives the construction. When the table is built we check \cref{lem:unique} on every collision: if two sets give the same syndrome but different flips, the build stops. For a full table this check rules out every logical error of size at most $2t$. For the pair table used at $d=7$ it rules out logical errors of at most 4 faults; \cref{prop:guard3} also needs the absence of logical errors of 5 and 6 faults, which comes from a separate exact search (\cref{app:circuits}).

\begin{algorithm}[t]
  \caption{Exact guard for any decoder}
  \label{alg:guard}
  \begin{algorithmic}[1]
    \REQUIRE fault model $(H,L)$; $t$; decoder $f$
    \STATE \textbf{Build:} $\mathcal{T}\gets\{0\mapsto 0\}$
    \FOR{$w=1$ \textbf{to} $t$, and each set $e$ with $|e|=w$}
      \STATE $s\gets He$; $y\gets Le$
      \STATE \textbf{if} $s\in \mathcal{T}$ and $\mathcal{T}[s]\neq y$ \textbf{then} stop: circuit distance is below $2t+1$
      \STATE $\mathcal{T}[s]\gets y$
    \ENDFOR
    \STATE \textbf{Query} $g(s)$: \textbf{if} $s\in \mathcal{T}$ \textbf{return} $\mathcal{T}[s]$ \textbf{else return} $f(s)$
  \end{algorithmic}
\end{algorithm}

\paragraph{Where the guard steps in.} The guard overrides the network only on syndromes that have an explanation with at most $t$ faults, and only when the network disagrees with that explanation. It does not replace the network by MWPM: on a syndrome made by $t+1$ or more faults, $g$ uses the network unless the syndrome also has a short explanation. On such a shot the short explanation can be the wrong one while the network is right, so in principle the guard can raise the error rate; this is a cost on shots with more than $t$ faults, not a failure of the guarantee. The cost is also small at low noise. A changed answer needs a shot with at least $t+1$ faults, so the extra error rate is at most $P(W\ge t+1)$. This bound falls like $p^{t+1}$, the same order as the error rate of a distance-preserving decoder, and the real cost is a tiny fraction of it, because a short explanation must also exist and differ from the network's answer. \Cref{sec:res-guard} measures how often it happens.

\paragraph{Cost of the table.} The table has at most $\sum_{w\le t}\binom{N}{w}$ entries. At $d=5$ ($t=2$) this is $1.4\times10^6$; at $d=7$ ($t=3$) it is $3.6\times10^{10}$, too large for a laptop. A query is one hash lookup on the packed syndrome bits.

\subsection{\texorpdfstring{A meet-in-the-middle guard for $t=3$}{A meet-in-the-middle guard for t=3}}
\label{sec:method-guard3}

At $d=7$ we store only the syndromes of at most two faults, $\mathcal{T}_2$, and recover three-fault syndromes at query time (\cref{alg:guard3}), in the spirit of meet-in-the-middle search \citep{diffie1977exhaustive}. The construction and \cref{prop:guard3} are ours. Let $s$ be a syndrome not in $\mathcal{T}_2$. Take its first fired detector $D$. For each fault $a$ that flips $D$, look up $s\oplus h_a$ in $\mathcal{T}_2$. If a lookup hits, answer $\mathcal{T}_2[s\oplus h_a]\oplus\ell_a$.

\begin{algorithm}[t]
  \caption{Meet-in-the-middle guard for $t=3$}
  \label{alg:guard3}
  \begin{algorithmic}[1]
    \REQUIRE table $\mathcal{T}_2$ of all syndromes of at most 2 faults (including $0\mapsto0$); lists $A(D)=\{a: H_{Da}=1\}$; decoder $f$; syndrome $s$
    \IF{$s\in \mathcal{T}_2$}
      \STATE \textbf{return} $\mathcal{T}_2[s]$ \hfill (covers $s=0$)
    \ENDIF
    \STATE $D\gets$ index of the first fired detector of $s$
    \FOR{each fault $a\in A(D)$}
      \IF{$s\oplus h_a\in \mathcal{T}_2$}
        \STATE \textbf{return} $\mathcal{T}_2[s\oplus h_a]\oplus \ell_a$
      \ENDIF
    \ENDFOR
    \STATE \textbf{return} $f(s)$
  \end{algorithmic}
\end{algorithm}

\begin{proposition}[Exactness of the meet-in-the-middle guard]
\label{prop:guard3}
With circuit distance at least 7, the decoder of \cref{alg:guard3} is right on every fault set of at most 3 faults, for any $f$. So its effective distance is at least 4.
\end{proposition}
\begin{proof}[Proof sketch]
Sets of at most 2 faults are in $\mathcal{T}_2$. If $|e|=3$ and $s\neq0$, an odd number of the faults in $e$ flip $D$, so some $a\in e$ flips $D$, and $e\setminus\{a\}$ is a pair with syndrome $s\oplus h_a\in \mathcal{T}_2$. Whatever explanation $e'$ the guard finds has at most 3 faults and syndrome $s$, so $|e\oplus e'|\le6<7$ and $Le'=Le$. The full proof is in \cref{app:proofs}.
\end{proof}

\paragraph{Memory and latency.} The table holds at most $1+N+\binom{N}{2}=18{,}141{,}277$ syndromes at $d=7$. Many pairs share a syndrome, so only 14{,}650{,}302 distinct keys remain, built in about 10 seconds (10.3 seconds in \cref{tab:timing}; 11 and 13 seconds in two other runs). A query costs one lookup if the syndrome has at most two faults, and at most $1+|A(D)|$ lookups otherwise, where $|A(D)|$ is the number of faults that flip detector $D$. Our implementation is a Python dictionary and is not tuned for speed; \cref{sec:res-timing} reports its measured wall-clock cost.

\subsection{Exact low-noise error rates from the failure spectrum}
\label{sec:method-ler}

Below about $p=10^{-4}$ failures are too rare to count by direct sampling: at $d=7$ and $p=10^{-5}$ the error rate of MWPM is about $1.8\times10^{-13}$. We therefore evaluate \cref{eq:spectrum} term by term. The values at low $p$ are computed, not measured: they rest on the exact pair term, on exact zeros, and on sampled conditional failure rates, which are point estimates with sampling error, not bounds.

\begin{itemize}[leftmargin=*,itemsep=2pt,topsep=2pt]
  \item $P(W=w;p)$ is computed exactly from the Poisson-binomial law of the $N$ fault probabilities at each $p$, by the standard dynamic program over faults (the coefficients of $\prod_j(1-p_j+p_jx)$), over the full range of $w$.
  \item For $w\le t$, every guarded decoder has $\phi_w=0$ exactly (\cref{thm:guard,prop:guard3}). For MWPM, $\phi_1=\phi_2=0$ is exact at $d=5$ and $d=7$ (certificates on all singles and pairs; at $d=7$ with the weights used in the direct simulation). At $d=7$ its $\phi_3$ is \emph{sampled}, not certified: 0 failures in $3\times10^7$ triples, so the point value is 0 and the 95\% Wilson upper end (\cref{eq:wilson}), $1.3\times10^{-7}$, enters the upper end of MWPM's band.
  \item For the plain GNN, $\phi_1=0$ and $\phi_2$ follows from the certificate, exactly to first order in $p$:
  \begin{equation}
    \phi_2=\frac{\sum_{\{a,b\}\in\mathcal{E}_2} q_a q_b}{\sum_{a<b} q_a q_b},
    \label{eq:f2}
  \end{equation}
  with $q_j=p_j/\sum_k p_k$. This gives $\phi_2=7.12\times10^{-7}$ at $d=5$ and $1.79\times10^{-7}$ at $d=7$.
  \item At $d=7$ and $w=3$ to 10, $\phi_w$ of all three decoders comes from the direct stratified simulation (\cref{sec:res-direct}): fault sets drawn from the exact conditional law, $3\times10^7$ at $w=3$ and 4 and down to $2\times10^5$ at $w=9,10$ (\texttt{35\_ler\_curves\_v3.py}). For the GNN this gives $\phi_3=7.0\times10^{-7}$ (21 failures in $3\times10^7$ triples). The exact contribution of the 1{,}132 known failing triples, $\phi_3\ge1.6\times10^{-9}$ by the same formula with triples, is a strict lower bound and sets the lower end of the band. A curve that uses only the first 594 known triples for $\phi_3$ is a lower bound for the GNN (dashed in \cref{fig:direct}).
  \item For larger $w$, $\phi_w$ is estimated from random fault sets of size $w$ drawn in proportion to the $q_j$ (a \emph{first-order sampler}: it draws faults one after another, each in proportion to $q_j$): $10^5$ sets per size at $d=5$ ($w=3,\dots,12$) and at $d=7$ ($w=11,\dots,20$).
  \item The remaining mass $P(W>w_{\max})$ ($w_{\max}=12$ at $d=5$, $20$ at $d=7$) is at most $4.6\times10^{-8}$ (at $d=7$, $p=2\times10^{-3}$), less than $10^{-3}$ of every logical error rate in \cref{tab:ler-full} (but not small next to the pair term at $p\ge10^{-3}$). We add it to the upper end of every band as if every such shot failed, and leave it out of the point value.
\end{itemize}

For each sampled $\phi_w$ with $k$ failures out of $M$ sets we use the 95\% Wilson score interval \citep{wilson1927probable}
\begin{equation}
  \frac{\hat\phi+\frac{z^2}{2M}\pm z\sqrt{\frac{\hat\phi(1-\hat\phi)}{M}+\frac{z^2}{4M^2}}}{1+\frac{z^2}{M}},\qquad \hat\phi=k/M,\ z=1.96,
  \label{eq:wilson}
\end{equation}
and add the per-size lower and upper ends, weighted by $P(W=w;p)$, to get the band for $\LER(p)$. We call this an approximate 95\% band. Adding the ends is exact coverage only if all per-size intervals hold at once; it is close to the truth when one term dominates, which is the case at low $p$. At $p\ge10^{-3}$, where direct sampling works, the computed and sampled rates agree within their intervals (\cref{sec:res-ler}). The sampling of size-$w$ sets draws faults one after another without replacement, with probability proportional to $q_j$; this matches the conditional law of \cref{sec:prelim-deff} to first order in $p$ (\cref{sec:limitations}).

\section{Experimental Setup}
\label{sec:setup}

\subsection{Codes and noise models}
\label{sec:setup-codes}

\paragraph{Uniform depolarizing noise (Stim).} For Lange's decoders we use the circuit that Stim generates with \texttt{surface\_code:rotated\_memory\_z}, $d$ rounds, and the four noise options \texttt{after\_clifford\_depolarization}, \texttt{before\_measure\_flip\_probability}, \texttt{after\_reset\_flip\_probability} and \texttt{before\_round\_data\_depolarization} all set to $p$. This is the model on which Lange et al.\ trained. The DEM is built without decomposition, so each mechanism is one fault. Stim's searches \citep{gidney2021stim} find undetectable logical errors of exactly $d$ faults at $d=3,5,7$, so the circuit distance is at most $d$. Stim describes its hyperedge search as heuristic, so for the lower bound we use an exact search of our own (\cref{app:circuits}): it proves that no undetectable logical error has at most 2, 4 or 6 faults at $d=3$, 5 or 7. So the circuit distance is exactly $d$ and \cref{lem:unique} applies.

\paragraph{NVIDIA noise.} For NVIDIA's decoders we use their own \texttt{MemoryCircuit} (basis Z, default orientation, $d$ rounds, boundary detectors), with the 25-parameter Pauli noise model set from a single $p$ by \texttt{NoiseModel.from\_single\_p}. Stim needs the option \texttt{approximate\_disjoint\_errors} to turn its two-qubit Pauli channels into a DEM; this changes only the fault probabilities, not which detectors each fault flips. Our exact search proves circuit distance exactly 5 at $d=5$ (a logical error of 5 faults exists, none of at most 4) and at least 7 at $d=7$ (none of at most 6 faults), so \cref{lem:unique} and the guard theorems apply to this model too. The certificate itself is independent of $p$; we build the model at $p=3\times10^{-3}$.

\begin{table}[t]
  \centering
  \caption{Fault model sizes. $N$: number of fault mechanisms; $m$: number of detectors; $\Lambda=\sum_jp_j/p$. Pair and triple counts are the number of decoder calls needed to enumerate all sets of that size.}
  \label{tab:sizes}
  \small
  \begin{tabular}{lrrrrrrr}
    \toprule
    Noise model & $d$ & $t$ & $N$ & $m$ & $\Lambda$ & pairs $\binom{N}{2}$ & triples $\binom{N}{3}$ \\
    \midrule
    Uniform (Stim) & 3 & 1 & 219 & 24 & 171 & 23{,}871 & $1.7\times10^{6}$ \\
    Uniform (Stim) & 5 & 2 & 1{,}677 & 120 & 860 & 1{,}405{,}326 & $7.9\times10^{8}$ \\
    Uniform (Stim) & 7 & 3 & 6{,}023 & 336 & 2{,}430 & 18{,}135{,}253 & $3.6\times10^{10}$ \\
    NVIDIA & 5 & 2 & 1{,}687 & 120 & n/a & 1{,}422{,}141 & $8.0\times10^{8}$ \\
    NVIDIA & 7 & 3 & 5{,}701 & 336 & n/a & 16{,}247{,}850 & $3.1\times10^{10}$ \\
    \bottomrule
  \end{tabular}
\end{table}

\Cref{tab:sizes} lists the sizes. The number of pairs grows roughly like $d^6$ (faults grow like $d^3$), which is why we stop exact enumeration at pairs for $d=7$.

\subsection{Decoders}
\label{sec:setup-decoders}

\Cref{tab:decoders} lists every decoder with its exact source.

\begin{table}[t]
  \centering
  \caption{Decoders evaluated, with exact provenance. All neural weights are the authors' released weights; we trained nothing except the sanity-check GNN of \cref{app:ours}.}
  \label{tab:decoders}
  \small
  \begin{tabular}{p{3.1cm}p{4.6cm}p{2.3cm}p{3.6cm}}
    \toprule
    Decoder & Source and version & Licence & Noise model \\
    \midrule
    MWPM & PyMatching \citep{higgott2023sparse}, weights from the DEM at $p=10^{-3}$ (uniform model; rebuilt at each $p$ in the $d=7$ direct simulation) and $3\times10^{-3}$ (NVIDIA) & Apache 2.0 & both \\
    Lange GNN, $d=3,5,7$ & \citet{lange2025gnn}, repo commit \texttt{15d8443}, weights \texttt{d\{3,5,7\}\_d\_t\_\{3,5,7\}.pt} & MIT & uniform \\
    NVIDIA Fast + PyMatching & \citet{chamberland2026predecoder}, code commit \texttt{8eaf579}, weights \texttt{fast\_r9\_v1.0.77} (fp16) & Apache 2.0 (code), NVIDIA Open Model License (weights) & NVIDIA \\
    NVIDIA Accurate + PyMatching & same, weights \texttt{accurate\_r13\_v1.0.86} (fp16) & same & NVIDIA \\
    Any of the above + guard & this work (\cref{alg:guard,alg:guard3}) & MIT & both \\
    \bottomrule
  \end{tabular}
\end{table}

\paragraph{Lange et al.'s GNN.} The released models share one architecture: seven GraphConv layers \citep{morris2019weisfeiler} with widths 32, 128, 256, 512, 512, 256, 256, mean pooling, and dense layers of width 256, 128 and 64, for 1{,}362{,}657 parameters. Each graph connects every fired detector to its 10 nearest fired detectors, with edge weight equal to the inverse squared distance. We copy the model class and the syndrome-to-graph code from the authors' repository. Their code uses a compiled $k$-nearest-neighbour routine from PyTorch Geometric \citep{fey2019fast} that has no build for our PyTorch \citep{paszke2019pytorch} version, so we replace it with an exact brute-force search under the same definition (\cref{app:lange}).

\paragraph{NVIDIA's pre-decoders.} We import the network, the detector maps and the evaluation module from NVIDIA's repository unchanged, and load the released weights. The final answer is the pre-decoder's logical flip XOR PyMatching's answer on the residual syndrome, with the default thresholds and no correlated matching, as in their evaluation code (\cref{app:nvidia}). NVIDIA's best reported numbers may use correlated matching \citep{fowler2013correlated}; our PyMatching counts are for plain matching with weights from the DEM at $p=3\times10^{-3}$.

\subsection{Validation}
\label{sec:setup-validation}

A certificate is only as good as the decoder wrapper, so we checked each wrapper against the accuracy reported by its authors before running any certificate (\cref{app:validation}). Our copy of Lange et al.'s GNN has a lower point estimate than MWPM at every tested $p$, with a ratio GNN/MWPM of 0.33 to 0.65 at $d=5$ (at $d=5$, $p=10^{-3}$ the two intervals overlap); NVIDIA's pipelines show the reported ordering (Accurate better than Fast, both better than PyMatching alone). As a check of \cref{alg:cert} itself, the certifier finds no failure of PyMatching on the uniform model among all 1{,}677 single faults and 1{,}405{,}326 pairs at $d=5$ (2.2 seconds), and none among the 219 single faults at $d=3$.

\subsection{Hardware and runtime}
\label{sec:setup-hw}

All experiments run on one laptop with a 12-core CPU and an NVIDIA RTX 2050 GPU with 4\,GB of memory. The largest single runs are the $d=7$ pair certificate of Lange's GNN (45 minutes), the NVIDIA $d=7$ pair check (a few hours, with checkpoints) and the failure spectra (a few hours). Everything else takes minutes. Every script fixes its random seed; \cref{app:repro} maps each result to its script.

\section{Results}
\label{sec:results}

\subsection{RQ1: Lange et al.'s GNN decoders lose the code's distance}
\label{sec:res-cert}

\Cref{tab:cert} gives the exact certificates for Lange et al.'s GNN on the uniform model. The network never fails on a single fault at any distance. At $d=3$ it fails on 2{,}707 of 23{,}871 pairs, which is allowed: $t=1$ there, and \cref{prop:upper} says some pair must fail. At $d=5$, however, 27 of 1{,}405{,}326 pairs fool it, so $\deff=2$ where the code allows 3. At $d=7$, 8 of 18{,}135{,}253 pairs fool it, so again $\deff=2$, where the code allows 4.

\begin{table}[t]
  \centering
  \caption{Exact certificates for Lange et al.'s GNN over all fault sets of size 1 and 2 (uniform model). Best possible effective distance in brackets. Bold: below the best possible. The guarded rows were enumerated with the pair table; at $d=7$ this shows $\deff\ge3$, and $\deff\ge4$ (marked $^{*}$) follows from \cref{prop:guard3} for the $t=3$ guard.}
  \label{tab:cert}
  \small
  \begin{tabular}{lrrrrc}
    \toprule
    Decoder & $d$ & $t$ & $\Fw(1)$ & $\Fw(2)$ & $\deff$ \\
    \midrule
    MWPM & 5 & 2 & 0 / 1{,}677 & 0 / 1{,}405{,}326 & $\geq3$ (3) \\
    Lange GNN & 3 & 1 & 0 / 219 & 2{,}707 / 23{,}871 & 2 (2) \\
    Lange GNN & 5 & 2 & 0 / 1{,}677 & 27 / 1{,}405{,}326 & \textbf{2} (3) \\
    Lange GNN & 7 & 3 & 0 / 6{,}023 & 8 / 18{,}135{,}253 & \textbf{2} (4) \\
    Lange GNN + guard & 5 & 2 & 0 / 1{,}677 & 0 / 1{,}405{,}326 & $\geq3$ (3) \\
    Lange GNN + guard & 7 & 3 & 0 / 6{,}023 & 0 / 18{,}135{,}253 & $\geq4^{*}$ (4) \\
    \bottomrule
  \end{tabular}
\end{table}

First, the failures are very rare: 27 pairs is a fraction $1.9\times10^{-5}$ of all pairs at $d=5$, and 8 pairs is $4.4\times10^{-7}$ at $d=7$. No sampling-based benchmark would find them: at $p=10^{-3}$ a shot contains one of the 27 failing pairs at $d=5$ with probability at most $2.6\times10^{-7}$ (\cref{app:ler}). Second, the effective distance does not grow with the code. Going from $d=5$ to $d=7$ cut the number of failing pairs from 27 to 8, but did not remove them, so the low-$p$ slope of the error rate stays at 2, where the code allows 4.

\takeaway{Neither of the two larger released GNN decoders of Lange et al.\ is distance-preserving: two faults suffice to break them at $d=5$ and at $d=7$, and the gap to the best possible effective distance grows with $d$ (from 1 to 2).}

\subsection{RQ1: what the failing pairs look like}
\label{sec:res-anatomy}

Because the certificate gives the full list, we can study every failure, not a sample. We classified each fault by the detectors it flips, using the detectors' space-time coordinates: \emph{boundary} (one detector), \emph{time-like} (two detectors on the same stabilizer in different rounds), \emph{space-like} (two detectors in the same round), \emph{space-time} (two detectors that differ in both position and round), and \emph{multi} (three or more detectors, a hyperedge; most of these are two-qubit gate faults that fire both X-type and Z-type detectors). \Cref{tab:anatomy} summarises all 35 failing pairs and the first 594 known failing triples (seeds 100 to 104, the first five annealing runs); \cref{app:pairs} lists each pair.

\begin{table}[t]
  \centering
  \caption{Breakdown of the failing fault sets of Lange's GNN (new analysis of the certified lists). ``Share a detector'': at least two of the faults flip a common detector, which then does not fire. M: multi, ST: space-time, SL: space-like. Fault-type shares are over all fault slots in the failing sets; the last row gives the share in the whole fault model for comparison.}
  \label{tab:anatomy}
  \small
  \begin{tabular}{lrrr}
    \toprule
    & $d=5$ pairs & $d=7$ pairs & $d=7$ triples \\
    \midrule
    Failing sets & 27 & 8 & 594 (first found) \\
    True answer ``no flip'', network says ``flip'' & 23 & 8 & 430 \\
    True answer ``flip'', network says ``no flip'' & 4 & 0 & 164 \\
    Faults share a detector & 21 & 0 & 344 \\
    Distinct faults involved & 36 & 14 & 923 \\
    Most pairs (or triples) sharing one fault & 3 & 2 & 19 \\
    Syndrome weight (min--max) & 2--6 & 6--8 & 2--12 \\
    Median $|z|$ (network logit) & 0.37 & 0.94 & 1.04 \\
    MWPM correct & 27 & 8 & 594 \\
    \midrule
    Type mix: M+M / M+ST / ST+ST & 14 / 9 / 4 & 6 / 2 / 0 & see \cref{app:pairs} \\
    Boundary, time-like or space-like faults involved & 0 & 0 & 166 triples \\
    Share of M faults in failing sets vs.\ in model & 69\% vs.\ 66\% & 88\% vs.\ 65\% & n/a \\
    Share of ST faults in failing sets vs.\ in model & 31\% vs.\ 13\% & 13\% vs.\ 11\% & n/a \\
    \bottomrule
  \end{tabular}
\end{table}

\begin{figure}[t]
  \centering
  \includegraphics[width=\textwidth]{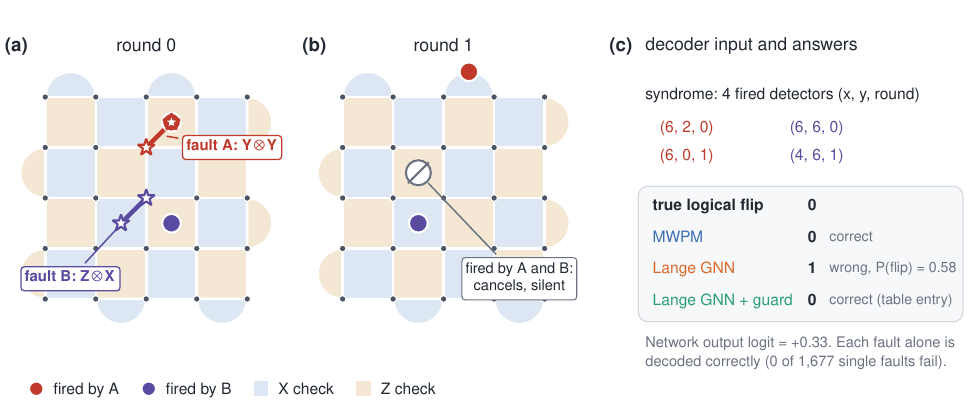}
  \caption{One of the 27 fault pairs that fool Lange's GNN at $d=5$ (faults 66 and 82), shown in rounds 0 and 1. Fault A is a $Y\otimes Y$ error on the CNOT between data qubit (5,3) and check qubit (6,2); it fires detectors (6,2,0), (6,0,1) and (4,4,1). Fault B is a $Z\otimes X$ error on check qubit (4,6) and data qubit (5,5); it fires (6,6,0), (4,4,1) and (4,6,1). Detector (4,4,1) is fired by both, so it cancels and stays silent. The true flip is 0 and MWPM answers 0; the GNN outputs logit $+0.33$ ($P(\text{flip})=0.58$) and answers 1; the guarded decoder answers 0.}
  \label{fig:pair}
\end{figure}

\begin{figure}[t]
  \centering
  \includegraphics[width=\textwidth]{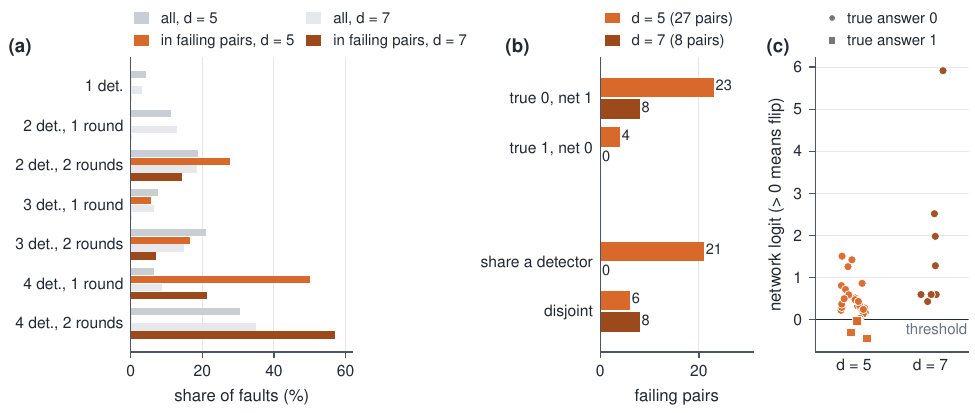}
  \caption{Anatomy of the 35 certified failing pairs of Lange's GNN. (a) Detector footprint of the faults involved: 50\% of the faults in $d=5$ failing pairs fire 4 detectors in one round, against about 6\% of all faults; at $d=7$ most fire 4 detectors over 2 rounds. (b) True answer against network answer: true 0 / network 1 in 23 pairs at $d=5$ and 8 at $d=7$; true 1 / network 0 in 4 and 0. At $d=5$, 21 of 27 pairs share a cancelling detector; at $d=7$, 0 of 8. (c) Network logits on its wrong answers: between $-0.45$ and $+1.51$ at $d=5$ (near the threshold), up to $+5.9$ at $d=7$ (confident).}
  \label{fig:anatomy}
\end{figure}

\Cref{fig:anatomy} shows the main features. Half of the faults in the $d=5$ failing pairs fire four detectors in one round, against about 6\% of all faults in the model; at $d=7$ most fire four detectors over two rounds (\cref{fig:anatomy}a). We reran all 35 pairs and confirmed each as a failure.

\paragraph{Most failures are false alarms.} In 31 of the 35 pairs the true answer is ``no flip'' and the network says ``flip''. All four exceptions are at $d=5$, in the last two rounds (rounds 4 and 5), and each contains a fault that flips the logical observable on its own. In those four cases the network misses a real flip.

\paragraph{At $d=5$ the faults overlap.} In 21 of 27 pairs at $d=5$ the two faults flip a common detector, which then does not fire (\cref{fig:pair}). The syndrome looks like a different, longer chain, and the network reads it the wrong way. At $d=7$ none of the 8 pairs overlaps; their syndromes have 6 to 8 fired detectors, which is more than the 2 to 6 at $d=5$.

\paragraph{The failures cluster.} The 27 pairs at $d=5$ use only 36 distinct faults, and some faults appear in up to three failing pairs (for example fault 66 in pairs with faults 82, 311 and 330). At $d=7$, faults 839 and 3469 each appear twice. The failing pairs also sit near the time boundaries: 17 of 27 pairs at $d=5$ and 4 of 8 at $d=7$ fire a detector in the first or the last detector round. No failing pair contains a boundary, time-like or space-like fault: every fault involved is a hyperedge or a space-time fault, the fault types that link detectors across both space and time.

\paragraph{The network is often unsure on these inputs.} The median absolute logit on the failing pairs is 0.37 at $d=5$, and the four missed real flips have $|z|\le0.45$. So the failures at $d=5$ lie close to the decision boundary. At $d=7$ the network is more confident when wrong: the median is 0.94 and one pair (faults 38 and 839) has $z=5.91$. A threshold on $|z|$ alone would therefore not catch all of them.

\paragraph{MWPM gets all of them right.} MWPM also decodes all of the first 594 failing triples of the GNN (seeds 100 to 104); among all 1{,}132 triples found it fails on one with weights from $p=10^{-3}$ (\cref{sec:res-attack}). Since matching decodes them, the failures are blind spots of the network, not hard cases for the code.

\takeaway{The failures are systematic, not random: they are dominated by false alarms, involve only hyperedge and space-time faults, cluster on a small set of faults near the time boundaries, and are all decoded correctly by MWPM.}

\subsection{RQ1 on a second family: NVIDIA's pre-decoders}
\label{sec:res-nvidia}

To test whether the problem is specific to one design or one noise model, we enumerated every fault pair on NVIDIA's own circuit and noise model (\cref{tab:nvidia}).

\begin{table}[t]
  \centering
  \caption{All fault pairs on NVIDIA's circuit and noise model (1{,}422{,}141 at $d=5$, 16{,}247{,}850 at $d=7$). No single fault fails for any decoder. ``New'': failed by the decoder but not by PyMatching. ``Fixed'': failed by PyMatching but not by the decoder. With the guard all failure counts are 0.}
  \label{tab:nvidia}
  \small
  \begin{tabular}{lrrrrrr}
    \toprule
    & \multicolumn{4}{c}{$d=5$} & \multicolumn{2}{c}{$d=7$} \\
    \cmidrule(lr){2-5}\cmidrule(lr){6-7}
    Decoder & failed & new & shared & fixed & failed & new \\
    \midrule
    PyMatching & 588 & n/a & n/a & n/a & 0 & n/a \\
    Fast + PyMatching & 450 & 401 & 49 & 539 & 1 & 1 \\
    Accurate + PyMatching & 281 & 261 & 20 & 568 & 0 & 0 \\
    Any of the above + guard & 0 & 0 & 0 & n/a & 0 & 0 \\
    \bottomrule
  \end{tabular}
\end{table}

\paragraph{Matching itself fails at $d=5$.} NVIDIA's circuit has circuit distance exactly 5 at $d=5$ (\cref{sec:setup-codes}), so a distance-preserving decoder handles every pair. Yet plain PyMatching fails on 588 pairs. In all 588 the true answer is ``no flip'' and PyMatching says ``flip'', and they involve only 118 distinct faults (one fault appears in 22 of them). Two causes are plausible: the edge weights from this noise model, under which the lightest matching need not be the one with fewest faults, and the splitting of hyperedges into graph edges. To separate them we decoded all 1{,}422{,}141 pairs again with PyMatching on the same decomposed graph, once with every edge weight set to 1 and once with weights from the DEM at $p=10^{-3}$ (\texttt{38\_nvidia\_pymatching\_weights.py}). Both fail on no pair, while the weights from $p=3\times10^{-3}$ reproduce all 588 failures. So the decomposition alone does not break the distance here; the edge weights at $p=3\times10^{-3}$ do, and the count of 588 is specific to those weights. The pre-decoders' failures are not caused by these weights: with the matcher built at $p=10^{-3}$, Fast still fails on 453 pairs and Accurate on 281 (\cref{app:nvweights}).

\paragraph{The pre-decoders fix most of these, and add their own.} Fast fixes 539 of PyMatching's 588 failing pairs, and Accurate fixes 568. But Fast adds 401 new failing pairs and Accurate 261, so both still have $\deff=2$ at $d=5$. The new failures are more varied than PyMatching's: Fast's 450 failing pairs involve 300 distinct faults, Accurate's 281 involve 192. As for the GNN, most are false alarms (402 of 450 for Fast, 237 of 281 for Accurate), and none involves a fault that flips a single detector. Their syndromes have between 2 and 8 fired detectors.

\paragraph{At $d=7$ the problem is much rarer.} Among all 16.2 million pairs, PyMatching and Accurate fail on none. Fast fails on exactly one pair (faults 136 and 818), which PyMatching gets right. Both faults are hyperedges that flip three detectors, they share no detector, and fault 818 alone flips the logical. The true answer is ``flip'' and the pipeline says ``no flip''; this holds for batch sizes 1, 7 and 1{,}024 and also in fp32 (\cref{sec:problem}). So Fast still has $\deff=2$ at $d=7$. We did not check triples on this model, so we cannot say whether Accurate reaches the best possible value of 4.

\paragraph{The guard.} With the guard, no decoder fails on any pair at $d=5$ (checked by enumeration) and on no set of up to 3 faults at $d=7$ (by \cref{prop:guard3}, which applies because the circuit distance is at least 7; at $d=7$ we enumerated the plain decoders only). The result for Fast at $d=7$ rests on a single failing pair, so it shows that the effective distance can stay at 2, not how common such pairs are.

\takeaway{The loss of effective distance is not specific to one architecture or one noise model: on NVIDIA's noise, weighted matching, both pre-decoders and the Fast model at $d=7$ all fail on some pairs, and the pre-decoders trade old failures for new ones rather than removing them.}

\subsection{RQ1: the failures matter at low noise}
\label{sec:res-ler}

\begin{figure}[t]
  \centering
  \includegraphics[width=\textwidth]{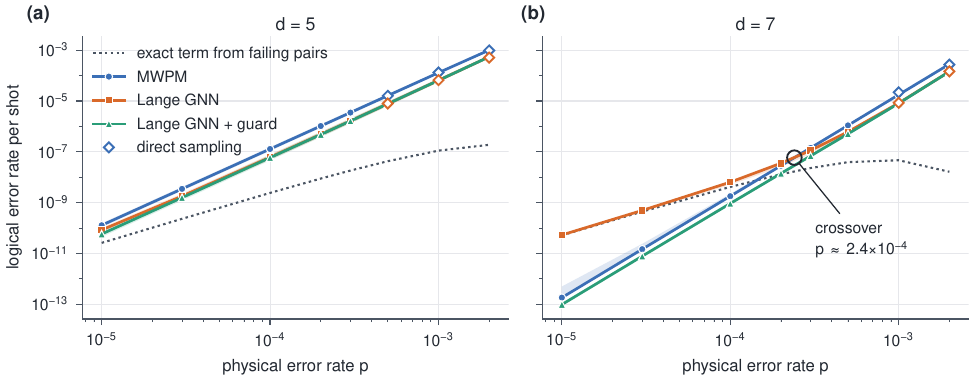}
  \caption{Logical error rate against physical error rate $p$ for MWPM, Lange's GNN and the guarded GNN, computed from the failure spectrum (\cref{eq:spectrum}). Bands: approximate 95\% intervals. Diamonds: direct sampling. Dotted: the pair term $P(W=2;p)\,\phi_2$, the part of the rate from shots with exactly two faults (at $d=7$ it falls at $p=2\times10^{-3}$ because $P(W=2)$ does). At $d=7$ the terms for $w=3$ to 10 use the direct stratified samples (\cref{sec:res-direct}), and the plain network falls behind MWPM below $p\approx2.4\times10^{-4}$, where the band ends cross between $1.65\times10^{-4}$ and $3.1\times10^{-4}$. A lower-bound curve that counts only the first 594 known failing triples (seeds 100 to 104) for $w=3$ is a lower bound for the GNN and crosses at $1.7\times10^{-4}$ (dashed in \cref{fig:direct}).}
  \label{fig:ler}
\end{figure}

\Cref{fig:ler} shows $\LER(p)$ computed from \cref{eq:spectrum} for MWPM, the GNN and the guarded GNN, with approximate 95\% bands, the exact term from the failing pairs, and the rates counted directly on samples where that is possible. \Cref{tab:ratio} gives the ratio of the GNN's rate to MWPM's; \cref{app:ler} lists every value with its interval.

\begin{table}[t]
  \centering
  \caption{Ratio of logical error rates to MWPM, computed from the failure spectrum (\cref{eq:spectrum}) (point values). Values below 1 mean better than MWPM. Rows with $p\ge10^{-3}$ are checked against direct sampling, and at $d=7$ the rows from $1.5\times10^{-4}$ to $3\times10^{-4}$ rest on the direct simulation; rows below $10^{-4}$ are computed only. All sampled terms are point estimates (bands in \cref{tab:ler-full}). Bold: GNN worse than MWPM.}
  \label{tab:ratio}
  \small
  \begin{tabular}{rrrrr}
    \toprule
    $p$ & \multicolumn{2}{c}{$d=5$} & \multicolumn{2}{c}{$d=7$} \\
    & GNN/MWPM & guarded/MWPM & GNN/MWPM & guarded/MWPM \\
    \midrule
    $2\times10^{-3}$ & 0.54 & 0.54 & 0.51 & 0.51 \\
    $1\times10^{-3}$ & 0.50 & 0.50 & 0.47 & 0.46 \\
    $5\times10^{-4}$ & 0.48 & 0.47 & 0.56 & 0.46 \\
    $3\times10^{-4}$ & 0.47 & 0.47 & 0.80 & 0.48 \\
    $2\times10^{-4}$ & 0.47 & 0.46 & \textbf{1.25} & 0.50 \\
    $1\times10^{-4}$ & 0.47 & 0.46 & \textbf{3.56} & 0.52 \\
    $3\times10^{-5}$ & 0.52 & 0.45 & \textbf{33.5} & 0.53 \\
    $1\times10^{-5}$ & 0.65 & 0.45 & \textbf{293} & 0.53 \\
    \bottomrule
  \end{tabular}
\end{table}

\paragraph{Agreement with sampling.} Where direct sampling works, the computed and sampled rates agree within their intervals: at $d=7$ and $p=2\times10^{-3}$, MWPM $2.83\times10^{-4}$ [2.56, 3.12] computed against $2.71\times10^{-4}$ [2.41, 3.05] sampled, and the GNN $1.44\times10^{-4}$ [1.25, 1.65] against $1.46\times10^{-4}$ [1.24, 1.72]; at $p=10^{-3}$, MWPM $1.77\times10^{-5}$ against $2.2\times10^{-5}$ [1.6, 3.0] and the GNN $8.3\times10^{-6}$ against $8.5\times10^{-6}$. This needs the sum over $w$ to run far: at $d=7$ and $p=2\times10^{-3}$, shots with ten or more faults give 35\% of MWPM's rate.

\paragraph{Direct simulation near the crossover.}\label{sec:res-direct} Computed curves alone rest on $\phi_w$ from the first-order sampler and, for $w=3$, on the incomplete list of known triples. To measure the crossover, we simulated the three $d=7$ decoders directly at $p=1.5\times10^{-4}$, $2\times10^{-4}$ and $3\times10^{-4}$, where plain Monte Carlo would need of order $10^{10}$ shots. We use stratified sampling over the number of faults $W$ (\texttt{31\_stratified\_d7.py}): $\LER(p)=\sum_w P(W=w;p)\,\phi_w(p)$, with $P(W=w;p)$ the exact Poisson-binomial law of Stim's DEM at $p$. For $w\le2$ the strata are exact: all 6{,}023 single faults and all 18{,}135{,}253 pairs were decoded, PyMatching (built from the DEM at each $p$) fails on none, and the GNN fails on its 8 certified pairs, weighted by their exact conditional probability. For $w=3$ to 10 we draw fault sets from the \emph{exact} conditional law $\Pr(e\mid W=w)\propto\prod_{j\in e}p_j/(1-p_j)$ (sequential inverse-CDF sampling on elementary symmetric polynomials, checked against brute force on a small model), form the syndrome and the true flip of each set, and run every decoder on it: $3\times10^7$ sets each at $w=3$ and 4, $8\times10^6$ at $w=5$, down to $2\times10^5$ at $w=9,10$, $7.3\times10^7$ in all. Sets are drawn at $p_0=2\times10^{-4}$ and reweighted exactly to the other $p$ (all weights are 1 within $10^{-3}$). The mass $P(W>10)$, below $4\times10^{-10}$, enters the upper band ends as certain failure. Intervals are 95\% Wilson per stratum, summed; ratio intervals come from a bootstrap \citep{efron1979bootstrap} over the joint (GNN, MWPM) outcomes of each stratum that redraws each stratum once for all three $p$ (\cref{app:crossci}); this single run gives every ratio interval in the paper. The GNN here is our batched port, which gives the same predictions on every set we compared, including all known failing pairs and triples.

\begin{figure}[t]
  \centering
  \includegraphics[width=\textwidth]{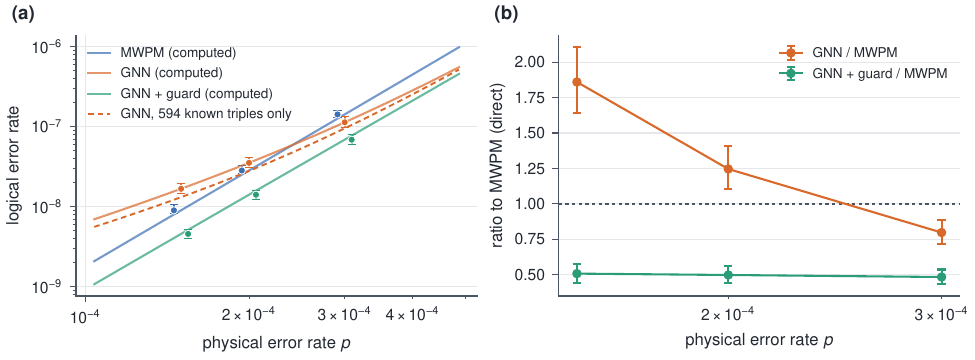}
  \caption{Direct simulation at $d=7$. (a) Logical error rate: points are the direct stratified simulation with 95\% intervals; solid lines are the computed curves of \cref{fig:ler}, which use the same samples for $w=3$ to 10; the dashed line is the lower-bound GNN curve that counts only the first 594 known failing triples (seeds 100 to 104), a lower bound that crosses MWPM at $1.7\times10^{-4}$. (b) Ratio to MWPM from the direct simulation; the dashed line marks equality.}
  \label{fig:direct}
\end{figure}

\Cref{tab:direct} and \cref{fig:direct} give the result. The GNN is worse than MWPM at $1.5\times10^{-4}$ (ratio 1.86, 95\% interval 1.64 to 2.10) and at $2\times10^{-4}$ (1.25, interval 1.10 to 1.40), and better at $3\times10^{-4}$ (0.80, interval 0.71 to 0.89). So the direct simulation confirms that the published GNN falls behind matching below the crossover, and places the crossover between $2\times10^{-4}$ and $3\times10^{-4}$ ($2.44\times10^{-4}$ by log-log interpolation of the ratio, 95\% interval 2.21 to $2.68\times10^{-4}$ from a bootstrap that redraws each stratum once for all three $p$, since the three $p$ share their samples; \cref{app:crossci}), above the $1.7\times10^{-4}$ of the earlier known-triples-only curve, which is a lower bound. The main reason is the triples: the GNN fails on 21 of $3\times10^7$ sampled triples, $\phi_3=7.0\times10^{-7}$, about 440 times the exact contribution of all 1{,}132 known triples, and none of the 21 is among them. This agrees with the capture-recapture estimate that the known list is a small fraction of the total (\cref{sec:res-attack}). At $2\times10^{-4}$ the pair term gives 37\% of the GNN's rate and the triples another 23\%. MWPM fails on none of the $3\times10^7$ sampled triples, and its $\phi_4=1.26\times10^{-5}$ is lower than the earlier first-order estimate ($1.7\times10^{-5}$ from $2\times10^6$ sets). Because these samples are larger and drawn from the exact law, the computed curves of \cref{fig:ler} now use them for $w=3$ to 10 (\texttt{35\_ler\_curves\_v3.py}); at $1.5$ to $3\times10^{-4}$ the computed values therefore equal the direct ones, and the computed curves carry the same measured $\phi_w$ to lower and higher $p$ with the exact $P(W=w;p)$. The guarded GNN is 0.48 to 0.51 times MWPM at all three $p$ (intervals within 0.44 to 0.57): with the guard, the network keeps its factor-of-two gain where the plain network has lost it.

\begin{table}[t]
  \centering
  \caption{Direct stratified simulation at $d=7$ near the crossover (exact strata for $w\le2$, $7.3\times10^7$ sampled fault sets for $w=3$ to 10; 95\% intervals). Ratio intervals by bootstrap over paired outcomes. Point values agree with \cref{tab:ler-full}; the bands differ slightly because the two tables build them differently (see the caption of \cref{tab:ler-full}).}
  \label{tab:direct}
  \small
  \resizebox{\textwidth}{!}{\begin{tabular}{lllll}
\toprule
$p$ & MWPM & GNN & GNN + guard & GNN/MWPM \\
\midrule
$1.50\times10^{-4}$ & $9.01\times10^{-9}$ [$8.17\times10^{-9}$, $1.07\times10^{-8}$] & $1.68\times10^{-8}$ [$1.48\times10^{-8}$, $1.95\times10^{-8}$] & $4.57\times10^{-9}$ [$3.98\times10^{-9}$, $5.25\times10^{-9}$] & 1.86 [1.64, 2.10] \\
$2.00\times10^{-4}$ & $2.84\times10^{-8}$ [$2.58\times10^{-8}$, $3.28\times10^{-8}$] & $3.54\times10^{-8}$ [$3.07\times10^{-8}$, $4.18\times10^{-8}$] & $1.41\times10^{-8}$ [$1.23\times10^{-8}$, $1.62\times10^{-8}$] & 1.25 [1.10, 1.40] \\
$3.00\times10^{-4}$ & $1.43\times10^{-7}$ [$1.30\times10^{-7}$, $1.61\times10^{-7}$] & $1.14\times10^{-7}$ [$9.74\times10^{-8}$, $1.36\times10^{-7}$] & $6.90\times10^{-8}$ [$6.01\times10^{-8}$, $7.95\times10^{-8}$] & 0.80 [0.71, 0.89] \\
\bottomrule
\end{tabular}
}
\end{table}

\paragraph{At $d=5$ the flaw is real but negligible in practice.} The pair term is $P(W=2;p)\,\phi_2$ with $\phi_2=7.12\times10^{-7}$. It stays well below the network's other errors, so the GNN beats MWPM by $1.5$ to $2\times$ down to $p=10^{-5}$. Its advantage shrinks at the lowest $p$ (ratio 0.65 at $10^{-5}$ against 0.45 for the guarded GNN) because the pair term starts to show, but it does not cross in the range we report.

\paragraph{At $d=7$ the flaw decides the low-noise behaviour.} MWPM's errors start at $w=4$ (its $\phi_1$ and $\phi_2$ are certified zeros and no sampled triple fails) and fall like $p^4$. The GNN's rate has three parts: an exact pair term that falls like $p^2$, a sampled triple term ($\phi_3=7.0\times10^{-7}$, 23\% of its rate at $2\times10^{-4}$) that falls like $p^3$, and a bulk from $w=4$ that falls like $p^4$. The GNN's computed rate is 0.47 times MWPM's at $p=10^{-3}$ and 1.25 times at $2\times10^{-4}$. The point curves cross at $p\approx2.4\times10^{-4}$ (on a fine grid of $p$), as in the direct simulation; the band ends cross between $1.65\times10^{-4}$ and $3.1\times10^{-4}$. Below the crossover the computed curves put the network 3.6 times worse than MWPM at $10^{-4}$, 33.5 times worse at $3\times10^{-5}$ and about 290 times worse at $10^{-5}$ (103 to 329 across both bands; the low end is set by the upper end of MWPM's sampled triple term, which has no observed failure). Below $1.5\times10^{-4}$ these values are computed, not measured. At $10^{-4}$ and below, even the lowest value of the GNN's band is above the highest value of MWPM's, and at $5\times10^{-4}$ and above the GNN's whole band lies below MWPM's. At $10^{-5}$ the GNN's rate, $5.35\times10^{-11}$, is almost exactly the pair term, $5.17\times10^{-11}$ (97\%): eight pairs out of 18 million set the error rate.

\paragraph{What is exact and what is sampled.} The pair term is exact (to first order in $p$) and dominates the GNN's rate below about $10^{-4}$; the claim that the GNN is far worse than MWPM at low $p$ rests mainly on it. MWPM's zeros are exact for $w\le2$; its $w=3$ zero at $d=7$ is sampled (0 of $3\times10^7$). The terms for $w\ge3$ are sampled point estimates with approximate Wilson bands, not bounds, for all three decoders; for the GNN at $w=3$ only the lower band end is a strict bound, from the known triples (\cref{app:ler}).

\paragraph{The guard keeps the gain.} At $d=7$ the guarded GNN's point value is 0.46 to 0.53 times MWPM's at every $p$ we report (about $1.9\times$ lower at low $p$), because its first nonzero term is at $w=4$. This rests on the sampled $\phi_4$ (203 failures against 378 for MWPM in $3\times10^7$ sets), and the two 95\% bands are separate at every $p$ we report. At $p\ge10^{-3}$, where the guard rarely acts, the guarded and plain rates agree, and both agree with direct sampling (\cref{tab:guard-lange}).

\paragraph{Why $d=7$ and not $d=5$.}\label{app:whyd7} Two effects explain the difference. With the Poisson approximation, the pair term relative to the first bulk term is $\frac{(t+1)!}{2}\,\phi_2/(\phi_{t+1}\,(\Lambda p)^{t-1})$. At $d=5$, $t-1=1$ and the bulk starts at $w=3$ with $\phi_3\approx5.5\times10^{-4}$, so the pair term wins only below $p\approx4.5\times10^{-6}$, and the GNN would cross MWPM near $3.7\times10^{-6}$, below the range we report. At $d=7$ the network's four-fault term has a much smaller $\phi_4\approx6.8\times10^{-6}$ and an extra factor of $\Lambda p$, so the pair term exceeds it already below $p\approx2.3\times10^{-4}$ (\texttt{36\_trace\_numbers.py}; with the first-order $\phi_4=7.5\times10^{-6}$ the same formula gives $2.2\times10^{-4}$). Counting the triples as well, the pair term exceeds all the rest of the GNN's rate below $1.5\times10^{-4}$ on the computed curves. The better the code, the more a single low-weight blind spot costs. Four similar thresholds appear in this section, and they answer different questions: $2.4\times10^{-4}$ is where the GNN's total rate crosses MWPM's (the main result); $1.7\times10^{-4}$ is the same crossover on the lower-bound curve that counts only the 594 known triples; $2.3\times10^{-4}$ and $1.5\times10^{-4}$ compare the GNN's pair term with parts of the GNN's own rate (its four-fault term, and everything else), not with MWPM.

\takeaway{A blind spot that changes nothing at today's noise levels sets the error rate at low noise: the published $d=7$ GNN, about $2\times$ better than MWPM at $p=10^{-3}$, is 1.25 times worse at $p=2\times10^{-4}$ in direct simulation, with the crossover near $2.4\times10^{-4}$, and the computed model predicts about 290 times worse at $10^{-5}$.}

\subsection{RQ2: search finds most failures, but not all}
\label{sec:res-attack}

\begin{figure}[t]
  \centering
  \includegraphics[width=\textwidth]{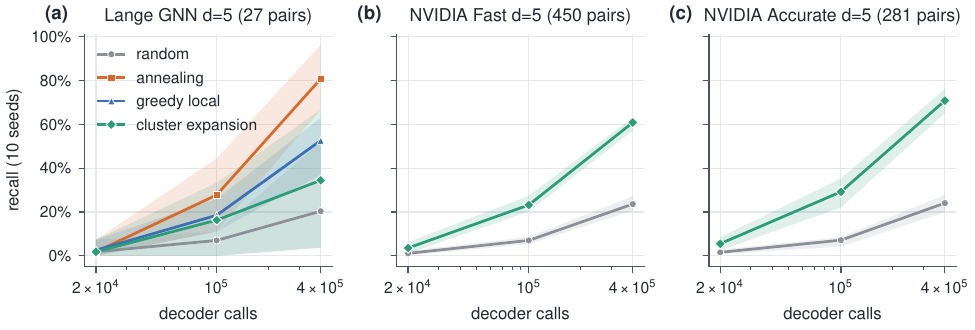}
  \caption{Recall of complete failing-pair lists at $d=5$ against decoder calls (mean over 10 seeds; band: min to max). (a) Lange's GNN, 27 pairs. (b, c) NVIDIA Fast and Accurate, 450 and 281 pairs; annealing and greedy search need a margin and do not apply. Exhaustive enumeration needs about 1.4 million calls.}
  \label{fig:attack}
\end{figure}

At $d=5$ we know every failing pair, so we can score each search by recall: the fraction of the true list it finds for a given number of decoder calls. We ran 10 independent seeds per method and budget (\texttt{33\_attack\_eval.py}; \cref{fig:attack}, \cref{tab:attack}). Besides random search and annealing we tried two baselines. \emph{Greedy local search} is annealing at temperature 0 with a restart after 20 steps without progress. \emph{Cluster expansion} needs only right or wrong answers: half of each batch is random, and half are pairs that contain a fault already seen in a found failure, which exploits the clustering of failures (\cref{sec:res-anatomy}). For the NVIDIA pipelines, which end in PyMatching and expose no margin, only the black-box methods apply; there the targets are the complete lists of 450 (Fast) and 281 (Accurate) failing pairs. The two settings use different access models (logit access for the GNN, right-or-wrong answers only for NVIDIA), so the recall figures for the two families are not directly comparable.

\begin{table}[t]
  \centering
  \caption{Failing pairs found at $d=5$: mean over 10 seeds (min--max) for each budget of decoder calls. Exhaustive enumeration needs 1{,}405{,}326 (GNN) and 1{,}422{,}141 (NVIDIA) calls.}
  \label{tab:attack}
  \small
  \begin{tabular}{llrrr}
\toprule
Decoder (failing pairs) & Search & $2\times10^4$ & $10^5$ & $4\times10^5$ \\
\midrule
Lange GNN $d=5$ (27) & random & 0.5 (0--2) & 1.9 (0--3) & 5.5 (1--14) \\
 & annealing & 0.5 (0--2) & 7.5 (3--12) & 21.8 (18--26) \\
 & greedy local & 0.7 (0--2) & 5.0 (3--7) & 14.2 (10--17) \\
 & cluster expansion & 0.5 (0--2) & 4.4 (0--9) & 9.3 (1--18) \\
\midrule
NVIDIA Fast $d=5$ (450) & random & 5.1 (1--10) & 31.7 (24--39) & 106.2 (93--122) \\
 & cluster expansion & 16.1 (5--28) & 104.5 (91--123) & 273.8 (257--285) \\
\midrule
NVIDIA Accurate $d=5$ (281) & random & 4.5 (2--8) & 20.1 (12--24) & 67.6 (56--78) \\
 & cluster expansion & 15.5 (7--24) & 82.1 (62--99) & 199.0 (183--214) \\
\bottomrule
\end{tabular}

\end{table}

On the GNN, annealing finds on average 21.8 of 27 pairs with 400{,}000 calls (81\%, range 18 to 26 over 10 seeds), greedy search 14.2, cluster expansion 9.3 and random search 5.5. At $10^5$ calls annealing finds 7.5 on average against 1.9 for random search. Annealing gets 81\% of the list for 28\% of the cost of enumeration. Across ten seeds the count varies from 18 to 26 (a preliminary run with three seeds found exactly 22 in each), and every one of the 27 pairs is found by at least 5 of the 10 seeds, so no pair is out of reach of the search. With only 20{,}000 calls none of these four methods finds more than two pairs in any seed. At that budget cluster expansion and random search return exactly the same pairs in every seed: both use the same random stream, so they draw the same pairs until the first hit, and the expansion draws after a hit found no new failing pair.

On the NVIDIA pipelines, where the lists are long, the black-box cluster expansion is clearly better than random search: with 400{,}000 calls it finds on average 274 of Fast's 450 pairs (61\%) and 199 of Accurate's 281 (71\%), against 106 and 68 for random search. So the clustering of failures, which we first saw in the GNN's list, also holds for a different family and can be used without any access to the network's output scores.

\paragraph{Published-style baselines (our reimplementations).} The GNN builds its graph from the set of fired detectors, so there is no input gradient with respect to the fault indicators; we relax the indicators into a distribution instead (\cref{app:baselines}). A continuous relaxation optimised with the score-function gradient \citep{williams1992simple} is the best of all seven searches at $2\times10^4$ calls (3.2 pairs on average against 0.5 for annealing), but it collapses onto a few pairs and stalls at 3.8 by $4\times10^5$ calls; a sequential policy-gradient agent in the spirit of the reinforcement-learning attack of \citet{ikeda2025probing} finds no more than 0.4 pairs on average at any budget, and the cross-entropy method \citep{rubinstein1997optimization} 1.8 (\cref{tab:baselines,fig:recall}, 95\% bootstrap intervals over 10 seeds). An attack that finds nothing new is therefore weak evidence that nothing is left, which matters for training (\cref{sec:res-certtrain}).

\paragraph{Triples at $d=7$.} Enumerating all $3.6\times10^{10}$ triples would take about 60 days at the speed of our $d=7$ pair run, so we search. With 200{,}000 calls each, annealing finds 39 distinct failing triples and random search finds 2. Ten independent annealing runs of 400{,}000 calls each (seeds 100 to 109; the first five reproduce exactly the 594 triples of our earlier runs) found between 88 and 132 failing triples each, 1{,}132 distinct ones in total, each checked again by a direct decoder call. The runs barely overlap: only 3 triples were found twice and none more often. Capture-recapture estimates therefore say the list is far from complete. The incidence-based Chao2 estimator \citep{chao1987estimating}, which infers the number of unseen items from how many were found in exactly one and exactly two runs, gives about $1.9\times10^5$ failing triples over the ten runs, and the Chapman estimate \citep{chapman1951some} from the two halves (594 and 539 triples, 1 in common) about $1.6\times10^5$. With so few recaptures these numbers are indicative only. The ten runs are not independent samples with equal catchability (annealing finds some triples more easily than others), so the estimate is likely a lower bound and Chao's log-normal 95\% interval, $6.8\times10^4$ to $5.5\times10^5$, understates the uncertainty; read ``about 0.6\% seen'' (interval 0.2 to 1.7\%; \texttt{63\_triple\_chao2\_ci.py}) as an order of magnitude, not a measurement. Because the list is so incomplete, our computed curves take $\phi_3$ from the direct samples (\cref{sec:res-direct}) and use the known triples only for the lower end of the band. On these 1{,}132 triples PyMatching is not always right either: with edge weights taken from the DEM at $p=10^{-3}$ it fails on one triple, at $2\times10^{-3}$ on 25 and at $3\times10^{-3}$ on 51, but on none with weights from $p\le3\times10^{-4}$. Weighted matching on a DEM with unequal weights has no $t$-fault guarantee (\cref{prop:upper}), and its failures depend on the weights. The guard fails on none of them.

\paragraph{Against the guard.} Against the guarded GNN at $d=7$, neither annealing nor random search finds any failing triple with 200{,}000 calls each. This is what \cref{prop:guard3} predicts.

\takeaway{Annealing on the logit margin recovers 81\% of the GNN's failing pairs for 28\% of the enumeration cost, and a black-box cluster expansion recovers 61 to 71\% of the much longer NVIDIA lists; at $d=7$ the failing triples we found are only a small fraction of the total, which a very uncertain estimate puts near $1.9\times10^5$.}

\subsection{RQ3: certified training removes the pair failures}
\label{sec:res-certtrain}

\begin{table}[t]
  \centering
  \caption{Certified training of Lange et al.'s GNN from the released weights, with its controls: attack-only training (hard set and stopping rule from annealing) and plain fine-tuning (no hard set, same replay data). Plain $d=5$ seed 0 stopped after 4 of 8 rounds and is not included. ``Certified'': seeds whose final network fails on no single fault and no pair (exact certificate). Rounds of 2{,}000 steps; Min: minutes of training and certification on the laptop GPU. Held-out failures on the same shots for every model (seed 777, never used in training; $2\times10^6$ shots at $p=10^{-3}$, $10^6$ otherwise).}
  \label{tab:certtrain}
  \footnotesize
  \setlength{\tabcolsep}{4pt}
  \resizebox{\textwidth}{!}{\begin{tabular}{llcccccccc}
\toprule
& & & & & & \multicolumn{4}{c}{Held-out failures, mean [range] over seeds} \\
\cmidrule(lr){7-10}
$d$ & Training & Seeds & Certified & Rounds & Min & $10^{-3}$ & $2\times10^{-3}$ & $3\times10^{-3}$ & $4\times10^{-3}$ \\
\midrule
5 & released & & no & & & 117 & 536 & 1{,}948 & 4{,}742 \\
5 & attack-only & 5 & 3 of 5 & 2--3 & 6--10 & 119 [117, 122] & 562 [559, 568] & 1{,}961 [1{,}952, 1{,}974] & 4{,}783 [4{,}766, 4{,}793] \\
5 & certified & 5 & 5 of 5 & 2--4 & 5--10 & 118 [114, 121] & 558 [548, 568] & 1{,}948 [1{,}939, 1{,}957] & 4{,}785 [4{,}741, 4{,}820] \\
5 & certified, $\geq$8 rounds & 5 & 5 of 5 & 8 & 19--20 & 113 [110, 116] & 544 [531, 551] & 1{,}947 [1{,}934, 1{,}967] & 4{,}740 [4{,}732, 4{,}757] \\
5 & attack-only, $\geq$8 rounds & 5 & 5 of 5 & 8--10 & 32--44 & 114 [112, 116] & 541 [530, 554] & 1{,}943 [1{,}926, 1{,}960] & 4{,}728 [4{,}705, 4{,}750] \\
5 & plain fine-tuning & 4 & 0 of 4 & 8 & 25--33 & 114 [113, 116] & 537 [533, 544] & 1{,}906 [1{,}893, 1{,}928] & 4{,}668 [4{,}642, 4{,}686] \\
7 & released & & no & & & 13 & 138 & 801 & 2{,}796 \\
7 & certified & 3 & 3 of 3 & 1--3 & 21--49 & 14 [13, 16] & 132 [131, 133] & 771 [769, 775] & 2{,}755 [2{,}745, 2{,}768] \\
\bottomrule
\end{tabular}
}
\end{table}

\begin{figure}[t]
  \centering
  \includegraphics[width=\textwidth]{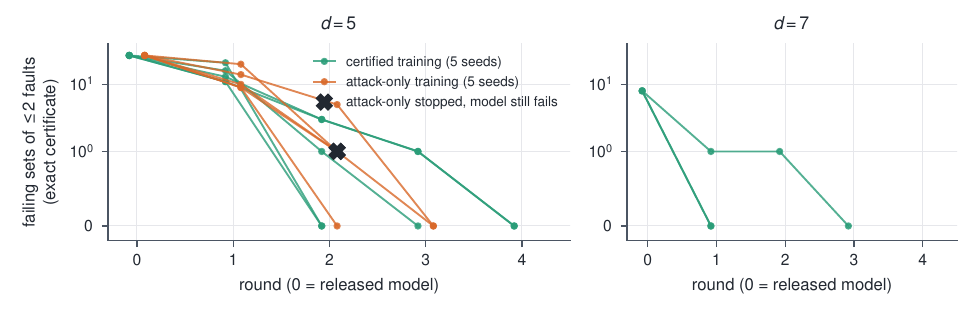}
  \caption{Failing sets of at most two faults (exact certificate) after every round, one line per seed. Certified training stops when the certificate reaches 0. Attack-only training stops when the attack finds nothing; a cross marks a run that stopped while the network still failed.}
  \label{fig:certtrain}
\end{figure}

\Cref{tab:certtrain} and \cref{fig:certtrain} compare the two loops on the GNN.

\emph{Certified training reaches the certificate in every seed.} Starting from the released $d=5$ weights, all 5 seeds reached zero failing singles and pairs, so a certified $\deff=3$, after 2 to 4 rounds (mean 3) of 2{,}000 steps. The number of failing sets fell from 27 to a mean of 14.4 (range 11 to 21) after round 1, 1.4 (0 to 3) after round 2 and 0.4 (0 to 1) after round 3 (a seed that had already stopped counts with its final value, 0); new failures appeared along the way (the final hard sets hold 38 to 48 sets, not 27), and the certificate caught each of them. Training and certification took 5 to 10 minutes per run on the laptop GPU (excluding the final held-out evaluation), of which the certificates (about half a minute each for 1.4 million pairs; the training loop calls the network in batches of 8{,}192, against 1{,}024 for the first certificates of \cref{sec:method-cert}) took 1.5 to 2.7 minutes.

\emph{Plain fine-tuning does not remove pair failures.} As a control we ran the same loop with the same replay data but no hard set for 8 rounds (seeds 1 to 4 completed; seed 0 stopped after round 4 because the GPU ran out of memory). The failing pairs did not fall in any seed: after round 8 the networks fail on 48, 37, 30 and 31 pairs (27 for the released network), between 28 and 59 in every round, and seed 0 had 35 after round 4. Certified training ended certified in 5 of 5 seeds and plain fine-tuning in 0 of 4 (Fisher exact test $p=0.008$). So the certificate-driven hard set, not extra training, removes the failures.

\emph{An attack-based stopping rule gives no guarantee.} With the same recipe and budget, but a hard set built only from what annealing finds, every run stopped after 2 or 3 rounds because the attack found no failing pair. In 3 of 5 seeds the certificate agreed; in the other 2 (seeds 2 and 3) the final network still failed on one pair, $(40,410)$, which was not one of the original 27: training had created it and the attack, which had found 22 of the original 27 at round 0 in both seeds, missed it. With 5 seeds per arm, 5 of 5 against 3 of 5 is not a statistically separated difference (Fisher $p=0.44$); what matters is that the attack-based rule returned a $\deff=2$ network with no warning, which the certificate-based rule cannot do. With at least 8 rounds the attack-only loop also ended certified in 5 of 5 seeds (8 to 10 rounds, 32 to 44 minutes), so a long attack-driven run can reach the same end point, but only the certificate tells which runs did.

\emph{Training on all pairs without the certificate loop.} The single-seed pilot of \cref{app:finetune} put every one of the 1{,}405{,}326 pairs and all singles into the hard set and trained 8 rounds of 4{,}000 steps with no stopping rule. The network still failed on 2 pairs after round 1 and on none from round 2 on, with no detectable held-out change (113, 532, 1{,}925 and 4{,}693 failures against 117, 536, 1{,}948 and 4{,}742 at $p=1$ to $4\times10^{-3}$; exact McNemar test \citep{mcnemar1947note} $p=0.52$, $0.77$, $0.30$, $0.13$). So exhaustive data augmentation over the ball can also remove the pair failures at $d=5$; it needs the full list in memory (18 million pairs at $d=7$, which we did not try), and only the certificate shows when it has worked. With one seed this is an existence result, not a comparison of rates.

\emph{At $d=7$ certified training also reaches the certificate.} Each round enumerates all 6{,}023 singles and 18{,}135{,}253 pairs, about 8 minutes per pass on the laptop GPU (batches of 8{,}192; the first certificate, in batches of 1{,}024, took 45 minutes). In all 3 seeds the 8 failing pairs of the released network were removed: two seeds were certified after one round, the third after three, because one new failing pair appeared after round 1 and a different one after round 2, and the certificate caught both. Training and certification took 21 to 49 minutes per seed. This certifies $\deff\ge3$; whether the networks also correct every triple, as $t=3$ requires, is beyond enumeration.

\emph{Held-out accuracy.} We compare each trained network with the released one on the same held-out shots (exact two-sided McNemar test \citep{mcnemar1947note}) and correct with Holm's method \citep{holm1979simple} over the 4 noise levels and all seeds of an arm. We use one multiple-comparison family per arm because each arm answers its own question (does this training change held-out accuracy?); cross-arm statements rest on Fisher's exact tests \citep{fisher1922interpretation} of certified seeds, and a non-significant McNemar test is absence of evidence, not evidence of no change. At $d=7$ the pair-certified networks fail less often than the released one at $p=2$ to $4\times10^{-3}$ in every seed (at $10^{-3}$ they fail 13 to 16 times against 13), with raw $p<0.05$ in 3 cells (seeds 0 and 2 at $3\times10^{-3}$, seed 0 at $4\times10^{-3}$) and none after correction, so we claim no change in either direction. At $d=5$, stopping at the first passing certificate costs 2 to 6\% more failures at $2\times10^{-3}$ (raw $p<0.05$ in 3 of 5 seeds) and seed 0 also costs at $4\times10^{-3}$ (4{,}820 against 4{,}742, raw $p=0.026$); attack-only training pays a similar cost (raw $p<0.05$ in all 5 seeds at $2\times10^{-3}$); none of these survives the correction. Plain fine-tuning stopped at the same step as each short certified run has no such cost (529 to 539 failures at $2\times10^{-3}$, \cref{app:phase4}), so it comes from the hard set, not from the extra steps. With at least 8 rounds (a setting we chose after seeing this cost, so we also ran the matched controls) both loops end certified in 5 of 5 seeds with no test even nominally significant (smallest raw $p=0.15$ certified, $0.11$ attack-only). Plain fine-tuning for 8 rounds \emph{improves} held-out accuracy at $3$ and $4\times10^{-3}$ (1{,}906 and 4{,}668 failures on average against 1{,}948 and 4{,}742; one test survives the correction) while keeping 30 or more failing pairs: average accuracy and the worst case move independently.

\emph{NVIDIA's pre-decoders.} We applied the same loop to NVIDIA's $d=5$ Fast and Accurate pre-decoders with their own training generator for replay and ``no correction'' as the target on failing sets, which is right because PyMatching alone decodes every pair with matching weights from $p=10^{-3}$ (\cref{app:nvtrain}, \cref{tab:nvtrain}). Training and its certificates use fp32 and matching weights from $p=10^{-3}$, where Fast fails on 452 and Accurate on 280 pairs; in the released fp16 precision the same weights give 453 and 281, and the weights from $p=3\times10^{-3}$ of \cref{sec:res-nvidia} give 450 and 281. Fast went from 452 failing pairs (fp32) to 0 after 2 rounds in seeds 0 and 1; seed 2 never reached 0 within 10 rounds (1 to 47 failing pairs after each round, 10 at the end). Accurate went from 280 to 0 after 8 rounds. The certified networks also pass the certificate in the released fp16 precision. They cost accuracy: 2.5 to 5.5\% more held-out failures at $p=2$ to $4\times10^{-3}$ for Fast seeds 0 and 1 (0.3 to 3.2\% for the uncertified seed 2) and 2.0 to 4.4\% for Accurate, significant after correction at $3$ and $4\times10^{-3}$ for both Fast seeds and at $4\times10^{-3}$ for Accurate. This is the robustness-accuracy trade-off known from image classifiers \citep{tsipras2019robustness,zhang2019theoretically}; we did not sweep the hard-set weight that sets it. A plain fine-tuning control of Fast left 364 failing pairs.

\emph{Payoff at low noise, and its limit.} We reran the direct stratified simulation of \cref{sec:res-direct} on the three pair-certified $d=7$ networks, on exactly the same $7.3\times10^7$ sampled fault sets, so the comparison with the released network and with MWPM is paired (\cref{tab:payoff}). The GNN/MWPM ratio, mean over seeds [range], falls from 1.86 to 0.88 [0.81, 0.94] at $p=1.5\times10^{-4}$, from 1.25 to 0.74 [0.69, 0.78] at $2\times10^{-4}$, and from 0.80 to 0.60 [0.58, 0.62] at $3\times10^{-4}$. At $2$ and $3\times10^{-4}$ the 95\% interval lies below 1 in every seed; at $1.5\times10^{-4}$ it reaches 1 in every seed (upper ends 1.00, 1.15 and 1.08), and 97\%, 71\% and 90\% of the 4{,}000 draws lie below 1, so no seed is significantly better than matching there (all values of \cref{tab:payoff}, these fractions and the paired differences below come from one paired bootstrap of the per-set flags, \cref{app:pipeline}). In the bootstrap, 87, 1{,}089 and 372 of 4{,}000 draws still show a crossover in the measured range (released: all 4{,}000). The crossover does not disappear, however. Pair certification does not touch the triples: the seed-0 network still fails 929 of the 1{,}132 known failing triples of the released one, and the three networks fail 16, 23 and 19 of $3\times10^7$ sampled triples (released: 21; on the shared triples no seed differs significantly from the released network, exact McNemar $p=0.18$, $0.84$, $0.75$). A triple term falls like $p^3$ against MWPM's $p^4$, so the computed model (a prediction, not a measurement) moves the crossover from $2.44\times10^{-4}$ to $1.07$, $1.38$ and $1.23\times10^{-4}$, and the predicted ratio at $10^{-5}$ from about 290 (\cref{tab:ratio}) to 7.3, 10.3 and 8.6. \emph{Guard and training together.} The pair-certified network plus the $t=3$ meet-in-the-middle guard removes the triple term by \cref{prop:guard3}. Evaluated on identical sets from per-set flags (\cref{app:pipeline}), it fails on none of the sampled triples and is 0.48, 0.47, 0.46 (seed 0), 0.47, 0.46, 0.45 (seed 1) and 0.48, 0.47, 0.46 (seed 2) times MWPM at $p=1.5$, 2 and $3\times10^{-4}$ (all intervals within 0.41 to 0.53), significantly better than the network alone (paired bootstrap; all 16 to 23 discordant triples favour the guard, McNemar $p\le3.1\times10^{-5}$). Its ratios are flat in $p$, as expected once every term below $w=4$ is gone. The released network plus the same guard is 0.51, 0.50 and 0.48 times MWPM (intervals 0.44 to 0.57), so the guard does most of the work. On top of it, pair-certified training lowers the ratio at $2\times10^{-4}$ by 0.028, 0.040 and 0.026 (seeds 0 to 2; paired 95\% intervals $[-0.056,+0.001]$, $[-0.073,-0.008]$, $[-0.053,+0.0003]$), so the gain is significant for seed 1 but not for seeds 0 and 2; over the three $p$, the interval excludes 0 in all three cells for seed 1, at $1.5\times10^{-4}$ only for seed 2, and in no cell for seed 0. Neither pipeline fails on a sampled triple; split by stratum, four-fault sets give $-0.025$, $-0.030$ and $-0.025$ of the difference (188, 185 and 188 failures against 203) and five-fault sets most of the rest (\cref{app:pipeline}).

\emph{A triple stage, without a certificate.} Triples cannot be enumerated at $d=7$ ($3.6\times10^{10}$), so we added an attack- and sample-driven stage (\texttt{47\_triple\_train\_d7.py}), starting from the pair-certified networks of seeds 0 and 1. Each round collects failing triples from the 1{,}132 known ones (re-checked), from annealing on the margin ($4\times10^5$ calls) and from $2\times10^6$ triples drawn from the exact conditional law, trains 2{,}000 steps on them with replay and the old pair failures, and measures the triple failure rate on a fixed, separate sample of $3\times10^6$ triples. Over 4 rounds the known failing triples fell from 929 to 0 (seed 0) and from 808 to 0 (seed 1), and annealing finds from 148 to 12 and from 114 to 11; the sampled rate went from 3 of $3\times10^6$ to 0 (95\% upper end $1.3\times10^{-6}$) and to 1 ($3.3\times10^{-7}$, interval $0.6$ to $18.9\times10^{-7}$). Because this sample is small, it cannot show a reduction of the triple rate at the $10^{-7}$ level that matters. Training on triples broke pairs again in seed 0 (1, then 2 failing pairs), and two extra rounds against the pair certificate restored it; seed 1 kept 0 failing pairs. It also cost accuracy. Against the released network on the same held-out shots, at $p=3\times10^{-3}$ the networks fail 855 and 863 times against 801 ($+6.7\%$ and $+7.7\%$, McNemar $p=0.007$ and $0.003$; $0.043$ and $0.018$ after Holm over the 8 tests), and seed 1 also at $4\times10^{-3}$ (2{,}907 against 2{,}796, $+4.0\%$, $p=0.001$; $0.009$ after Holm); the other cells are 15 and 16 against 13 at $10^{-3}$, 139 and 143 against 138 at $2\times10^{-3}$ and 2{,}846 (seed 0) against 2{,}796 at $4\times10^{-3}$, all with $p\ge0.14$. On the same fault sets the triple-trained networks fail on 10 and 11 of $3\times10^7$ sampled triples (pair-certified: 16, 23 and 19), and their ratios to MWPM are 0.73, 0.66 and 0.59 (seed 0) and 0.73, 0.66 and 0.58 (seed 1) at $p=1.5$, 2 and $3\times10^{-4}$ (\cref{tab:payoff}). On the shared sampled triples the triple stage fails on 8 and 9 triples where its starting network does not, and the starting network on 14 and 21 where it does not (exact McNemar $p=0.29$ and $0.043$; $0.086$ after Holm over the two seeds), so the reduction of sampled triple failures from 16 and 23 to 10 and 11 is suggestive but not established. Over all strata the paired ratio difference to the pair-certified start has a 95\% interval that includes 0 at every $p$ for both seeds (\cref{app:pipeline}): the triple stage gains at $w=3$ but loses at $w=4$ to 7, and with the guard it is worse than its start (0.52 and 0.50 against 0.47 and 0.46 at $2\times10^{-4}$, \cref{tab:payoff}). Because triple failures remain, the computed model still predicts a crossover, at $7.8\times10^{-5}$ and $8.2\times10^{-5}$, with a predicted ratio of 4.8 and 5.2 at $10^{-5}$. The known triples were used in training, so their count of 0 is not a held-out measure. Fresh searches with seeds not used in training (\texttt{46\_certified\_triples\_d7.py}: three annealing and three random runs of $4\times10^5$ calls each) still find 24 and 27 distinct failing triples in the triple-trained networks, against 307 to 374 in the three pair-certified ones and 366 in the released one; random search found none in the triple-trained networks. The triple stage is therefore not a certificate, and we do not claim $\deff=4$ for any trained network.

\begin{table}[t]
  \centering
  \caption{Direct stratified simulation at $d=7$ on the same $7.3\times10^7$ sampled fault sets: GNN/MWPM ratio with 95\% paired-bootstrap interval. Below 1: better than matching. $^{\dagger}$: network plus the $t=3$ meet-in-the-middle guard, computed from per-set flags with the network run on CPU (released network: GPU) (\cref{app:pipeline}).}
  \label{tab:payoff}
  \footnotesize
  \setlength{\tabcolsep}{3pt}
  \resizebox{\columnwidth}{!}{\begin{tabular}{lccc}
\toprule
$d=7$ model & $p=1.5\times10^{-4}$ & $2\times10^{-4}$ & $3\times10^{-4}$ \\
\midrule
released & 1.86 [1.64, 2.10] & 1.25 [1.10, 1.40] & 0.80 [0.71, 0.89] \\
pair-certified (s0) & 0.81 [0.65, 1.00] & 0.69 [0.58, 0.82] & 0.58 [0.51, 0.66] \\
pair-certified (s1) & 0.94 [0.75, 1.15] & 0.78 [0.64, 0.92] & 0.62 [0.54, 0.70] \\
pair-certified (s2) & 0.87 [0.69, 1.08] & 0.74 [0.61, 0.87] & 0.60 [0.53, 0.68] \\
pair-certified + triple stage (s0) & 0.73 [0.60, 0.89] & 0.66 [0.56, 0.77] & 0.59 [0.53, 0.66] \\
pair-certified + triple stage (s1) & 0.73 [0.60, 0.89] & 0.66 [0.56, 0.77] & 0.58 [0.52, 0.65] \\
released + guard ($t=3$)$^{\dagger}$ & 0.51 [0.45, 0.57] & 0.50 [0.45, 0.55] & 0.48 [0.44, 0.53] \\
pair-certified + guard ($t=3$) (s0)$^{\dagger}$ & 0.48 [0.43, 0.53] & 0.47 [0.42, 0.52] & 0.46 [0.42, 0.51] \\
pair-certified + guard ($t=3$) (s1)$^{\dagger}$ & 0.47 [0.41, 0.52] & 0.46 [0.41, 0.51] & 0.45 [0.41, 0.49] \\
pair-certified + guard ($t=3$) (s2)$^{\dagger}$ & 0.48 [0.43, 0.53] & 0.47 [0.42, 0.52] & 0.46 [0.42, 0.51] \\
pair-cert.\ + triple stage + guard ($t=3$) (s0)$^{\dagger}$ & 0.52 [0.47, 0.58] & 0.52 [0.48, 0.57] & 0.52 [0.48, 0.56] \\
pair-cert.\ + triple stage + guard ($t=3$) (s1)$^{\dagger}$ & 0.51 [0.45, 0.56] & 0.50 [0.46, 0.56] & 0.50 [0.46, 0.55] \\
\bottomrule
\end{tabular}
}
\end{table}

\paragraph{Earlier pilot.} A single-seed pilot with 8 fixed rounds of 4{,}000 steps (\cref{app:finetune}) showed the same pattern over a longer run: the attack-driven network moved between clean and broken from round to round, and training on all 1{,}405{,}326 pairs gave a certified $\deff=3$; training on pairs did not push failures to triples.

\takeaway{Training against the exact certificate restored the pair guarantee in every seed of the GNN (5 of 5 at $d=5$, 3 of 3 at $d=7$) and in 3 of 4 runs of NVIDIA's pre-decoders, in minutes to a few hours on a laptop GPU. Plain fine-tuning never did, and a short attack-based run returned a network that still failed on a pair in 2 of 5 seeds, with no sign from the attack. With the guard, the pair-certified $d=7$ networks are about half as error-prone as matching near the crossover.}

\subsection{RQ4: the guard is correct, and its measured cost is within sampling error}
\label{sec:res-guard}

\paragraph{Correctness with an adversarial network.} To test the theorem in practice, we paired the $d=7$ meet-in-the-middle guard with a network that always returns the opposite of the true flip. On 100{,}000 random fault sets of each size 1, 2 and 3, the guard's lookup found an explanation for every one of the 300{,}000 syndromes, so the network was never consulted, and the guarded decoder was right every time (\texttt{25\_guard3\_adversarial.py}). With the real GNN, the guarded decoder fails on no single fault and no pair at $d=5$ and $d=7$ (\cref{tab:cert}), and on no triple found by either search at $d=7$ (\cref{sec:res-attack}).

\begin{figure}[t]
  \centering
  \includegraphics[width=\textwidth]{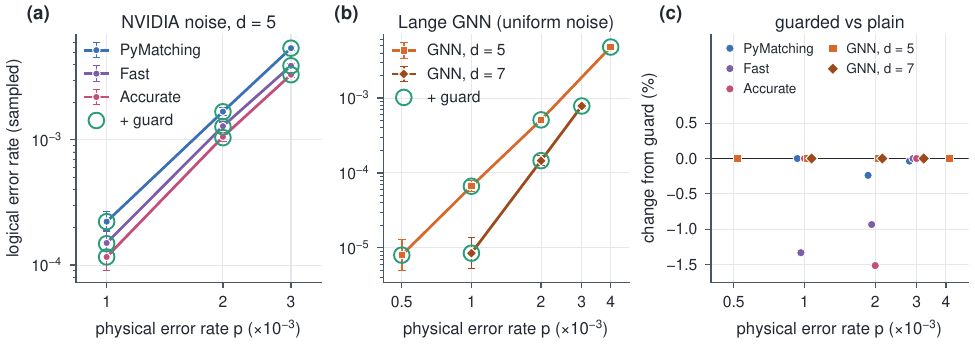}
  \caption{Cost of the guard in sampled logical error rate. (a) NVIDIA's noise model at $d=5$; (b) Lange's GNN at $d=5$ and $d=7$; (c) relative change. Every change is zero or negative; the largest is $-1.5\%$ (NVIDIA). Lange's GNN is unchanged.}
  \label{fig:guard}
\end{figure}

\begin{table}[t]
  \centering
  \caption{Logical error rate of Lange's GNN with and without the guard, counted directly on samples (failures in brackets). At $d=7$ the upper rows use the pair-table guard ($t=2$ entries only), the lower rows the full $t=3$ guard of \cref{alg:guard3}.}
  \label{tab:guard-lange}
  \small
  \begin{tabular}{rlrrrr}
    \toprule
    $d$ & guard & $p$ & shots & GNN & GNN + guard \\
    \midrule
    5 & $t=2$ & $5\times10^{-4}$ & $2\times10^{6}$ & $8.0\times10^{-6}$ (16) & $8.0\times10^{-6}$ (16) \\
    5 & $t=2$ & $10^{-3}$ & $2\times10^{6}$ & $6.65\times10^{-5}$ (133) & $6.65\times10^{-5}$ (133) \\
    5 & $t=2$ & $2\times10^{-3}$ & $10^{6}$ & $5.11\times10^{-4}$ (511) & $5.11\times10^{-4}$ (511) \\
    5 & $t=2$ & $4\times10^{-3}$ & $10^{6}$ & $4.796\times10^{-3}$ (4{,}796) & $4.796\times10^{-3}$ (4{,}796) \\
    \midrule
    7 & pairs & $10^{-3}$ & $2\times10^{6}$ & $8.5\times10^{-6}$ (17) & $8.5\times10^{-6}$ (17) \\
    7 & pairs & $2\times10^{-3}$ & $10^{6}$ & $1.46\times10^{-4}$ (146) & $1.46\times10^{-4}$ (146) \\
    7 & pairs & $3\times10^{-3}$ & $10^{6}$ & $7.83\times10^{-4}$ (783) & $7.83\times10^{-4}$ (783) \\
    7 & $t=3$ & $10^{-3}$ & $5\times10^{5}$ & $8.0\times10^{-6}$ (4) & $8.0\times10^{-6}$ (4) \\
    7 & $t=3$ & $2\times10^{-3}$ & $5\times10^{5}$ & $1.40\times10^{-4}$ (70) & $1.40\times10^{-4}$ (70) \\
    7 & $t=3$ & $3\times10^{-3}$ & $5\times10^{5}$ & $8.70\times10^{-4}$ (435) & $8.70\times10^{-4}$ (435) \\
    \bottomrule
  \end{tabular}
\end{table}

\paragraph{Cost on Lange's GNN within sampling error.} The number of failures with and without the guard is identical in every row of \cref{tab:guard-lange} (\cref{fig:guard}b). Equal counts do not by themselves show equal outcomes, so we also compared the two decoders shot by shot (\texttt{26\_guard\_per\_shot.py}). Over 1.9 million shots (\cref{tab:per-shot}: 500{,}000 at each of three $p$ at $d=5$ with the $t=2$ table, 200{,}000 at each of two $p$ at $d=7$ with the $t=3$ guard; a run separate from \cref{tab:guard-lange}), the guard's lookup answered 1.1 million of them, and it changed the network's answer on exactly one shot: at $d=5$ and $p=10^{-3}$, where it turned a correct answer into a wrong one (39 failures without the guard, 40 with it, in $5\times10^5$ shots). That shot must have had more than $t$ faults, the case where the guard's short explanation can be the wrong one. So the guard can cost accuracy, but in our runs the cost was one shot in 1.9 million, far inside the sampling error.

\begin{table}[t]
  \centering
  \caption{Per-shot comparison of the GNN with and without the guard (sampler seed 11). ``Answered by lookup'': shots on which the guard's table (or, at $d=7$, its meet-in-the-middle lookup) found an explanation of at most $t$ faults. ``Changed'': shots on which the guarded answer differs from the network's; ``broke'': of these, the ones where the network was right.}
  \label{tab:per-shot}
  \small
  \begin{tabular}{rlrrrrrr}
\toprule
$d$ & guard & $p$ & shots & answered by lookup & GNN fails & guarded fails & changed (broke) \\
\midrule
5 & $t=2$ & $10^{-3}$ & 500{,}000 & 473{,}368 & 39 & 40 & 1 (1) \\
5 & $t=2$ & $2\times10^{-3}$ & 500{,}000 & 382{,}149 & 306 & 306 & 0 (0) \\
5 & $t=2$ & $4\times10^{-3}$ & 500{,}000 & 174{,}288 & 2{,}360 & 2{,}360 & 0 (0) \\
7 & $t=3$ & $2\times10^{-3}$ & 200{,}000 & 58{,}822 & 31 & 31 & 0 (0) \\
7 & $t=3$ & $3\times10^{-3}$ & 200{,}000 & 13{,}951 & 145 & 145 & 0 (0) \\
\midrule
\multicolumn{3}{l}{total} & 1{,}900{,}000 & 1{,}102{,}578 & & & 1 (1) \\
\bottomrule
\end{tabular}

\end{table}

\paragraph{Noise-model mismatch.} The table holds syndromes of sets of at most $t$ faults of the assumed model, so it depends only on which fault mechanisms exist, not on their rates. On NVIDIA's $d=5$ circuit the tables built at $p=10^{-3}$ and $3\times10^{-3}$, and from NVIDIA's 25-parameter model and from its uniform option, are identical, so these mismatches cannot change any answer (\cref{app:mismatch}). A missing mechanism can: with two-qubit crosstalk between neighbouring data qubits added to the true noise, the crosstalk-free table answers 0.31\% of the true model's sets of at most two faults wrongly. Measured on $5\times10^5$ crosstalk shots, the effect stays within sampling error (Fast fails 446 times without the guard and 442 with it at $p=10^{-3}$, 5{,}019 and 5{,}026 at $3\times10^{-3}$), but the guarantee no longer holds.

\paragraph{Cost at low noise.} These shots are at $p\ge10^{-3}$, where the guard rarely matters. Near the crossover we read the cost from the direct simulation at $d=7$ (\cref{sec:res-direct}), which ran the guarded and the plain GNN on the same $7.3\times10^7$ sampled fault sets with 3 to 10 faults (\texttt{36\_trace\_numbers.py}). The guard changed the network's answer on 25 of them: it fixed all 21 failing triples, and among the $3\times10^7$ four-fault sets it fixed 2 and broke 2. It changed no answer on sets of 5 to 10 faults. So at low $p$ the cost is of order $10^{-7}$ of the four-fault shots, as the $p^{t+1}$ argument of \cref{sec:method-guard} predicts, while the gain is the whole pair and triple term.

\begin{table}[t]
  \centering
  \caption{Logical error rate on NVIDIA's noise model at $d=5$, with and without the guard ($5\times10^5$ shots per point; units of $10^{-3}$; 95\% Wilson intervals in \cref{app:ler}).}
  \label{tab:nvidia-guard}
  \small
  \begin{tabular}{rrrrrrr}
    \toprule
    $p$ & PyM. & PyM.\,+\,guard & Fast & Fast\,+\,guard & Accurate & Acc.\,+\,guard \\
    \midrule
    $10^{-3}$ & 0.222 & 0.222 & 0.150 & 0.148 & 0.116 & 0.116 \\
    $2\times10^{-3}$ & 1.678 & 1.674 & 1.284 & 1.272 & 1.056 & 1.040 \\
    $3\times10^{-3}$ & 5.392 & 5.390 & 3.900 & 3.900 & 3.310 & 3.310 \\
    \bottomrule
  \end{tabular}
\end{table}

\paragraph{No measurable loss on NVIDIA's noise.} On NVIDIA's model at $d=5$ the guard never raised the rate of any decoder and sometimes lowered it slightly (\cref{tab:nvidia-guard}, \cref{fig:guard}a,c). The largest change is for Accurate at $p=2\times10^{-3}$: from $1.056\times10^{-3}$ (528 failures) to $1.040\times10^{-3}$ (520 failures), a 1.5\% drop. These changes are well inside the sampling error, so we do not claim a gain, only that there is no loss.

\paragraph{Build cost.} At $d=5$ the full $t=2$ table has at most $1+1{,}677+1{,}405{,}326$ entries. At $d=7$ the meet-in-the-middle table has 14{,}650{,}302 distinct syndromes, 81\% of the $18{,}141{,}277$ fault sets of size at most 2, and takes about 10 seconds to build (\cref{tab:timing}). A full $t=3$ table would have up to $\binom{6023}{3}$ entries, about $2{,}500\times$ more.

\paragraph{Time and memory.}\label{sec:res-timing} \Cref{tab:timing} gives the measured wall-clock cost per non-empty syndrome on our laptop (12-core CPU, RTX 2050 with 4~GB; script \texttt{30\_timing.py}, syndromes sampled at $p=10^{-3}$). The guard lookup is a Python dictionary query: median 0.4~$\mu$s at $d=5$ and 2.2~$\mu$s at $d=7$. At $d=7$ the 99th percentile is 80~$\mu$s, because a syndrome with more than two faults needs up to $1+|A(D)|$ queries, and Python adds overhead to each. The lookup hits the table on 91\% ($d=5$) and 76\% ($d=7$) of the non-empty syndromes at this $p$. One PyMatching call takes 4 to 5~$\mu$s per shot, and 0.5 to 1.1~$\mu$s per shot in batches of 1{,}024. The GNN takes 1.4 to 2.2~ms for a single syndrome on either device, and 103 to 324~$\mu$s per syndrome in batches of 1024 with our port of the authors' graph construction. Building the $k$-nearest-neighbour graphs for all syndromes of a batch at once (same model, same predictions on every syndrome we compared, including all known failing sets) brings this to 15~$\mu$s ($d=5$) and 36~$\mu$s ($d=7$) on the GPU. The guard's median cost is below that of one unbatched PyMatching call in every setting, and below batched PyMatching at $d=5$ (0.4 against 0.5~$\mu$s) but not at $d=7$ (2.2 against 1.1~$\mu$s), where its 99th percentile is far higher; it is two to three orders of magnitude below that of the network. The table needs 0.46~GB of RAM at $d=5$ and 1.84~GB at $d=7$ (growth of the process's resident memory) and takes about 10~s to build in both cases. These are Python numbers, not those of an optimised decoder, and none of the three decoders is near the roughly 1~$\mu$s per round needed for real-time decoding of a superconducting device; we did not build or time a compiled implementation. In its present form the guard is therefore a fix for software decoders; a streaming hardware decoder would need a hardware table, which we did not build.

\begin{table}[t]
  \centering
  \caption{Measured wall-clock cost per non-empty syndrome (median and 99th percentile over single calls; for batches, the time of one batch divided by its size) and the guard table's size. Uniform noise, syndromes sampled at $p=10^{-3}$. ``Batched $k$-NN'' is the same GNN with the nearest-neighbour graph built for the whole batch at once. Python implementation, not optimised.}
  \label{tab:timing}
  \small
  \begin{tabular}{lrrrr}
\toprule
 & \multicolumn{2}{c}{$d=5$} & \multicolumn{2}{c}{$d=7$} \\
\cmidrule(lr){2-3}\cmidrule(lr){4-5}
Per syndrome ($\mu$s) & median & 99th pct. & median & 99th pct. \\
\midrule
Guard lookup (Python dict) & 0.4 & 1.4 & 2.2 & 79.7 \\
PyMatching{,} one shot & 4.3 & 8.0 & 5.2 & 9.3 \\
PyMatching{,} batch 1024 & 0.5 & 0.6 & 1.1 & 1.2 \\
GNN{,} CPU{,} batch 1 & 1{,}424 & 7{,}849 & 1{,}658 & 7{,}838 \\
GNN{,} CPU{,} batch 1024 & 103 & 884 & 324 & 635 \\
GNN{,} GPU{,} batch 1 & 2{,}041 & 3{,}050 & 2{,}177 & 3{,}305 \\
GNN{,} GPU{,} batch 1024 & 105 & 135 & 152 & 232 \\
GNN{,} GPU{,} batch 1024{,} batched $k$-NN & 14.5 & 16.6 & 35.5 & 40.7 \\
\midrule
Table entries & \multicolumn{2}{r}{1{,}312{,}779} & \multicolumn{2}{r}{14{,}650{,}302} \\
Table memory (GB{,} process RSS) & \multicolumn{2}{r}{0.46} & \multicolumn{2}{r}{1.84} \\
Table build time (s) & \multicolumn{2}{r}{9.6} & \multicolumn{2}{r}{10.3} \\
\bottomrule
\end{tabular}

\end{table}

\paragraph{A table-free guard triggered by matching is not exact.}\label{sec:res-mwpm-guard} A natural alternative avoids the table: run MWPM, and if its correction is small, answer with MWPM's logical; otherwise ask the network. We built a matcher on Stim's DEM with hyperedges decomposed (as PyMatching requires) and every edge given weight 1, so it returns a correction $C$ with the fewest edges. Every edge of this graph has the detectors and observable of a real fault, so $C$ is itself a fault set. We tested two triggers: (A) $|C|\le t$, and (B) $C$ can be rewritten as at most $t$ faults of the full DEM, where any group of edges whose detectors and observable add up to one fault counts once (maximum packing, by brute force). When either trigger fires, $C$ (or its regrouping) is a set of at most $t$ faults with the right syndrome, so by \cref{lem:unique} the answer is right for every $|e|\le t$; in every set we checked, the fired answer was indeed right. The guarantee therefore fails exactly on the small fault sets where the trigger does not fire, and we counted these by enumeration (\texttt{32\_mwpm\_guard.py}, \cref{tab:mwpm-guard}). Trigger A misses most pairs (89\% at $d=5$, 44\% at $d=7$), because a single hyperedge fault becomes two edges. Trigger B misses far fewer, 7.4\% of pairs at $d=5$ and 0.9\% at $d=7$, but not zero: the fewest-edge correction can pair the detectors of two faults across each other, and then no regrouping into $t$ faults exists. With the GNN behind it, trigger B still fails on 1 of the 27 failing pairs at $d=5$, on 5 of the 8 at $d=7$, and on 200 of the first 594 known failing triples (seeds 100 to 104); on NVIDIA's model at $d=5$ it leaves 26, 98 and 58 failing pairs for PyMatching, Fast and Accurate. The table guard fails on none. So on circuit-level DEMs with hyperedges, a matching trigger is not a substitute for the table, and the statement ``MWPM finds a smallest explanation'' holds only for graphlike, equal-weight models (\cref{prop:upper}). In sampled shots the matching guard costs nothing measurable either: on 500{,}000 shots each at $p=10^{-3}$ and $2\times10^{-3}$ for $d=5$ and $d=7$ (\texttt{32b\_mwpm\_guard\_cost.py}), its answers equal those of the table guard on every shot, with the same failure counts as the plain GNN (37 and 271 at $d=5$, 3 and 80 at $d=7$). Its Python cost is a median of 16~$\mu$s ($d=5$) and 34~$\mu$s ($d=7$) per syndrome (99th percentile 83 and 238~$\mu$s), more than the table lookup, but it needs no table and so its memory does not grow like $N^t$.

\begin{table}[t]
  \centering
  \caption{Matching-triggered guard, checked by enumeration. ``Not covered'': fault sets for which trigger A (edge count $\le t$) or B (fault count $\le t$) does not fire, so the network answers. ``Failures'': failing sets of the plain decoder, of the decoder with each trigger, and with the table guard (0 by enumeration for pairs; by \cref{prop:guard3} for triples). Uniform model: Lange's GNN; NVIDIA model: $p=3\times10^{-3}$.}
  \label{tab:mwpm-guard}
  \small
  \resizebox{\textwidth}{!}{\begin{tabular}{lllrrrrrr}
\toprule
 & & & \multicolumn{2}{c}{not covered} & \multicolumn{4}{c}{failures} \\
\cmidrule(lr){4-5}\cmidrule(lr){6-9}
Model & Sets & Decoder & edge & fault & plain & edge trig. & fault trig. & table \\
\midrule
Uniform $d=5$ & all pairs & GNN & 1{,}245{,}811 & 103{,}304 & 27 & 23 & 1 & 0 \\
Uniform $d=7$ & all pairs & GNN & 8{,}065{,}850 & 159{,}756 & 8 & 6 & 5 & 0 \\
Uniform $d=7$ & first 594 known triples & GNN & 584 & 200 & 594 & 584 & 200 & 0 \\
Uniform $d=7$ & 1{,}998{,}992 random triples & GNN & 1{,}907{,}660 & 146{,}390 & n/a & 16 & 5 & 0 \\
NVIDIA $d=5$ & all pairs & PyMatching & 1{,}224{,}525 & 90{,}219 & 588 & 569 & 26 & 0 \\
NVIDIA $d=5$ & all pairs & Fast & 1{,}224{,}525 & 90{,}219 & 450 & 391 & 98 & 0 \\
NVIDIA $d=5$ & all pairs & Accurate & 1{,}224{,}525 & 90{,}219 & 281 & 261 & 58 & 0 \\
\bottomrule
\end{tabular}
}
\end{table}

\takeaway{The guard is correct for any network, as the adversarial test shows, and its cost in accuracy was within sampling error at every noise level we tested, including near the $d=7$ crossover; it never raised the sampled error rate of any NVIDIA pipeline.}

\section{Discussion}
\label{sec:discussion}

\paragraph{What this means for decoder evaluation.} Average accuracy at today's noise levels does not tell us how a neural decoder behaves as hardware improves. Lange's GNN at $d=5$ and $d=7$, both NVIDIA pre-decoders at $d=5$, and NVIDIA's Fast model at $d=7$ can all be broken by two faults. At $d=7$ this makes the GNN 1.25 times worse than MWPM at $p=2\times10^{-4}$ in direct simulation, and 3.6 times worse at $p=10^{-4}$ by our computed curves, an error rate that current hardware is moving toward \citep{google2025below}. We suggest that papers on new decoders report, next to the logical error rate, the certified failure counts $\Fw(1),\dots,\Fw(t)$ wherever enumeration is affordable, and the results of a margin search where it is not. For pairs this costs minutes at $d=5$ and under an hour at $d=7$ on a laptop.

\paragraph{What this means for deployment.} A hardware team can run the certifier on a supplied decoder without access to its training data or weights, because \cref{alg:cert} needs only the decoder's outputs. If the certificate finds failures, the guard removes them without retraining. Because the guard is exact for any network, it also protects against failures that the certificate did not cover, such as the unchecked triples of NVIDIA's models at $d=7$, as long as the circuit-level fault model is right. The table depends only on which fault mechanisms exist, not on their rates, so rate mismatch cannot affect it; mechanisms that are missing from the model can (\cref{sec:res-guard}).

\paragraph{Why the failures arise.} Our data support only a partial answer, and we state it as a hypothesis. All of the GNN's failing pairs involve hyperedge or space-time faults, which create syndromes that span both space and time, and 17 of 27 at $d=5$ touch the first or last round, where the detector graph has a boundary in time. In most pairs at $d=5$ the two faults share a detector that therefore stays silent, so the syndrome looks like a longer chain. Such syndromes are rare in training data: under the uniform model at $p=10^{-3}$, a specific pair of faults occurs with probability of order $10^{-8}$ to $10^{-7}$ per shot, so a network trained on millions of samples sees each one rarely or never. A network can then interpolate wrongly on them without any cost in training loss. This view is consistent with what we see, and with the fine-tuning result that adding the rare pairs to training removes the pair failures (\cref{sec:res-certtrain}), but that experiment does not show that rarity is the only cause.

\paragraph{Why the pre-decoders behave differently.} The NVIDIA pipelines start from PyMatching, which on their noise model already fails on 588 pairs at $d=5$. Adding the pre-decoder changes this to 450 and 281, but the network's local corrections create new failures of their own. At $d=7$ PyMatching fails on no pair and Accurate also fails on none, which suggests that the larger receptive field and the larger code both help. We do not have data to separate the two effects.

\paragraph{Should we train the problem away?} Yes, if the network can be retrained and the certificate is affordable (\cref{sec:res-certtrain}). Training against the exact certificate restored the pair guarantee in every seed at $d=5$ and $d=7$ and in 3 of 4 runs on NVIDIA's pre-decoders, while plain fine-tuning never did and short runs of training on attack finds \citep{madry2018towards,ikeda2025probing} stopped with a still-failing network in 2 of 5 seeds. The certificate is what makes the difference: it tells the training loop when to stop and supplies the failures an attack misses. Longer attack-driven runs (at least 8 rounds) did end certified in 5 of 5 seeds, but only the certificate could tell. Its cost is one pass over all pairs per round, which grows like $d^6$, and at $d=7$ it cannot cover triples. The guard gives the full $t$-fault guarantee directly for any network, so the two combine: a certified network has fewer syndromes for the guard to override, and the guard covers the fault-set sizes that certified training cannot reach (triples at $d=7$).

\paragraph{Guard or training?} At $d=7$ the guard is the deployable fix and does almost all of the work: the released GNN plus the guard is already 0.48 to 0.51 times matching at $p=1.5$ to $3\times10^{-4}$, and pair-certified training adds a small gain on top (ratio lower by 0.02 to 0.04, significant in all cells for seed 1, at $1.5\times10^{-4}$ for seed 2, in none for seed 0). Certified training is the fix when the network must stand alone, with no table in memory and no lookup in the latency path, or when the table is unaffordable (beyond $d=9$); at $d=5$ it gives the full guarantee without a table.

\paragraph{Relevance today, and one threshold.} Current superconducting devices run at physical error rates around $10^{-3}$ \citep{google2025below}, about four times above the $d=7$ crossover, where the released GNN is about twice as accurate as matching. Keeping the distance is a requirement for future, lower-noise hardware and larger codes; its loss is not a defect visible on today's devices, and at $d=5$ it is negligible in practice. Recommended threshold: below $p\approx2.5\times10^{-4}$ at $d=7$ (uniform noise), add the guard to any network. (The released GNN crosses matching at $2.44\times10^{-4}$, measured; after pair certification the computed model predicts a crossover near 1.1 to $1.4\times10^{-4}$; with the guard there is none. The other values in \cref{app:whyd7} are bounds and variants of these.)

\subsection{When the guard does not scale, and alternatives}
\label{sec:discussion-scale}

The guard table grows like $\binom{N}{t}$ and $N$ grows like $d^3$, so the full table grows like $d^{3t}$. The meet-in-the-middle version stores $\binom{N}{\lceil t/2\rceil}$-sized tables and pays with more lookups per query. At $d=7$ this is 14.65 million keys; at $d=9$ ($t=4$) it would need all pairs of a model with several times more faults, which is still possible on a server, but at $d=11$ and beyond the tables become impractical.

For the certifier, the step beyond enumeration is a complete verifier over the fault-space $L_0$ ball: branch-and-bound \citep{bunel2018unified,wang2021beta} with the cardinality constraint $|e|\le w$ could prune most of the $3.6\times10^{10}$ triples at $d=7$, since the failures we found cluster on few faults. We have not built it. For the guard there are several alternatives; we evaluated only the first. (1) \emph{A matching trigger.} We evaluated this one (\cref{sec:res-mwpm-guard}): it needs no table and costs nothing measurable in accuracy, but on Stim's decomposed DEMs its better trigger (B, fault count) does not fire on 0.9 to 7.4\% of fault pairs (trigger A on 44 to 89\%), and it leaves some failing pairs and triples in place, so it gives no guarantee. A trigger that searches for small explanations among the hyperedge faults themselves, rather than in the decomposed graph, might close this gap; we have not built one. (2) \emph{Local tables.} Most failing sets we found are local in space and time. A guard that checks only syndromes with few fired detectors, or only local windows, would be much smaller, but would lose the proof unless the window is chosen with care. (3) \emph{Learned triggers.} A confidence threshold on $|z|$ would catch most failures at $d=5$ but not the confident ones at $d=7$ (median $|z|=0.94$, maximum 5.91), so it cannot replace an exact trigger. (4) \emph{Speed.} Our implementation is in Python. Its median lookup takes 0.4~$\mu$s at $d=5$ and 2.2~$\mu$s at $d=7$, less than one unbatched PyMatching call (at $d=7$ more than batched PyMatching, 1.1~$\mu$s), and its tail at $d=7$ reaches 80~$\mu$s (\cref{tab:timing}). For real-time decoding, where each round must be handled in about a microsecond \citep{google2025below}, the lookup would need a compiled hash table or a perfect hash, and so would the network. We do not claim real-time performance.

\section{Limitations}
\label{sec:limitations}

\begin{enumerate}[leftmargin=*,itemsep=2pt,topsep=2pt]
  \item \textbf{Noise models and model mismatch.} We use two circuit-level Pauli models: uniform depolarizing noise and NVIDIA's 25-parameter model. Real devices also have correlated errors across qubits, leakage and drift. A certificate holds for the fault model it was computed on, and only for faults in that model; leakage and erasure are outside our fault sets. The guard's table does not depend on the rates, so a rate mismatch cannot hurt it, but under one test with unmodelled crosstalk it answered 0.31\% of small fault sets wrongly (\cref{app:mismatch}); we tested only this one kind of missing mechanism.
  \item \textbf{Decoder families, circuits and data.} We test two families with public weights: Lange et al.'s GNNs and NVIDIA's pre-decoders. Transformer decoders such as AlphaQubit \citep{bausch2024alphaqubit,senior2025scalable} have no public weights, so we could not test them. We use only $Z$-basis memory experiments with one circuit schedule per family; we did not test SI1000 (superconducting-inspired) noise \citep{gidney2021honeycomb}, the $X$ basis, stability or lattice-surgery experiments, or hardware data.
  \item \textbf{Code sizes.} We stop at $d=7$, and at $d=7$ we enumerate pairs only. Triples are searched, not enumerated. For the GNN at $d=7$, the 1{,}132 triples we found are a small part of the total (a very uncertain estimate is $1.9\times10^5$), so we take $\phi_3$ from sampling, not from the list. For NVIDIA's models at $d=7$ we did not check triples at all, and the finding that Fast has $\deff=2$ there rests on one pair.
  \item \textbf{Sampled terms.} For the computed curves, $\phi_w$ for $w\ge3$ is sampled with approximate Wilson bands; these are point estimates, not bounds. At $d=7$ the terms for $w=3$ to 10 come from the exact conditional law at $p_0=2\times10^{-4}$, and we treat them as independent of $p$, which holds to first order; the terms above $w=10$ and all terms at $d=5$ come from a first-order sampler.
  \item \textbf{Crossover value.} The direct simulation places the $d=7$ crossover at $2.44\times10^{-4}$ (95\% interval 2.21 to $2.68\times10^{-4}$), with the GNN significantly worse than MWPM at $1.5$ and $2\times10^{-4}$. Below $1.5\times10^{-4}$ we have only computed curves; the ratio of about 290 at $10^{-5}$ is a model prediction, not a measurement, though it is dominated by the exact pair term.
  \item \textbf{Attack evaluation.} Recall is measured on three complete lists at $d=5$ (27, 450 and 281 pairs) with 10 seeds, but only for pairs. Our relaxation, policy-gradient and cross-entropy searches are our own implementations in the spirit of published attacks \citep{ikeda2025probing}, not their code, and other hyperparameters might do better; we did not run the attack of \citet{lenssen2025fooling}. The GNN and NVIDIA recall figures use different access models (logit versus right-or-wrong answers). The capture-recapture estimate of the number of failing triples at $d=7$ rests on only 3 recaptures and is very uncertain.
  \item \textbf{Causes and training.} Our explanation of why the failures arise (\cref{sec:discussion}) is a hypothesis consistent with the data, not a tested claim. Certified training was run on two architectures (Lange et al.'s GNN; NVIDIA's pre-decoders at $d=5$, 4 runs, one of which did not certify within 10 rounds), each with one recipe and one choice of hard-example weight, with few seeds (5 at $d=5$, 3 at $d=7$); we did not vary the hard-set weight, steps per round or learning rate, nor train from scratch, and we chose the $\geq$8-round setting after seeing the cost of early stopping (its matched attack-only control is reported). At $d=7$ it certifies pairs only, not the full $t=3$. The plain-fine-tuning control at $d=7$ did not run (GPU memory), and one $d=5$ plain seed stopped after 4 of 8 rounds. On NVIDIA's models it costs 2.0 to 5.5\% more held-out failures. We ran no provable-repair baseline \citep{sotoudeh2021provable,fu2022sound}. Future work: pair certificates and certified training at $d=9$, triple certificates by branch-and-bound pruning, a repair baseline, and a sweep of the hard-set weight. We did not test certified training under the crosstalk model, or the crossover against correlated matching. The 588 PyMatching failures on NVIDIA's model are specific to its edge weights at $p=3\times10^{-3}$.
  \item \textbf{Guard cost and growth.} The full table grows like $N^t$, that is like $d^{3t}$; the meet-in-the-middle version stores all pairs and still grows quickly with $d$. We measured the guard's cost in accuracy and its wall-clock cost in Python (\cref{tab:timing}); we did not build a compiled or hardware implementation, so we make no claim about real-time latency. The table-free matching trigger we tried is not exact on hyperedge DEMs (\cref{tab:mwpm-guard}), so we have no exact guard that scales beyond $d=7$.
  \item \textbf{Our own GNN.} The sanity-check network of \cref{app:ours} is much weaker than the published ones at $d=5$, and we use it only to check the tools, not to draw conclusions.
\end{enumerate}

\section{Conclusion}
\label{sec:conclusion}

A neural decoder that is twice as accurate as matching on average can still fail on two faults. We showed this exactly, by checking every fault pair, for two families of published decoders on two noise models, and at $d=7$ such failures make a published GNN worse than matching below a physical error rate of $2.44\times10^{-4}$ in direct simulation. Attacks find many of these failures but not all, so they cannot tell when training has removed them. Training against the exact certificate can: certified training restored the pair guarantee in 5 of 5 seeds at $d=5$, 3 of 3 at $d=7$ and 3 of 4 runs of NVIDIA's pre-decoders, where plain fine-tuning on the same data never did. On the GNN no held-out cost of pair-certified training survives a multiple-comparison correction; on NVIDIA's models it costs 2.0 to 5.5\%. In direct simulation the pair-certified $d=7$ networks are better than matching at $p=2$ and $3\times10^{-4}$ in all three seeds, and with the $t=3$ guard they are 0.45 to 0.48 times matching at $p=1.5$ to $3\times10^{-4}$. The network's own guarantee still stops at pairs: a sampled triple stage gave a suggestive but not significant gain, and certifying triples at $d=7$ remains open. For networks that cannot be retrained, a simple lookup guard with a proof restores correction of up to $t$ faults at deployment. We hope that certified failure counts become a routine part of reporting new decoders, and that certificates, not attacks, decide when robust training is done.

\section*{Impact Statement}
This work aims to make decoders for future quantum computers more reliable. The attacks need full access to a decoder and a simulator; they are a testing tool, not a way to harm a running device, which is not normally exposed to chosen faults. We see no negative societal consequences that need specific mention.

\section*{AI Disclosure}
An AI assistant (Claude, Anthropic) was used to help write the experiment code and to draft and edit the text. The authors designed the study, checked every result against the raw outputs, and take full responsibility for the content.

\bibliography{refs}
\bibliographystyle{plainnat}

\newpage
\appendix
\crefalias{section}{appendix}\crefalias{subsection}{appendix}

\section{Proofs}
\label{app:proofs}

Throughout, the fault model $(H,L)$ has circuit distance at least $d$: every $e$ with $He=0$ and $Le=1$ has $|e|\ge d$. For our results only the absence of undetectable logical errors with at most $2t$ faults is needed. We prove this by an exact search for both models at $d=5$ and $d=7$ and for the uniform model at $d=3$ (\cref{app:circuits}).

\paragraph{Proof of \cref{lem:unique}.} Given in \cref{sec:prelim-deff}. The argument is the standard one by which a code of distance $d$ corrects $t$ errors \citep{gottesman1997stabilizer}, applied to the fault model $(H,L)$ instead of to Pauli errors on data qubits. We note that it uses only $|e\oplus e'|\le|e|+|e'|\le 2t\le d-1$, so it also holds for $|e|+|e'|\le d-1$, which is what the meet-in-the-middle guard uses.

\paragraph{Proof of \cref{prop:upper}.} \emph{Upper bound.} Assume the circuit distance is exactly $d$, so some $u$ with $Hu=0$, $Lu=1$ and $|u|=d$ exists. Split its faults into $a$ with $|a|=t+1$ and $b=u\oplus a$ with $|b|=d-t-1$. For odd $d=2t+1$, $|b|=t$; the same split works for even $d$, since $d\le 2t+2$ gives $|b|\le t+1$. Then $Ha=Hb$ and $La\neq Lb$. Any decoder gives the same answer on both syndromes, so it is wrong on one of them, which has at most $t+1$ faults. Hence $\deff\le t+1$.

\emph{MWPM reaches the bound.} Assume the DEM is graphlike and all faults have the same weight, so MWPM returns a correction $e'$ of minimum size with $He'=He$. If $|e|\le t$, then $|e'|\le|e|\le t$, and $Le'=Le$ by \cref{lem:unique}. So MWPM is right on every set of at most $t$ faults. (With unequal weights, or when hyperedges are split into several edges, the minimum-weight matching need not have the fewest DEM faults and this argument fails; the 588 PyMatching failures on NVIDIA's model show that this happens in practice.)

\paragraph{Proof of \cref{thm:guard}.} \emph{Well defined.} If two sets $e,e'$ with $|e|,|e'|\le t$ have $He=He'$, then $Le=Le'$ by \cref{lem:unique}, so $\mathcal{T}$ assigns one value to each key. \emph{Correct on small sets.} Let $|e|\le t$ and $s=He$. Then $s$ is a key of $\mathcal{T}$ by construction, and $g(s)=\mathcal{T}[s]=Le'$ for some $e'$ with $|e'|\le t$ and $He'=s$, which equals $Le$. So $g$ is right on every set of at most $t$ faults, and $\deff(g)\ge t+1$. \emph{Equality.} By \cref{prop:upper} applied to $g$, $\deff(g)\le t+1$ when the circuit distance is exactly $d$. \qed

\paragraph{Proof of \cref{prop:guard3}.} Let $\mathcal{T}_2$ hold every syndrome made by at most 2 faults, with its logical flip (well defined by \cref{lem:unique}, since $2+2<7$); it contains the key $0$ (the empty set). Let $e$ have at most 3 faults and syndrome $s$. We show that \cref{alg:guard3} returns $Le$ without calling $f$.
\begin{itemize}[leftmargin=*,itemsep=1pt]
  \item If $|e|\le2$, then $s\in \mathcal{T}_2$ and the answer is $\mathcal{T}_2[s]=Le$.
  \item If $|e|=3$ and $s\in \mathcal{T}_2$ (this includes $s=0$), the answer $\mathcal{T}_2[s]=Le''$ for some $|e''|\le2$ with $He''=s$. Then $|e\oplus e''|\le5<7$ and $H(e\oplus e'')=0$, so $Le''=Le$.
  \item Otherwise $|e|=3$, $s\neq0$ and $s\notin \mathcal{T}_2$. Let $D$ be the first fired detector. Detector $D$ fires, so an odd number of the three faults in $e$ flip it; take one of them, $a$. Then $e\setminus\{a\}$ has 2 faults and syndrome $s\oplus h_a$, which is in $\mathcal{T}_2$. Since $a\in A(D)$, the loop reaches $a$ unless it returns earlier. Whenever the loop returns, at some $a'\in A(D)$, the answer is $\mathcal{T}_2[s\oplus h_{a'}]\oplus\ell_{a'}=Le'$ for a set $e'$ with $|e'|\le3$ and $He'=s$. Then $|e\oplus e'|\le6<7$, so $Le'=Le$.
\end{itemize}
Hence the guarded decoder is right on every $e$ with $|e|\le3$, and its effective distance is at least 4. Each query costs at most $1+|A(D)|$ table lookups. \qed

\paragraph{The general meet-in-the-middle guard.} Splitting a search into two halves that meet in a stored table is a classic technique \citep{diffie1977exhaustive}; its use in the guard, and the exactness argument, are ours. The same argument works for any $t$ with a table of all syndromes of at most $\lceil t/2\rceil$ faults and a search over $\lfloor t/2\rfloor$ faults that touch fired detectors, as long as every reconstructed set has at most $t$ faults. We only implemented and tested $t=3$.

\paragraph{The low-noise slope.} From \cref{eq:spectrum} and \cref{eq:poisson} (the Poisson approximation of the Poisson-binomial law, \citealp{le1960approximation}), if $\phi_w=0$ for $w<k$ and $\phi_k>0$, then $\LER(p)=\frac{(\Lambda p)^k}{k!}\phi_k+O(p^{k+1})$ as $p\to0$. So $\LER\propto p^{\deff}$ at low $p$, and the plain GNN at $d=7$ falls like $p^2$ while MWPM and the guarded GNN fall like $p^4$.

\section{Extended Related Work}
\label{app:related}

\paragraph{Quantum error correction.} The surface code places qubits on a 2D grid and measures local checks called stabilizers \citep{kitaev2003fault,bravyi1998quantum,dennis2002topological}, in the stabilizer formalism of \citet{gottesman1997stabilizer}. \citet{fowler2012surface} give a practical guide to its use for large-scale computing. A code of distance $d$ can correct any set of up to $t=\lfloor (d-1)/2 \rfloor$ faults, but only if the decoder finds a correction of the right class. The threshold is the physical error rate below which larger codes give lower logical error; its existence is the threshold theorem \citep{aharonov1997fault,knill1998resilient,aliferis2006quantum}. Google first showed that a distance-5 code beats a distance-3 code \citep{google2023scaling}. It then ran codes up to distance 7 below threshold, with real-time decoding \citep{google2025below}. Real devices have circuit-level noise: faults can hit any gate, idle step, reset, or measurement, and one fault can flip several detectors. Stim \citep{gidney2021stim} simulates such circuits fast and outputs a detector error model, which most decoders take as input. We build on Stim for all our noise models. Logical failures at low noise are rare, so plain sampling needs huge budgets. \citet{beverland2025failfast} propose ways to probe these rare events directly. Our work shares that goal. The difference is that we enumerate all fault sets of weight one and two, so the result is exact, not a sampled estimate.

\paragraph{Classical decoders and their guarantees.} MWPM maps the syndrome to a graph and finds the lowest-weight explanation \citep{dennis2002topological,edmonds1965paths}. PyMatching made it easy to use \citep{higgott2022pymatching}, and sparse blossom made it fast enough for large codes \citep{higgott2023sparse}. Union-find is almost linear in time and still corrects all errors up to weight $t$ \citep{delfosse2021almost}. For general quantum LDPC codes, belief propagation with ordered statistics decoding (BP-OSD) is a common choice \citep{panteleev2021degenerate,roffe2020decoding}. Correlated matching uses the link between X and Z errors caused by Y errors \citep{fowler2013correlated}. It lowers average error, but \citet{hernando2026correlated} show it can lose effective distance below threshold. That result is close to ours in spirit: a decoder can look better on average while failing on some small fault sets. Exact maximum-likelihood decoding is \#P-hard in general \citep{iyer2015hardness}, so every practical decoder is an approximation. Some systems use a fast decoder first and switch to a slower, more accurate one when needed \citep{toshio2025switching}. Matching has a known distance guarantee on graphlike, equal-weight models. Neural decoders have none, and our certificate measures whether they keep the distance.

\paragraph{Neural decoders.} \citet{torlai2017neural} trained a Boltzmann machine to decode the toric code. \citet{krastanov2017deep} used deep networks as probabilistic decoders for stabilizer codes. \citet{varsamopoulos2018decoding} used feedforward networks on small surface codes. \citet{baireuther2018machine} used recurrent networks to handle correlated errors. \citet{chamberland2018deep} studied neural decoders for fault-tolerant circuits. \citet{lange2025gnn} model the detector graph with a GNN, beat MWPM under circuit-level noise, and release their models, which lets us test them. AlphaQubit, a recurrent transformer, beats strong classical decoders on Google's Sycamore data \citep{bausch2024alphaqubit}. \citet{senior2025scalable} extend this line to a scalable real-time decoder. NVIDIA's Ising pre-decoders use a small convolutional network to clear local errors and pass the rest to matching \citep{chamberland2026predecoder}. \citet{gu2026scalable} train neural decoders that scale to larger codes. \citet{yan2026rethink} ask what neural decoders really add over classical ones. \citet{carty2026graph} use a GNN to decide which shots to keep, a form of learned post-selection. These papers measure average logical error rate over sampled noise. A low average does not imply that every low-weight fault set is corrected. We check this directly and find cases where it fails.

\paragraph{Adversarial attacks.} \citet{szegedy2014intriguing} found that tiny input changes can flip a network's output. \citet{goodfellow2015explaining} explained this with the near-linear behaviour of networks and gave a fast attack. \citet{carlini2017towards} showed that weak attacks give a false sense of safety. \citet{madry2018towards} framed robustness as a min-max problem and trained against strong attacks. In QEC, \citet{lenssen2025fooling} build an adversarial attack on a decoder by choosing error patterns. \citet{ikeda2025probing} train a reinforcement learning agent to find faults that make GNN decoders fail, then retrain with them. \citet{molavi2026analyzing} use program analysis to study decoder behaviour. Attacks find failures but cannot prove that none exist. We use a black-box annealing attack for larger weights, and exhaustive search to give the exact answer at weights one and two.

\paragraph{Verification and certified robustness.} Complete verifiers such as Reluplex \citep{katz2017reluplex} and bound propagation methods such as $\beta$-CROWN \citep{wang2021beta} prove properties of networks over an input region. \citet{wong2018provable} train networks with a convex relaxation that gives provable bounds. Randomized smoothing gives certificates with high probability \citep{cohen2019certified}. These tools assume continuous inputs and norm balls. A decoder's input is a binary syndrome produced by a discrete fault set, and the right threat model is a fault count, not a norm. In this setting, full enumeration at low weight is feasible and exact (pairs up to $d=7$), so we do not need relaxations.

\paragraph{Safe fallback and runtime monitoring.} The simplex architecture runs a high-performance controller next to a simple verified one and switches when the system nears unsafe states \citep{sha2001simplicity}. Shields do the same for reinforcement learning agents by blocking unsafe actions \citep{alshiekh2018shielding}. Confidence-based detectors flag inputs where a network may be wrong \citep{hendrycks2017baseline}. Decoder switching in QEC \citep{toshio2025switching} is a related idea, but it targets speed and accuracy, not a worst-case guarantee. Our guard is a simplex design for decoders. It looks up the syndrome in a table of all low-weight fault sets. On a hit it returns the known correction, and otherwise it trusts the neural decoder. We prove that this restores distance $t+1$ for any decoder, and we measure that it leaves the neural decoder's average accuracy unchanged within sampling error.

\section{Pilot Fine-Tuning Study (Single Seed)}
\label{app:finetune}

This earlier pilot (\texttt{34\_adv\_finetune.py}) is superseded by \cref{sec:res-certtrain}, which uses 5 seeds and a certificate-based stopping rule; its all-pairs arm trains on all pairs, not only on failing ones.

We fine-tuned Lange et al.'s released $d=5$ GNN with their recipe (binary cross-entropy, Adam, fresh Stim data at $p=1$ to $5\times10^{-3}$, empty syndromes skipped), starting from the released weights at the final learning rate of their schedule ($10^{-5}$). Each step adds 100 hard examples to a standard batch of 1{,}000, with their mean loss weighted 1. We ran two arms for 8 rounds of 4{,}000 steps each. In the \emph{attack} arm the hard set starts with the 27 known failing pairs, and after each round an annealing attack ($4\times10^5$ calls, new seed) adds the failures it finds. In the \emph{all pairs} arm the hard set is every single fault and every one of the 1{,}405{,}326 pairs. After every round we certified the network exactly on all singles and pairs; this certificate is used for evaluation only.

\begin{table}[t]
\centering
\caption{Adversarial fine-tuning of Lange's $d=5$ GNN. Certified failing pairs after each round of 4{,}000 steps (no single fault failed in any round), and held-out failures on the same shots ($2\times10^6$ at $p=10^{-3}$, $10^6$ otherwise) for the original network and the final models.}
\label{tab:finetune}
\small
\begin{tabular}{lcccccccc}
\toprule
Round & 1 & 2 & 3 & 4 & 5 & 6 & 7 & 8 \\
\midrule
Attack arm: failing pairs & 2 & 1 & 0 & 1 & 0 & 2 & 0 & 1 \\
All-pairs arm: failing pairs & 2 & 0 & 0 & 0 & 0 & 0 & 0 & 0 \\
\bottomrule
\end{tabular}

\vspace{4pt}
\begin{tabular}{lcccc}
\toprule
Held-out failures & $p=10^{-3}$ & $2\times10^{-3}$ & $3\times10^{-3}$ & $4\times10^{-3}$ \\
\midrule
Original & 117 & 536 & 1{,}948 & 4{,}742 \\
Attack arm, round 8 & 114 & 540 & 1{,}923 & 4{,}722 \\
All-pairs arm, round 8 & 113 & 532 & 1{,}925 & 4{,}693 \\
\bottomrule
\end{tabular}
\end{table}

\Cref{tab:finetune} shows the result. In the attack arm all 27 original failing pairs were fixed after the first round, but new ones appeared: 7 distinct new failing pairs over the 8 rounds, of which the attack found 5. The certificate was clean ($\deff=3$) after rounds 3, 5 and 7, and the final model again fails on one pair, which the attack missed, so it has $\deff=2$. An attack-based stopping rule (stop when the attack finds nothing) would have shipped this $\deff=2$ model. Training on all pairs worked better: after round 1 the certificate found two failing pairs, and from round 2 on it found none, so this model has a certified $\deff=3$ at $d=5$. In neither arm did the held-out error rate change by more than sampling noise at $10^6$ to $2\times10^6$ shots per point; the paired counts of shots that only one model gets wrong are close in every case (for example 225 against 200 at $p=3\times10^{-3}$ in the attack arm). Each arm took about an hour on a laptop GPU, including the attacks and certificates. All of this is one network, one recipe and one training seed per arm, so it shows what can happen, not how often.

Training on pairs could in principle push failures to triples. At $d=5$ triples exceed $t$, so some must fail (MWPM's $\phi_3$ is $1.2\times10^{-3}$), but their number can still grow. With three seeds of the same triple search (400{,}000 calls each, \texttt{39\_finetuned\_triples.py}), random search found 3{,}451 failing triples on the all-pairs model against 3{,}789 on the original, and annealing 15{,}143 against 17{,}507; these counts are summed over the three seeds, not distinct triples. The distinct totals over all seeds and both methods are 18{,}478 (all-pairs model) against 21{,}150 (original); the original model's counts come from the run log and were not re-verified by a second decoder call. So the fine-tuned network fails slightly less often on triples, not more.

These results answer the question only in part. Training on every pair can remove the pair failures at $d=5$, but only the certificate tells us when it has worked: the attack arm moved in and out of $\deff=3$ from round to round, and an attack alone would have declared the final model clean. Training on all pairs needs the full list, which at $d=7$ has 18 million entries and would have to cover triples as well, where the list has $3.6\times10^{10}$ entries. We did not try either at $d=7$.

\takeaway{In a single-seed run, fine-tuning on all pairs gave a $d=5$ GNN with certified $\deff=3$ and no accuracy change detectable at $10^6$ held-out shots; fine-tuning on attack finds fixed the old failures but kept producing new ones, and only exact certification could tell the two apart.}

\section{Additional Checks: Mismatch, Matching Weights, Attack Baselines, Crossover}
\label{app:phase3}

\paragraph{Guard under a mismatched noise model.} \label{app:mismatch} The table holds syndromes of sets of at most $t$ faults of the assumed model, so it depends only on which fault mechanisms exist ($H$ and $L$), not on their rates. We checked this on NVIDIA's $d=5$ circuit (\texttt{42\_guard\_mismatch.py}, \texttt{results/guard\_mismatch.json}). \emph{Rate mismatch:} the tables built at $p=10^{-3}$ and $3\times10^{-3}$ are identical, and so are those of NVIDIA's 25-parameter model and of its uniform option (same 1{,}687 mechanisms, same $H$ and $L$, 1{,}023{,}679 keys); a table built from one model answered all 1{,}423{,}828 sets of at most two faults of the other correctly, and on $5\times10^5$ shots of the 25-parameter model at $p=10^{-3}$ and $3\times10^{-3}$ the two tables gave identical answers on every shot (Fast: 89 failures without guard and 84 with it at $10^{-3}$; 1{,}973 and 1{,}972 at $3\times10^{-3}$). \emph{Mechanism mismatch:} we then added a fault class the table does not know, two-qubit depolarizing crosstalk between horizontally adjacent data qubits once per round at rate $p/2$ (\texttt{42b\_guard\_crosstalk.py}, \texttt{results/guard\_crosstalk.json}; 1{,}967 mechanisms instead of 1{,}687). This lowers the circuit distance: a $t=2$ table of the crosstalk model itself has 11{,}425 conflicting keys. Of the 1{,}935{,}528 sets of at most two faults of the crosstalk model, the crosstalk-free table answers 1{,}162{,}229 and gets 5{,}949 wrong (0.31\%); the rest go to the network. On $5\times10^5$ crosstalk shots, Fast fails 446 times at $p=10^{-3}$ and 5{,}019 times at $3\times10^{-3}$; with the crosstalk-free guard, 442 (7 fixed, 3 broken) and 5{,}026 (6 fixed, 13 broken). So under this mismatch the guard loses its guarantee and its net effect stays within sampling error, but it can override correct answers; the guarantee holds only for the modelled mechanisms.

\paragraph{NVIDIA pre-decoders with matching weights from $p=10^{-3}$.} \label{app:nvweights} The certificates in \cref{tab:nvidia} use PyMatching weights from $p=3\times10^{-3}$, as NVIDIA's evaluation code does, and those weights alone make PyMatching fail on 588 pairs. We re-certified both pipelines with the matcher built from the DEM at $p=10^{-3}$ (\texttt{10\_certify\_nvidia.py --p 0.001}, \texttt{results/cert\_nvidia\_d5\_p1e-3.json}): PyMatching alone fails on 0 pairs, but Fast still fails on 453 of 1{,}422{,}141 pairs and Accurate on 281, so both keep $\deff=2$. The pre-decoders' failures are not caused by the matcher's weights.

\begin{figure}[ht]
  \centering
  \includegraphics[width=0.95\columnwidth]{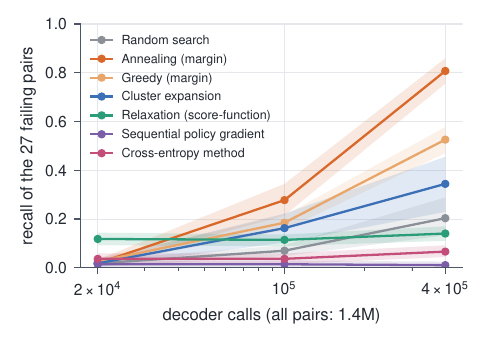}
  \caption{Recall against budget for all seven searches (mean over 10 seeds, band: 95\% bootstrap interval of the mean).}
  \label{fig:recall}
\end{figure}

\paragraph{Published-style attack baselines.} \label{app:baselines} The GNN reads the \emph{set} of fired detectors and builds its graph from it, so there is no input gradient with respect to the fault indicators. We therefore relax the indicators into a distribution and optimise it (\texttt{43\_attack\_baselines.py}): \emph{relaxation}: logits $\theta\in\mathbb{R}^N$ define a distribution over pairs (sampling without replacement from $\mathrm{softmax}(\theta)$), and the expected margin is minimised with the score-function gradient (a one-step policy-gradient agent); \emph{sequential policy gradient}, closer to the reinforcement-learning attack of \citet{ikeda2025probing}: the agent picks a first fault, then a second conditioned on it (rank-16 interaction), reward $=-$margin; and the \emph{cross-entropy method} on per-fault probabilities. Already found pairs earn no extra reward, so each search keeps looking for new ones. These are our implementations in the spirit of the published attacks, not their code. \Cref{tab:baselines} and \cref{fig:recall} give recall against the 27 failing pairs of the $d=5$ GNN, mean over 10 seeds with a 95\% bootstrap interval of the mean (\texttt{43b\_baselines\_analysis.py}). The relaxation is the best method at $2\times10^4$ calls (3.2 pairs against 0.5 for annealing), but every distribution-based search collapses onto a few pairs and stalls (at most 3.8 at $4\times10^5$ calls), while annealing on the margin reaches 21.8 [20.4, 23.2]. Low recall does not mean robustness: every one of these searches would have reported far fewer failures than exist.

\begin{table}[ht]
  \centering
  \caption{Recall (of 27 failing pairs, Lange GNN, $d=5$) against budget: mean over 10 seeds [95\% bootstrap interval of the mean]. Top four rows: \cref{tab:attack}; bottom three: published-style baselines (\cref{app:baselines}).}
  \label{tab:baselines}
  \footnotesize
  \setlength{\tabcolsep}{3pt}
  \resizebox{\columnwidth}{!}{\begin{tabular}{lccc}
\toprule
Method & $2\times10^4$ & $10^5$ & $4\times10^5$ calls \\
\midrule
Random search & 0.5 [0.1, 0.9] & 1.9 [1.3, 2.5] & 5.5 [3.6, 7.8] \\
Annealing (margin) & 0.5 [0.1, 0.9] & 7.5 [5.8, 9.3] & 21.8 [20.4, 23.2] \\
Greedy (margin) & 0.7 [0.3, 1.1] & 5.0 [4.2, 5.8] & 14.2 [12.7, 15.6] \\
Cluster expansion & 0.5 [0.1, 0.9] & 4.4 [2.8, 6.0] & 9.3 [6.2, 12.3] \\
Relaxation (score-function) & 3.2 [2.5, 3.9] & 3.1 [2.4, 3.7] & 3.8 [3.0, 4.6] \\
Sequential policy gradient & 0.4 [0.1, 0.7] & 0.4 [0.0, 0.8] & 0.3 [0.0, 0.7] \\
Cross-entropy method & 1.0 [0.5, 1.6] & 1.0 [0.4, 1.6] & 1.8 [1.2, 2.5] \\
\bottomrule
\end{tabular}
}
\end{table}

\paragraph{Uncertainty of the crossover.} \label{app:crossci} The three noise levels of the direct simulation share the same sampled fault sets (they are drawn at $p_0=2\times10^{-4}$ and reweighted), so their estimates are correlated. A bootstrap that redraws each stratum once and uses the same draw at all three $p$ (\texttt{31c\_crossover\_ci.py}, \texttt{results/crossover\_ci.json}; 4{,}000 draws, log-log interpolation) puts the crossover at $2.44\times10^{-4}$ with 95\% interval $[2.21, 2.68]\times10^{-4}$; every draw crosses between $1.5$ and $3\times10^{-4}$.

\section{Controls, Statistics, the Guarded Pipeline and a Second Architecture}
\label{app:phase4}

\paragraph{Controls for certified training at $d=5$.} \emph{Plain fine-tuning} runs the loop of \cref{alg:certtrain} with the same seeds, and hence the same replay data, but with no hard set, for 8 rounds, and keeps the network of every round. Failing singles and pairs after rounds 1 to 8 were 48, 39, 37, 45, 48, 44, 51, 48 (seed 1), 28, 42, 32, 32, 47, 33, 30, 37 (seed 2), 36, 30, 38, 32, 39, 36, 43, 30 (seed 3) and 37, 49, 52, 44, 59, 33, 41, 31 (seed 4); seed 0 reached 31, 39, 40, 35 after rounds 1 to 4 before the GPU ran out of memory (released: 27). No plain network ever had fewer failing pairs than the released one. At the same number of steps as each short certified run (rounds 2, 4, 3, 2, 4 for seeds 0 to 4), the plain networks fail on 39, 45, 32, 30 and 44 pairs and have 529 to 539 held-out failures at $p=2\times10^{-3}$ (released 536; certified at the same step: 548 to 568), so the 2 to 6\% cost of the short certified runs at that $p$ comes from the hard set, not from the extra steps; at $3$ and $4\times10^{-3}$ the matched plain networks fail less often than the released one (1{,}897 to 1{,}934 and 4{,}623 to 4{,}697). \emph{Attack-only training with at least 8 rounds} uses the attack-driven hard set and stopping rule, but may stop only after round 8. All 5 seeds ended certified after 8 to 10 rounds; on the way, the certificate showed up to 7 failing pairs (seed 3, round 4), and in 3 seeds failing pairs reappeared after round 6 (1 pair in rounds 7 and 8 of seed 1, rounds 8 and 9 of seed 2, round 7 of seed 3), each of which the attack found in the same round.

\paragraph{Statistics.} Held-out comparisons use the exact two-sided McNemar test on the shots where exactly one of the two networks fails. Within each arm we correct the $4\times$(number of seeds) tests with Holm's method. Raw and corrected counts of tests with $p<0.05$: certified (short) 4 and 0; attack-only (short) 5 and 0; certified $\geq$8 rounds 0 and 0; attack-only $\geq$8 rounds 0 and 0; plain 5 and 1 (all five are improvements); $d=7$ certified 3 and 0 (all improvements). Certified seeds per arm are compared with Fisher's exact test: certified against attack-only (short) 5 of 5 against 3 of 5, $p=0.44$; certified ($\geq$8 rounds) against attack-only ($\geq$8 rounds) 5 of 5 each, $p=1$; certified against plain 5 of 5 against 0 of 4, $p=0.008$.

\paragraph{Triple failures on the shared samples.} All $d=7$ networks were run on the same $3\times10^7$ sampled triples, so their failing triples can be compared set by set (exact McNemar test on the discordant triples). Released 21, pair-certified 16, 23, 19, triple-stage 10 and 11 failures. Pair-certified against released: 2 against 7, 13 against 11 and 4 against 6 discordant triples ($p=0.18$, $0.84$, $0.75$). Triple stage against its starting network: 8 against 14 (seed 0, $p=0.29$) and 9 against 21 (seed 1, $p=0.043$; $0.086$ after Holm over the two seeds). Over all strata, the paired ratio difference triple stage minus its pair-certified start is $-0.078$ $[-0.288, +0.125]$, $-0.033$ $[-0.177, +0.106]$, $+0.012$ $[-0.070, +0.089]$ (seed 0) and $-0.209$ $[-0.445, +0.020]$, $-0.120$ $[-0.279, +0.036]$, $-0.032$ $[-0.122, +0.057]$ (seed 1) at $p=1.5$, 2, $3\times10^{-4}$: every interval includes 0. The triple stage gains at $w=3$ and loses at $w=4$ to 7 (for example 228 and 226 five-fault failures against 189 and 182), so with the guard, which removes the triple term, it is worse than its start (0.52 and 0.50 against 0.47 and 0.46 times MWPM at $2\times10^{-4}$).

\paragraph{The guarded pipeline at $d=7$.}\label{app:pipeline} The stratified runs of the trained networks (\texttt{44}) did not run the guard: their ``GNN+guard'' fields equal the plain network (the result files say so). To evaluate the pipeline we regenerated the same $7.3\times10^7$ fault sets and stored, for every set, whether the $t=3$ meet-in-the-middle guard answers it and whether that answer is wrong, whether MWPM (built at each $p$) fails, and whether each network fails. Network, guard and MWPM are therefore compared on identical sets, and the ratio intervals come from the same paired bootstrap as \cref{app:crossci}, applied to the joint outcome pattern of all decoders. The guard answered all $3\times10^7$ sampled triples and was never wrong on them (as \cref{prop:guard3} requires); it answered 1{,}268{,}217 of the $3\times10^7$ four-fault sets and was wrong on 16 of them, which the theorem allows. With the guard, the networks fail on 0 sampled triples and on 188, 185 and 188 four-fault sets (alone: 189, 185, 189; MWPM: 378 at $p_0$). \emph{CPU and GPU.} For these flags we ran the networks on the CPU, while the earlier stratified runs used CUDA. On the regenerated sets the per-stratum failure counts of the network differ by up to 5.0\% (for example 172 against 181 at $w=8$, seed 1), in both directions, because shots with a logit close to 0 flip between devices; the triple and four-fault strata, which come from stored lists, agree exactly. The network-alone ratios from the CPU flags are 0.81, 0.69, 0.58 (seed 0), 0.94, 0.78, 0.62 (seed 1) and 0.87, 0.74, 0.60 (seed 2), equal to two decimals to the earlier CUDA values. Every row of \cref{tab:payoff}, its intervals, the fractions of draws below 1 and the paired differences come from these flags and one paired bootstrap (4{,}000 draws, fixed seed; the released network's flags were computed on the GPU), so they share one source; the released row's intervals can differ from \cref{app:crossci} in the last digit. \emph{Where the guard gain comes from.} Split by stratum at $2\times10^{-4}$, the paired difference pair-certified + guard minus released + guard ($-0.028$, $-0.040$, $-0.026$ for seeds 0 to 2) is $-0.025$, $-0.030$, $-0.025$ from four-fault sets, $-0.005$, $-0.009$, $-0.002$ from five-fault sets and $+0.002$, $-0.0005$, $+0.002$ from six-fault sets; higher strata add less than $0.001$.

\paragraph{Certified training of NVIDIA's pre-decoders.}\label{app:nvtrain} The pipeline is NVIDIA's $d=5$ pre-decoder (Fast or Accurate, released weights) followed by PyMatching on the residual, on their own circuit and 25-parameter noise model. We set the matching weights from $p=10^{-3}$; with these weights PyMatching alone decodes every single fault and pair, so ``apply no correction'' is a correct target for the network on any failing set. Replay uses NVIDIA's own training generator (their homological-equivalence labels, noise at $p=3\times10^{-3}$), with only its cuQuantum sampler replaced by an exact Bernoulli sampler over the same fault columns. Each step uses 256 replay samples and 64 hard sets (weight 1), Adam at learning rate $10^{-4}$, 1{,}000 steps per round, at most 10 rounds. We train and certify in fp32 (the released weights are fp16) and re-certify the final network in fp16. A plain control (no hard set) of Fast ran for the same 2 rounds as seed 0. Held-out shots: Stim seed 777 on NVIDIA's circuit, paired with the released network in fp32; Holm correction over all 16 tests. \Cref{tab:nvtrain} gives the result. Negative results: Fast seed 2 did not certify in 10 rounds (the failing-pair count went 452, 47, 2, 12, 7, 5, 2, 4, 3, 1, 10), so the loop does not always converge with this recipe; and the certified networks pay 2.0 to 5.5\% more held-out failures at $p=2$ to $4\times10^{-3}$ (Fast seeds 0 and 1: 2.5 to 5.5\%; Accurate 2.0 to 4.4\%; the uncertified Fast seed 2: 0.3 to 3.2\%), more than the GNN.

\begin{table}[ht]
  \centering
  \caption{Certified and plain fine-tuning of NVIDIA's $d=5$ pre-decoders with PyMatching (matching weights from $p=10^{-3}$). Failing pairs: fp32 certificate before training and after the last round; fp16: failing pairs of the final network re-certified in fp16. No network failed on a single fault. $^{*}$: McNemar test significant after Holm correction ($p<0.05$). Held-out shots: $2\times10^6$ at $p=10^{-3}$, $10^6$ otherwise.}
  \label{tab:nvtrain}
  \footnotesize
  \resizebox{\textwidth}{!}{\begin{tabular}{llccccccc}
\toprule
& & & & & \multicolumn{4}{c}{Held-out failures (released $\to$ trained)} \\
\cmidrule(lr){6-9}
Model & Training & Rounds & Failing pairs & fp16 & $10^{-3}$ & $2\times10^{-3}$ & $3\times10^{-3}$ & $4\times10^{-3}$ \\
\midrule
Accurate & certified (seed 0) & 8 & 280 $\to$ 0 & 0 & 259 $\to$ 266 & 1{,}008 $\to$ 1{,}052 & 3{,}420 $\to$ 3{,}503 & 7{,}809 $\to$ 7{,}962$^{*}$ \\
Fast & certified (seed 0) & 2 & 452 $\to$ 0 & 0 & 346 $\to$ 335 & 1{,}210 $\to$ 1{,}276 & 4{,}011 $\to$ 4{,}175$^{*}$ & 9{,}032 $\to$ 9{,}296$^{*}$ \\
Fast & certified (seed 1) & 2 & 452 $\to$ 0 & 0 & 346 $\to$ 336 & 1{,}210 $\to$ 1{,}262 & 4{,}011 $\to$ 4{,}148$^{*}$ & 9{,}032 $\to$ 9{,}259$^{*}$ \\
Fast & certified (seed 2) & 10 & 452 $\to$ 10 & 10 & 346 $\to$ 321 & 1{,}210 $\to$ 1{,}213 & 4{,}011 $\to$ 4{,}138$^{*}$ & 9{,}032 $\to$ 9{,}153 \\
Fast & plain (seed 0) & 2 & 452 $\to$ 364 & 365 & 346 $\to$ 341 & 1{,}210 $\to$ 1{,}191 & 4{,}011 $\to$ 3{,}952 & 9{,}032 $\to$ 8{,}907$^{*}$ \\
\bottomrule
\end{tabular}
}
\end{table}

\section{Fault Model and Circuit Details}
\label{app:circuits}

\paragraph{Uniform model.} The Stim circuit \texttt{surface\_code:rotated\_memory\_z} at distance $d$ has $d^2$ data qubits and $d^2-1$ measurement qubits, plus Stim's bookkeeping, for 26, 64 and 118 qubit indices at $d=3,5,7$. It runs $d$ rounds of stabilizer measurements with the standard CNOT order, then measures all data qubits in the Z basis. Detectors compare each Z-type stabilizer with its previous value (and with the final data measurement), and X-type stabilizers from the second round on. The noise options are listed in \cref{sec:setup-codes}. Fault probabilities $p_j$ are multiples of $p/15$ to first order (from $p/15$ for a single two-qubit Pauli term to larger values where several terms merge into one mechanism), so the normalised weights $q_j$ do not depend on $p$ at low $p$.

\paragraph{Fault mechanisms.} We call \texttt{detector\_error\_model(decompose\_errors=False)} and flatten it. Each \texttt{error} instruction becomes one column of $H$ and $L$. At $d=5$, of the 1{,}677 faults, 1{,}101 flip three or more detectors, 218 are space-time, 190 space-like, 96 time-like and 72 boundary faults; at $d=7$, of 6{,}023 faults, 3{,}930, 690, 779, 432 and 192 respectively. 139 faults at $d=5$ and 340 at $d=7$ flip the logical observable on their own.

\paragraph{Fault types.} Using the detector coordinates $(x,y,\tau)$, a fault is: \emph{boundary} if it flips one detector; \emph{time-like} if it flips two detectors with equal $(x,y)$; \emph{space-like} if it flips two detectors with equal $\tau$; \emph{space-time} if it flips two detectors that differ in both; \emph{multi} if it flips three or more. NVIDIA's circuit has no detector coordinates, so there we use only the number of detectors: at $d=5$, 96 faults flip one detector, 540 flip two and 1{,}051 flip three or more; at $d=7$, 200, 1{,}765 and 3{,}736.

\paragraph{Circuit distance: upper bound.} Stim's \citep{gidney2021stim} \texttt{shortest\_graphlike\_error} and \texttt{search\_for\_undetectable\_logical\_errors} (with detection-event sets bounded by 4 and no limit on edge degree) both return a logical error of exactly $d$ faults at $d=3,5,7$ on the uniform model (\texttt{21\_circuit\_distance.py}). Stim calls the second search heuristic, so it gives only an upper bound.

\paragraph{Circuit distance: exact lower bound.} We prove that no undetectable logical error has at most $w_{\max}$ faults ($w_{\max}\le6$) with an exact meet-in-the-middle search (\texttt{24\_exact\_distance.py}). (i) Build the table $\mathcal{T}_2$ of all syndromes of at most 2 faults. Two entries with the same syndrome and different logical flips would form a logical error of at most 4 faults; if there is none, each key of $\mathcal{T}_2$ has a unique flip. (ii) Any logical error $E$ ($HE=0$, $LE=1$) contains a fault $e_0$ with $\ell_{e_0}=1$. Start from each such $e_0$. While the accumulated syndrome $s$ is nonzero, the remaining faults of $E$ have syndrome $s$, so one of them flips the first fired detector of $s$; branch over all faults that flip it. After $w_{\max}-3$ chosen faults, counting $e_0$ as the first of them, the rest $R$ of $E$ has at most 3 faults and syndrome $s$. Either $s\in\mathcal{T}_2$, or $R$ contains a fault $a$ that flips the first fired detector of $s$ and $s\oplus h_a\in\mathcal{T}_2$, exactly as in \cref{prop:guard3}. Because the flips in $\mathcal{T}_2$ are unique, this decides whether some $R$ completes a logical error. To see that the search cannot miss one: both lookups are made and every flip they return is kept, so the flip of $R$ itself is always among them; if $|R|\le2$ it is $\mathcal{T}_2[s]$, and if $|R|=3$ it is $\mathcal{T}_2[s\oplus h_a]\oplus\ell_a$ for the fault $a\in R$ that flips the first fired detector, since $R\setminus\{a\}$ has at most 2 faults and its flip is unique by (i). Conversely, every hit is a real logical error of at most $w_{\max}$ faults. A hit gives a nonempty logical error of at most $w_{\max}$ faults; no hit over all branches proves that none exists. Results: no collision in $\mathcal{T}_2$ at $d=5$ or $d=7$ on either model; no logical error of at most 6 faults at $d=7$ on the uniform model (1.06 million search nodes, 78 seconds) or on NVIDIA's model; no logical error of at most 4 faults at $d=5$ on either model; and on both $d=5$ models the search finds one of 5 faults, as it must. At $d=3$ a direct check of all single faults and pairs finds no logical error (\texttt{29\_distance\_d3.py}). So the circuit distance is exactly $d$ on the uniform model at $d=3,5,7$ and on NVIDIA's model at $d=5$, and at least 7 on NVIDIA's model at $d=7$.

\paragraph{NVIDIA model.} \texttt{MemoryCircuit(distance=d, n\_rounds=d, basis="Z", code\_rotation="XV", add\_boundary\_detectors=True)} with \texttt{NoiseModel.from\_single\_p(p)}; idle, single-qubit and two-qubit error rates are set to the model's maximum probability, and SPAM to $2/3$ of it, as in NVIDIA's data pipeline. The DEM is built with \texttt{approximate\_disjoint\_errors=True}. It has 1{,}687 faults and 120 detectors at $d=5$, 5{,}701 faults and 336 detectors at $d=7$.

\section{Decoder Wrappers and Validation}
\label{app:decoders}

\subsection{Lange et al.'s GNN}
\label{app:lange}

We copy the model class \texttt{GNN\_7} and the syndrome-to-graph code from Lange et al.'s repository (commit \texttt{15d8443bedf7862ef72ec1b5239ecd01163eb8d6}, files \texttt{src/gnn\_models.py} and \texttt{src/decoder.py}). Each fired detector becomes a node with five features: a one-hot X/Z type and its three coordinates. Their code, built on PyTorch \citep{paszke2019pytorch} and PyTorch Geometric \citep{fey2019fast}, finds each node's $k=10$ nearest neighbours with the compiled \texttt{torch-cluster} routine, which has no build for our PyTorch version. We replace it with an exact brute-force search under the same definition: the $k$ nearest other nodes in the same graph, with edges pointing from neighbour to centre. Because the graph layers sum over neighbours, neighbour order does not matter; only ties at equal distance could change which neighbours are chosen. Edge weights are inverse squared distances (\texttt{power}=2), as in their code. Empty syndromes map to ``no flip''; their code never feeds empty syndromes to the network and counts them as correct, which is the same. We use the $d$-round models \texttt{d3\_d\_t\_3}, \texttt{d5\_d\_t\_5} and \texttt{d7\_d\_t\_7} from \texttt{models/circuit\_level\_noise}. All three were trained for $p$ from $10^{-3}$ to $5\times10^{-3}$, according to the settings stored in the checkpoints. \Cref{tab:val-lange} gives the validation.

\subsection{NVIDIA's pre-decoders}
\label{app:nvidia}

We import the network, the detector maps (\texttt{\_build\_stab\_maps}) and the evaluation module \texttt{PreDecoderMemoryEvalModule} from NVIDIA's repository (commit \texttt{8eaf5797cf578e770af631ca422f79dc2d71a6ca}) without changes, and load the released weights \texttt{ising\_decoder\_surface\_code\_1\_fast\_r9\_v1.0.77\_fp16} and \texttt{ising\_decoder\_surface\_code\_1\_accurate\_r13\_v1.0.86\_fp16} in fp16 on the GPU. The evaluation module uses threshold 0 for data and syndrome corrections. The final answer is the pre-decoder's logical flip XOR PyMatching's answer on the residual detectors. PyMatching is built from the decomposed DEM of the same circuit. We left out two speed options (\texttt{torch.compile} and a memory layout setting), which do not change outputs. If the GPU runs out of memory, the wrapper falls back to the CPU in fp32; this did not happen during the certificate runs. \Cref{tab:val-nvidia} gives the validation.

\subsection{Our own GNN}
\label{app:ours}

As a check of the tools on a network we control, we trained a smaller GNN of our own (4 message-passing layers, 64 hidden units) for 20{,}000 steps of 1{,}024 samples on the uniform model. At $d=3$ it matches MWPM ($0.01108$ against $0.01129$ at $p=4\times10^{-3}$) and fails on no single fault, so $\deff=2=t+1$. At $d=5$ it is much weaker than MWPM ($0.04487$ against $0.00753$) and fails on 28{,}338 of 1{,}405{,}326 pairs, so $\deff=2$; with the guard it fails on none. A short run at $d=3$ (3{,}000 steps) failed on 3 of 219 single faults, so $\deff=1$, and the guard brought it back to $\deff=2$. So undertrained networks lose distance easily and well-trained ones lose it rarely, which is why an exact check is needed.

\subsection{Validation of the wrappers}
\label{app:validation}

A certificate is only as good as the decoder wrapper. We therefore checked each wrapper against the accuracy reported by its authors before running any certificate.

\begin{table}[t]
  \centering
  \caption{Validation of our wrapper of Lange et al.'s GNN against MWPM on the uniform model, $10^5$ shots per point, with 95\% Wilson intervals. The GNN's point estimate is below MWPM's at every $p$, as in the original paper; at $d=5$, $p=10^{-3}$ the intervals overlap.}
  \label{tab:val-lange}
  \small
  \begin{tabular}{rrll}
    \toprule
    $d$ & $p$ & Lange GNN & MWPM \\
    \midrule
    3 & $3\times10^{-3}$ & $4.95\times10^{-3}$ [4.53, 5.40] & $6.40\times10^{-3}$ [5.92, 6.91] \\
    \midrule
    5 & $1\times10^{-3}$ & $4.0\times10^{-5}$ [1.6, 10.3]$\times10^{-5}$ & $1.20\times10^{-4}$ [0.69, 2.10]$\times10^{-4}$ \\
    5 & $2\times10^{-3}$ & $6.1\times10^{-4}$ [4.8, 7.8]$\times10^{-4}$ & $1.13\times10^{-3}$ [0.94, 1.36] \\
    5 & $3\times10^{-3}$ & $1.97\times10^{-3}$ [1.71, 2.26] & $3.71\times10^{-3}$ [3.35, 4.11] \\
    5 & $4\times10^{-3}$ & $4.42\times10^{-3}$ [4.03, 4.85] & $7.09\times10^{-3}$ [6.59, 7.63] \\
    5 & $5\times10^{-3}$ & $9.08\times10^{-3}$ [8.51, 9.69] & $1.406\times10^{-2}$ [1.33, 1.48]$\times10^{-2}$ \\
    \bottomrule
  \end{tabular}
\end{table}

\paragraph{Lange et al.} \Cref{tab:val-lange} shows that our copy of the GNN has a lower point estimate than MWPM at $d=3$ and at every $p$ from $10^{-3}$ to $5\times10^{-3}$ at $d=5$; at $p=10^{-3}$ the intervals overlap, so that one point is not a significant difference. The ratio GNN/MWPM is 0.33 to 0.65 at $d=5$ and 0.77 at $d=3$, consistent with the finding of \citet{lange2025gnn} that the GNN beats MWPM. At $d=7$, on $2\times10^6$ shots at $p=10^{-3}$, the GNN reaches $8.5\times10^{-6}$ [5.3, 13.6]$\times10^{-6}$ against $2.2\times10^{-5}$ [1.6, 3.0]$\times10^{-5}$ for MWPM (\cref{tab:guard-lange}). Brackets give the 95\% Wilson interval in units of the stated power where shown, otherwise in units of $10^{-3}$.

\begin{table}[t]
  \centering
  \caption{Validation of our wrapper of NVIDIA's pre-decoders on their own circuit and noise model at $p=3\times10^{-3}$, $10^5$ shots per point, with 95\% Wilson intervals (units of $10^{-3}$).}
  \label{tab:val-nvidia}
  \small
  \begin{tabular}{rlll}
    \toprule
    $d$ & PyMatching & Fast + PyMatching & Accurate + PyMatching \\
    \midrule
    5 & 5.12 [4.70, 5.58] & 4.06 [3.68, 4.47] & 3.28 [2.94, 3.65] \\
    7 & 2.69 [2.39, 3.03] & 2.33 [2.05, 2.65] & 1.36 [1.15, 1.61] \\
    \bottomrule
  \end{tabular}
\end{table}

\paragraph{NVIDIA.} \Cref{tab:val-nvidia} shows the same ordering as reported by \citet{chamberland2026predecoder}: Accurate beats Fast, and both beat PyMatching alone, at both distances. The gain of Accurate over PyMatching grows from $1.6\times$ at $d=5$ to $2.0\times$ at $d=7$.

\paragraph{The certifier.} On the uniform model PyMatching fails on no single fault at $d=3$ and $d=5$ and on no pair at $d=5$ (\texttt{logs/certify\_mwpm.log}). At $d=3$ it fails on 3{,}483 of 23{,}871 pairs, which \cref{prop:upper} allows since $t=1$.

\section{Full Certificates and Failing Pairs}
\label{app:pairs}

\Cref{tab:pairs-full} lists all 35 failing pairs of Lange's GNN, generated from the certified lists by \texttt{22\_table\_failing\_pairs.py}. Fault indices refer to the order of mechanisms in Stim's flattened DEM at the given $d$. Types: M multi (three or more detectors), ST space-time. ``Rounds'': time coordinates of the fired detectors. $y$: true flip; $\hat y$: GNN output; $z$: GNN logit.

\begin{table}[ht]
  \centering
  \caption{All 35 certified failing pairs of Lange's GNN.}
  \label{tab:pairs-full}
  \small
  \setlength{\tabcolsep}{4pt}
  \begin{tabular}{rrlllcrlccr}
    \toprule
    $d$ & \# & faults & types & detectors & share & $|s|$ & rounds & $y$ & $\hat y$ & $z$ \\
    \midrule
    5 & 1 & (66, 82) & M, M & 3, 3 & yes & 4 & 0,1 & 0 & 1 & $+0.33$ \\
    5 & 2 & (66, 311) & M, M & 3, 4 & yes & 5 & 0,1 & 0 & 1 & $+1.26$ \\
    5 & 3 & (66, 330) & M, ST & 3, 2 & yes & 3 & 0,1,2 & 0 & 1 & $+1.51$ \\
    5 & 4 & (74, 311) & ST, M & 2, 4 & yes & 4 & 0,1 & 0 & 1 & $+0.81$ \\
    5 & 5 & (74, 330) & ST, ST & 2, 2 & yes & 2 & 0,2 & 0 & 1 & $+0.86$ \\
    5 & 6 & (74, 342) & ST, M & 2, 4 & no & 6 & 0,1 & 0 & 1 & $+0.28$ \\
    5 & 7 & (107, 432) & M, M & 3, 4 & yes & 5 & 0,1 & 0 & 1 & $+0.44$ \\
    5 & 8 & (107, 449) & M, ST & 3, 2 & yes & 3 & 0,1,2 & 0 & 1 & $+0.33$ \\
    5 & 9 & (113, 432) & ST, M & 2, 4 & yes & 4 & 0,1 & 0 & 1 & $+0.51$ \\
    5 & 10 & (113, 449) & ST, ST & 2, 2 & yes & 2 & 0,2 & 0 & 1 & $+0.17$ \\
    5 & 11 & (159, 311) & M, M & 4, 4 & yes & 6 & 1 & 0 & 1 & $+0.21$ \\
    5 & 12 & (241, 763) & ST, M & 2, 4 & no & 6 & 1,2 & 0 & 1 & $+0.22$ \\
    5 & 13 & (253, 432) & M, M & 4, 4 & yes & 6 & 1 & 0 & 1 & $+0.14$ \\
    5 & 14 & (594, 734) & M, M & 4, 4 & yes & 6 & 2 & 0 & 1 & $+0.29$ \\
    5 & 15 & (667, 1161) & ST, ST & 2, 2 & yes & 2 & 2,4 & 0 & 1 & $+0.03$ \\
    5 & 16 & (679, 846) & M, M & 4, 4 & yes & 6 & 2 & 0 & 1 & $+0.72$ \\
    5 & 17 & (1002, 1142) & M, M & 4, 4 & yes & 6 & 3 & 0 & 1 & $+0.24$ \\
    5 & 18 & (1075, 1512) & ST, M & 2, 3 & yes & 3 & 3,4,5 & 0 & 1 & $+0.48$ \\
    5 & 19 & (1075, 1515) & ST, ST & 2, 2 & yes & 2 & 3,5 & 0 & 1 & $+0.59$ \\
    5 & 20 & (1087, 1254) & M, M & 4, 4 & yes & 6 & 3 & 0 & 1 & $+1.42$ \\
    5 & 21 & (1409, 1506) & M, M & 4, 4 & yes & 6 & 4 & 0 & 1 & $+0.37$ \\
    5 & 22 & (1417, 1512) & M, M & 3, 3 & no & 6 & 4,5 & 1 & 0 & $-0.06$ \\
    5 & 23 & (1417, 1515) & M, ST & 3, 2 & no & 5 & 4,5 & 1 & 0 & $-0.03$ \\
    5 & 24 & (1446, 1542) & M, M & 3, 3 & no & 6 & 4,5 & 1 & 0 & $-0.30$ \\
    5 & 25 & (1446, 1545) & M, ST & 3, 2 & no & 5 & 4,5 & 1 & 0 & $-0.45$ \\
    5 & 26 & (1472, 1580) & M, M & 4, 4 & yes & 6 & 4 & 0 & 1 & $+0.50$ \\
    5 & 27 & (1472, 1586) & M, M & 4, 3 & yes & 5 & 4,5 & 0 & 1 & $+0.43$ \\
    \midrule
    7 & 1 & (38, 839) & M, M & 3, 4 & no & 7 & 0,1,2 & 0 & 1 & $+5.91$ \\
    7 & 2 & (39, 839) & M, M & 4, 4 & no & 8 & 0,1,2 & 0 & 1 & $+1.98$ \\
    7 & 3 & (92, 1530) & M, M & 4, 4 & no & 8 & 0,1,2,3 & 0 & 1 & $+2.52$ \\
    7 & 4 & (897, 1038) & M, ST & 4, 2 & no & 6 & 1,2 & 0 & 1 & $+1.28$ \\
    7 & 5 & (2728, 5508) & M, ST & 4, 2 & no & 6 & 3,4,6,7 & 0 & 1 & $+0.43$ \\
    7 & 6 & (3469, 4354) & M, M & 4, 4 & no & 8 & 4,5 & 0 & 1 & $+0.60$ \\
    7 & 7 & (3469, 4570) & M, M & 4, 4 & no & 8 & 4,5 & 0 & 1 & $+0.60$ \\
    7 & 8 & (3470, 3664) & M, M & 4, 4 & no & 8 & 4,5 & 0 & 1 & $+0.60$ \\
    \bottomrule
  \end{tabular}
\end{table}

\paragraph{Failing triples at $d=7$.} The first 594 failing triples found by annealing (seeds 100 to 104; \cref{tab:anatomy} uses these) are in \texttt{results/triples\_lange\_d7.json}. Their syndromes have 2 to 12 fired detectors (median 8). The most common type mixes are M+M+M (217), M+M+ST (154) and M+M+SL (78), where SL is a space-like fault; 166 triples include a boundary, time-like or space-like fault, unlike the pairs. In 430 the true answer is ``no flip''. They involve 923 distinct faults, and one fault appears in 19 of them.

\paragraph{NVIDIA failing pairs.} The full lists for PyMatching (588), Fast (450) and Accurate (281) at $d=5$ and Fast (1) at $d=7$ are in \texttt{results/nvidia\_d5\_pairs.json} and \texttt{nvidia\_d7\_pairs.json}. \Cref{tab:nvidia-anatomy} breaks them down.

\begin{table}[ht]
  \centering
  \caption{Breakdown of the failing pairs on NVIDIA's noise model. ``1-det'' faults flip one detector, ``2-det'' two, ``multi'' three or more.}
  \label{tab:nvidia-anatomy}
  \small
  \begin{tabular}{lrrrr}
    \toprule
    & PyM. $d=5$ & Fast $d=5$ & Acc. $d=5$ & Fast $d=7$ \\
    \midrule
    Failing pairs & 588 & 450 & 281 & 1 \\
    True ``no flip'' & 588 & 402 & 237 & 0 \\
    Faults share a detector & 260 & 262 & 129 & 0 \\
    Distinct faults & 118 & 300 & 192 & 2 \\
    Most pairs sharing one fault & 22 & 17 & 12 & 1 \\
    multi+multi / multi+2-det / 2-det+2-det & 395 / 174 / 19 & 176 / 215 / 59 & 137 / 125 / 19 & 1 / 0 / 0 \\
    Pairs with a 1-det fault & 0 & 0 & 0 & 0 \\
    Syndrome weight (min--max) & 2--8 & 2--8 & 2--8 & 6 \\
    \bottomrule
  \end{tabular}
\end{table}

\section{Full Error Rate Tables and Statistics}
\label{app:ler}

\Cref{tab:ler-full} gives every value behind \cref{fig:ler}. \Cref{tab:fw} gives the conditional failure rates $\phi_w$ that enter \cref{eq:spectrum}.

\begin{table}[ht]
  \centering
  \caption{Conditional failure rates $\phi_w$ (probability of failure given exactly $w$ faults). Zeros for $w\le2$ come from certificates; the guarded GNN's zeros come from \cref{thm:guard,prop:guard3}. MWPM's 0 at $d=7$, $w=3$ is \emph{sampled} (0 failures in $3\times10^7$ triples; 95\% upper end $1.3\times10^{-7}$), not exact. $\phi_2$ of the GNN is exact (\cref{eq:f2}); other values are sampled from $M$ sets per size. At $d=7$, $w=3$ to 10 come from the direct stratified samples (exact conditional law) and $w\ge11$ from the first-order sampler; the guarded GNN has the same number of failures as the GNN at every $w\ge4$.}
  \label{tab:fw}
  \small
  \begin{tabular}{rrrlll}
    \toprule
    $d$ & $w$ & $M$ & MWPM & GNN & GNN + guard \\
    \midrule
    5 & 1 & exact & 0 & 0 & 0 \\
    5 & 2 & exact & 0 & $7.12\times10^{-7}$ & 0 \\
    5 & 3 & $10^5$ & $1.22\times10^{-3}$ & $5.5\times10^{-4}$ & $5.5\times10^{-4}$ \\
    5 & 4 & $10^5$ & $5.17\times10^{-3}$ & $2.61\times10^{-3}$ & $2.61\times10^{-3}$ \\
    5 & 5 & $10^5$ & $1.197\times10^{-2}$ & $6.82\times10^{-3}$ & $6.82\times10^{-3}$ \\
    5 & 6 & $10^5$ & $2.269\times10^{-2}$ & $1.394\times10^{-2}$ & $1.394\times10^{-2}$ \\
    5 & 7--12 & $10^5$ & 0.038 to 0.166 & 0.025 to 0.151 & as GNN \\
    \midrule
    7 & 1, 2 & exact & 0 & 0, $1.79\times10^{-7}$ & 0 \\
    7 & 3 & $3\times10^7$ & 0 (sampled) & $7.0\times10^{-7}$ ($\ge1.6\times10^{-9}$ exact) & 0 \\
    7 & 4 & $3\times10^7$ & $1.26\times10^{-5}$ & $6.77\times10^{-6}$ & $6.77\times10^{-6}$ \\
    7 & 5 & $8\times10^6$ & $5.66\times10^{-5}$ & $2.46\times10^{-5}$ & $2.46\times10^{-5}$ \\
    7 & 6 & $3\times10^6$ & $1.91\times10^{-4}$ & $7.77\times10^{-5}$ & $7.77\times10^{-5}$ \\
    7 & 7 & $10^6$ & $4.25\times10^{-4}$ & $1.86\times10^{-4}$ & $1.86\times10^{-4}$ \\
    7 & 8 & $4\times10^5$ & $8.68\times10^{-4}$ & $4.55\times10^{-4}$ & $4.55\times10^{-4}$ \\
    7 & 9 & $2\times10^5$ & $1.605\times10^{-3}$ & $8.5\times10^{-4}$ & $8.5\times10^{-4}$ \\
    7 & 10 & $2\times10^5$ & $2.32\times10^{-3}$ & $1.32\times10^{-3}$ & $1.32\times10^{-3}$ \\
    7 & 11--20 & $10^5$ & $3.8\times10^{-3}$ to $4.9\times10^{-2}$ & $2.06\times10^{-3}$ to $4.4\times10^{-2}$ & as GNN \\
    \bottomrule
  \end{tabular}
\end{table}

\begin{table}[ht]
  \centering
  \caption{Logical error rate from \cref{eq:spectrum}, summed up to $w=20$ at $d=7$ and $w=12$ at $d=5$, with approximate 95\% bands in brackets (values behind \cref{fig:ler}). The upper ends include the remaining mass $P(W>w_{\max})$ as certain failure. At $d=7$, $\phi_3,\dots,\phi_{10}$ come from the direct stratified samples (\cref{sec:res-direct}); the lower end of the GNN band uses only the exact part of the 1,132 known failing triples for $\phi_3$. MWPM's $\phi_3$ at $d=7$ is sampled (0 failures in $3\times10^7$ triples), so its upper end includes the Wilson upper end of that stratum; the guarded GNN's $\phi_1,\phi_2,\phi_3$ are exact zeros (\cref{prop:guard3}). Point values agree with those of \cref{tab:direct}; bands differ slightly because \cref{tab:direct} uses the Wilson lower end for the GNN's $\phi_3$ instead of the known-triple bound and adds $P(W>10)$ as failure instead of the $w=11$ to 20 terms (so upper ends can differ in the third digit). ``Pairs'' is the exact part from the certified failing pairs of the plain GNN. All $\phi_w$ with $w\ge3$ are sampled point estimates, not bounds.}
  \label{tab:ler-full}
  \small
  \resizebox{\textwidth}{!}{\begin{tabular}{rrllll}
    \toprule
    $d$ & $p$ & MWPM & GNN & GNN + guard & pairs \\
    \midrule
    5 & $10^{-5}$ & $1.29\times10^{-10}$ [$1.08\times10^{-10}$, $1.54\times10^{-10}$] & $8.42\times10^{-11}$ [$7.08\times10^{-11}$, $1.02\times10^{-10}$] & $5.81\times10^{-11}$ [$4.47\times10^{-11}$, $7.55\times10^{-11}$] & $2.61\times10^{-11}$ \\
    5 & $3\times10^{-5}$ & $3.48\times10^{-9}$ [$2.92\times10^{-9}$, $4.15\times10^{-9}$] & $1.81\times10^{-9}$ [$1.45\times10^{-9}$, $2.27\times10^{-9}$] & $1.57\times10^{-9}$ [$1.22\times10^{-9}$, $2.04\times10^{-9}$] & $2.31\times10^{-10}$ \\
    5 & $10^{-4}$ & $1.29\times10^{-7}$ [$1.09\times10^{-7}$, $1.53\times10^{-7}$] & $6.13\times10^{-8}$ [$4.84\times10^{-8}$, $7.81\times10^{-8}$] & $5.89\times10^{-8}$ [$4.59\times10^{-8}$, $7.57\times10^{-8}$] & $2.41\times10^{-9}$ \\
    5 & $2\times10^{-4}$ & $1.04\times10^{-6}$ [$8.83\times10^{-7}$, $1.22\times10^{-6}$] & $4.87\times10^{-7}$ [$3.87\times10^{-7}$, $6.15\times10^{-7}$] & $4.78\times10^{-7}$ [$3.78\times10^{-7}$, $6.06\times10^{-7}$] & $8.86\times10^{-9}$ \\
    5 & $3\times10^{-4}$ & $3.51\times10^{-6}$ [$3.01\times10^{-6}$, $4.10\times10^{-6}$] & $1.65\times10^{-6}$ [$1.33\times10^{-6}$, $2.07\times10^{-6}$] & $1.63\times10^{-6}$ [$1.31\times10^{-6}$, $2.05\times10^{-6}$] & $1.83\times10^{-8}$ \\
    5 & $5\times10^{-4}$ & $1.63\times10^{-5}$ [$1.41\times10^{-5}$, $1.88\times10^{-5}$] & $7.78\times10^{-6}$ [$6.37\times10^{-6}$, $9.56\times10^{-6}$] & $7.74\times10^{-6}$ [$6.33\times10^{-6}$, $9.52\times10^{-6}$] & $4.28\times10^{-8}$ \\
    5 & $10^{-3}$ & $1.30\times10^{-4}$ [$1.16\times10^{-4}$, $1.46\times10^{-4}$] & $6.49\times10^{-5}$ [$5.53\times10^{-5}$, $7.66\times10^{-5}$] & $6.48\times10^{-5}$ [$5.52\times10^{-5}$, $7.65\times10^{-5}$] & $1.11\times10^{-7}$ \\
    5 & $2\times10^{-3}$ & $1.01\times10^{-3}$ [$9.32\times10^{-4}$, $1.10\times10^{-3}$] & $5.50\times10^{-4}$ [$4.94\times10^{-4}$, $6.15\times10^{-4}$] & $5.49\times10^{-4}$ [$4.93\times10^{-4}$, $6.15\times10^{-4}$] & $1.89\times10^{-7}$ \\
    \midrule
    7 & $10^{-5}$ & $1.83\times10^{-13}$ [$1.65\times10^{-13}$, $5.01\times10^{-13}$] & $5.35\times10^{-11}$ [$5.18\times10^{-11}$, $5.43\times10^{-11}$] & $9.77\times10^{-14}$ [$8.51\times10^{-14}$, $1.12\times10^{-13}$] & $5.17\times10^{-11}$ \\
    7 & $3\times10^{-5}$ & $1.47\times10^{-11}$ [$1.33\times10^{-11}$, $2.40\times10^{-11}$] & $4.93\times10^{-10}$ [$4.50\times10^{-10}$, $5.17\times10^{-10}$] & $7.81\times10^{-12}$ [$6.81\times10^{-12}$, $8.96\times10^{-12}$] & $4.43\times10^{-10}$ \\
    7 & $10^{-4}$ & $1.79\times10^{-9}$ [$1.63\times10^{-9}$, $2.22\times10^{-9}$] & $6.40\times10^{-9}$ [$4.97\times10^{-9}$, $7.23\times10^{-9}$] & $9.26\times10^{-10}$ [$8.07\times10^{-10}$, $1.06\times10^{-9}$] & $4.16\times10^{-9}$ \\
    7 & $2\times10^{-4}$ & $2.84\times10^{-8}$ [$2.58\times10^{-8}$, $3.28\times10^{-8}$] & $3.54\times10^{-8}$ [$2.54\times10^{-8}$, $4.19\times10^{-8}$] & $1.41\times10^{-8}$ [$1.23\times10^{-8}$, $1.62\times10^{-8}$] & $1.30\times10^{-8}$ \\
    7 & $3\times10^{-4}$ & $1.43\times10^{-7}$ [$1.30\times10^{-7}$, $1.61\times10^{-7}$] & $1.14\times10^{-7}$ [$8.32\times10^{-8}$, $1.36\times10^{-7}$] & $6.90\times10^{-8}$ [$6.01\times10^{-8}$, $7.91\times10^{-8}$] & $2.30\times10^{-8}$ \\
    7 & $5\times10^{-4}$ & $1.10\times10^{-6}$ [$1.00\times10^{-6}$, $1.22\times10^{-6}$] & $6.11\times10^{-7}$ [$4.83\times10^{-7}$, $7.18\times10^{-7}$] & $5.09\times10^{-7}$ [$4.44\times10^{-7}$, $5.84\times10^{-7}$] & $3.93\times10^{-8}$ \\
    7 & $10^{-3}$ & $1.77\times10^{-5}$ [$1.61\times10^{-5}$, $1.95\times10^{-5}$] & $8.29\times10^{-6}$ [$7.09\times10^{-6}$, $9.59\times10^{-6}$] & $8.10\times10^{-6}$ [$7.04\times10^{-6}$, $9.31\times10^{-6}$] & $4.66\times10^{-8}$ \\
    7 & $2\times10^{-3}$ & $2.83\times10^{-4}$ [$2.56\times10^{-4}$, $3.12\times10^{-4}$] & $1.44\times10^{-4}$ [$1.25\times10^{-4}$, $1.65\times10^{-4}$] & $1.44\times10^{-4}$ [$1.25\times10^{-4}$, $1.65\times10^{-4}$] & $1.64\times10^{-8}$ \\
    \bottomrule
  \end{tabular}}
\end{table}

\paragraph{Sampled guard-cost intervals.} With 95\% Wilson intervals (\texttt{20\_wilson\_sampled.py}), the NVIDIA $d=5$ rates at $p=2\times10^{-3}$ are: PyMatching $1.678$ [1.57, 1.80] and with guard $1.674$ [1.56, 1.79]; Fast $1.284$ [1.19, 1.39] and $1.272$ [1.18, 1.37]; Accurate $1.056$ [0.970, 1.15] and $1.040$ [0.954, 1.13], all in units of $10^{-3}$. Every pair of intervals overlaps almost completely.

\paragraph{Pair term in direct-sampling units.} The script behind \cref{tab:guard-lange} also reports $\sum_{\{a,b\}\in\mathcal{E}_2}p_ap_b$, the probability that a given failing pair occurs in a shot together with any other faults. At $d=5$ this is $2.6\times10^{-7}$ at $p=10^{-3}$, against a GNN rate of $6.65\times10^{-5}$; at $d=7$ it is $5.3\times10^{-7}$ against $8.5\times10^{-6}$. By the union bound it is an upper bound on the probability that some failing pair is a subset of the shot's fault set, so it bounds what the pairs could contribute at these $p$ and confirms that they cannot be seen by direct sampling there.

\section{Attack Details}
\label{app:attack}

Both attacks act on fault sets of fixed size $w$ ($w=2$ at $d=5$, $w=3$ at $d=7$). The fault model is built at $p=4\times10^{-3}$ for the $d=5$ recall runs, at $3\times10^{-3}$ for the $d=7$ guard test, and at $10^{-3}$ for the $d=7$ triple collection; the fault model's structure does not depend on $p$.

\begin{itemize}[leftmargin=*,itemsep=2pt]
  \item \textbf{Random search:} draws $w$ distinct faults uniformly, in batches of 4{,}096 sets, until the budget is used.
  \item \textbf{Annealing:} $C=512$ parallel chains, each starting from a uniform random set. Move: replace one randomly chosen position with a uniformly random fault; moves that create a duplicate are rejected (the chain stays). Energy: the margin of \cref{eq:margin}. Acceptance: Metropolis rule as in simulated annealing \citep{kirkpatrick1983optimization}, with $\theta_k=\theta_0(1-k/K)+10^{-3}$, $\theta_0=2$, $K=\lfloor Q/C\rfloor-1$ steps, so the temperature ends at $\theta_0/K+10^{-3}$. Every chain state with negative margin is recorded.
  \item \textbf{Budgets.} At $d=5$: $Q=2\times10^4$, $10^5$ and $4\times10^5$ calls, 10 seeds each (seeds 0 to 9, independent runs per budget), with the same budgets for all four methods (random, annealing, greedy, cluster expansion; \texttt{33\_attack\_eval.py}). At $d=7$: $Q=2\times10^5$ for random search and annealing on the plain and on the guarded GNN; plus ten annealing runs of $4\times10^5$ calls (seeds 100 to 109) for the triple collection.
  \item \textbf{Against the guard.} The guarded decoder has no logit. We give the attack a logit of $+10$ when the guarded decoder says ``flip'' and $-10$ otherwise, so the margin still has the right sign.
  \item \textbf{Verification.} Every reported failure is checked again by computing its syndrome and calling the decoder once more. All 1{,}132 triples passed.
\end{itemize}

\paragraph{Cost per call.} One decoder call is one forward pass of the network on one syndrome, batched. All three methods (enumeration, random search, annealing) use the same batched forward pass, so call counts compare their costs fairly. Annealing adds only the cost of the acceptance step, which is negligible.

\section{Reproducibility}
\label{app:repro}

All code, scripts, result files and the full lists of failing fault sets are available at \url{https://github.com/ZynoTech-Intelligence/certified-qec-decoders} (MIT licence). All data are simulated with Stim; no private data are used. Every number comes from one script with a fixed seed (\cref{tab:repro}).

\begin{table}[ht]
  \centering
  \caption{Map from paper items to scripts in \texttt{code/experiments/}. Outputs are in \texttt{code/results/} and logs in \texttt{code/logs/}.}
  \label{tab:repro}
  \small
  \resizebox{\textwidth}{!}{\begin{tabular}{ll}
    \toprule
    Paper item & Script \\
    \midrule
    Certifier check on MWPM (\cref{sec:setup-validation}) & \texttt{01\_certify\_mwpm.py} \\
    Lange validation (\cref{tab:val-lange}) & \texttt{05\_validate\_lange.py} \\
    Certificates (\cref{tab:cert}) & \texttt{06\_certify\_lange.py --d 3/5/7 --w\_max 2} \\
    Guard cost, $d=5$ and $d=7$ pair guard (\cref{tab:guard-lange}) & \texttt{07\_floor\_and\_guard.py}, \texttt{08\_floor\_d7.py} \\
    Attack recall (\cref{tab:attack}, \cref{fig:attack}) & \texttt{33\_attack\_eval.py}, \texttt{33b}, \texttt{33c} (earlier: \texttt{09}) \\
    Certified vs attack-only training (\cref{tab:certtrain}, \cref{fig:certtrain}) & \texttt{40\_certified\_train.py}, \texttt{40\_run\_all.sh}, \texttt{40b}, \texttt{45\_certtrain\_summary.py}, \texttt{figv4\_*} \\
    Stratified simulation of certified $d=7$ models & \texttt{44\_stratified\_certified.py}, \texttt{31c\_crossover\_ci.py} \\
    Plain and attack-only ($\geq$8 rounds) controls (\cref{app:phase4}) & \texttt{40\_certified\_train.py --arm plain}, \texttt{50\_phase4\_chain.sh}, \texttt{51\_eval\_plain\_rounds.py} \\
    Statistics (Holm, Fisher, McNemar; guarded pipeline) & \texttt{49\_strat\_flags.py}, \texttt{53\_phase4\_stats.py}, \texttt{58\_triple\_mcnemar.py}, \texttt{59}, \texttt{60} \\
    NVIDIA certified training (\cref{tab:nvtrain}) & \texttt{52\_nvidia\_certtrain.py}, \texttt{54\_nv\_chain.sh}, \texttt{57\_nvtrain\_summary.py} \\
    Triples on certified $d=7$ models & \texttt{46\_certified\_triples\_d7.py} \\
    Noise mismatch (\cref{app:mismatch}) & \texttt{42\_guard\_mismatch.py}, \texttt{42b\_guard\_crosstalk.py} \\
    NVIDIA with $p=10^{-3}$ weights & \texttt{10\_certify\_nvidia.py --p 0.001} \\
    Attack baselines (\cref{tab:baselines}) & \texttt{43\_attack\_baselines.py}, \texttt{43b\_baselines\_analysis.py} \\
    Timing (\cref{tab:timing}) & \texttt{30\_timing.py}, \texttt{30b} \\
    Matching-triggered guard (\cref{tab:mwpm-guard}) & \texttt{32\_mwpm\_guard.py}, \texttt{32b}, \texttt{32c} \\
    $d=7$ guard, weight-3 attacks & \texttt{11\_guard3\_d7.py} \\
    Adversarial-network test of the guard & \texttt{25\_guard3\_adversarial.py} \\
    Per-shot guard comparison (\cref{tab:per-shot}) & \texttt{26\_guard\_per\_shot.py}, \texttt{26b} \\
    Determinism check & \texttt{27\_determinism.py} \\
    Exact circuit distance & \texttt{24\_exact\_distance.py}, \texttt{29\_distance\_d3.py} \\
    Full failing-pair lists & \texttt{07\_floor\_and\_guard.py}, \texttt{08\_floor\_d7.py}, \texttt{16}, \texttt{17} \\
    Failing triples at $d=7$ & \texttt{15\_collect\_triples\_d7.py} \\
    Failure spectrum (\cref{tab:fw}) & \texttt{12\_failure\_spectrum.py} \\
    Error rate curves (\cref{fig:ler}, \cref{tab:ler-full}) & \texttt{12\_failure\_spectrum.py}, \texttt{35\_ler\_curves\_v3.py} (earlier: \texttt{28}) \\
    Traced numbers, guard changes in the direct simulation & \texttt{36\_trace\_numbers.py} \\
    NVIDIA determinism; PyMatching weights test & \texttt{37\_nvidia\_determinism.py}, \texttt{38\_nvidia\_pymatching\_weights.py} \\
    Triple search on the fine-tuned network & \texttt{39\_finetuned\_triples.py} \\
    Direct simulation near the crossover (\cref{tab:direct}, \cref{fig:direct}) & \texttt{31\_stratified\_d7.py}, \texttt{31b}, \texttt{figv3\_stratified.py} \\
    Fine-tuning (\cref{tab:finetune}) & \texttt{34\_adv\_finetune.py}, \texttt{34b} \\
    NVIDIA validation (\cref{tab:val-nvidia}) & \texttt{10\_validate\_nvidia.py} \\
    NVIDIA pairs (\cref{tab:nvidia}) & \texttt{16\_nvidia\_overlap.py}, \texttt{17\_nvidia\_overlap\_d.py 7} \\
    NVIDIA guard cost (\cref{tab:nvidia-guard}) & \texttt{18\_nvidia\_guard\_cost.py} \\
    Failing-set breakdown (\cref{tab:anatomy,tab:nvidia-anatomy}) & \texttt{19\_analyze\_failing\_sets.py} \\
    Wilson intervals of sampled rates & \texttt{20\_wilson\_sampled.py} \\
    Stim distance search (upper bound) & \texttt{21\_circuit\_distance.py} \\
    Table of failing pairs (\cref{tab:pairs-full}) & \texttt{22\_table\_failing\_pairs.py} \\
    Our GNN (\cref{app:ours}) & \texttt{02\_train\_gnn.py}, \texttt{03\_certify\_gnn.py} \\
    Figures & \texttt{figv2\_*.py}, \texttt{figv3\_*.py} \\
    \bottomrule
  \end{tabular}}
\end{table}

External assets: Lange et al.\ code and weights (MIT), NVIDIA code (Apache 2.0) and weights (NVIDIA Open Model License, gated download), Stim \citep{gidney2021stim} and PyMatching \citep{higgott2022pymatching,higgott2023sparse} (Apache 2.0). Our code also uses PyTorch \citep{paszke2019pytorch}, PyTorch Geometric \citep{fey2019fast}, NumPy \citep{harris2020array} and matplotlib \citep{hunter2007matplotlib}. Compute: one laptop (12-core CPU, RTX 2050 with 4\,GB). Run times: $d=7$ pair certificate 45 minutes; NVIDIA $d=7$ pairs a few hours; failure spectra a few hours; everything else minutes.

\end{document}